\documentclass{article}

\usepackage{iclr2027_conference,times}

\usepackage{amsmath,amsfonts,bm}

\def\eqref#1{equation~\ref{#1}}

\def\1{\bm{1}}

\DeclareMathAlphabet{\mathsfit}{\encodingdefault}{\sfdefault}{m}{sl}
\SetMathAlphabet{\mathsfit}{bold}{\encodingdefault}{\sfdefault}{bx}{n}

\usepackage{amsmath}
\usepackage{amssymb}
\usepackage{amsthm}
\usepackage{bm}

\usepackage{graphicx}
\usepackage{booktabs}
\usepackage{multirow}
\usepackage{adjustbox}

\usepackage[table]{xcolor}

\usepackage{hyperref}
\usepackage{url}
\usepackage{cleveref}

\usepackage{enumitem}
\usepackage{subcaption} 
\usepackage{algorithm}
\usepackage{algpseudocode}
\usepackage{soul} 
\algrenewcommand\alglinenumber[1]{\footnotesize #1:}
\algrenewcommand\algorithmicwhile{\textbf{while}}
\algrenewcommand\algorithmicdo{\textbf{do}}
\algrenewcommand\algorithmicend{\textbf{end}}

\newtheorem{proposition}{Proposition}

\newtheorem{corollary}{Corollary}

\usepackage[most]{tcolorbox}

\newtcolorbox{corbox}{
    colback=gray!4,
    colframe=gray!15,
    boxrule=0.3pt,
    arc=2mm,
    left=2mm,
    right=2mm,
    top=1.5mm,
    bottom=1.5mm
}

\usepackage{makecell}
\usepackage{pifont} 

\newcommand{\cmark}{\ding{51}}

\newcommand{\ms}[2]{%
    #1{\scriptsize\,${}\pm{}$\,#2}%
}

\newcommand{\bms}[2]{%
    \textbf{#1}{\scriptsize\,${}\pm{}$\,\textbf{#2}}%
}

\usepackage{newfloat}
\usepackage{listings}

\DeclareCaptionStyle{ruled}{
    labelfont=normalfont,
    labelsep=colon,
    strut=off
}

\newfloat{listing}{tb}{lst}{}
\floatname{listing}{Listing}

\newcommand{\RomanNum}[1]{\uppercase\expandafter{\romannumeral #1}}

\usepackage{xcolor}
\usepackage{titletoc}

\definecolor{AppendixBlue}{RGB}{0, 43, 145}

\titlecontents{appsection}
  [0.8em]
  {\addvspace{0.35em}\normalsize\bfseries\color{AppendixBlue}}
  {\contentslabel{1.8em}}
  {}
  {\hfill\color{black}\contentspage}

\titlecontents{appsubsection}
  [2.6em]
  {\small\color{AppendixBlue}}  
  {\contentslabel{2.8em}}
  {} 
  {\color{AppendixBlue}\titlerule*[0.55pc]{.}%
   \color{black}\contentspage}

\algrenewcommand\algorithmicrequire{\textbf{Input:}}
\algrenewcommand\algorithmicensure{\textbf{Output:}}

\title{Cross-View Prototype Calibration via Reciprocal Cyclic Transitions for Incomplete and Noisy Multi-View Clustering}

\author{
    Yuchen Lin$^{a,b,\dagger}$, Kunpeng Xu$^{c,d,\dagger}$, Lifei Chen$^{a,b,*}$ \\
    $^{a}$School of Computer and Cyber Security, Fujian Normal University, Fuzhou, Fujian, 350000, China \\
    $^{b}$Digital Fujian Internet-of-Things Laboratory of Environmental Monitoring, \\ Fujian Normal University, Fuzhou, Fujian, 350000, China \\
    $^{c}$School of Computer Science, McGill University, Montreal, Quebec, H3A 2A7, Canada \\
    $^{d}$DeepCox, Toronto, M5G 2J5, Canada \\
     \texttt{yclin.cn@gmail.com, kunpeng.xu@mail.mcgill.ca, clfei@fjnu.edu.cn} 
}

\iclrfinalcopy 
\begin{document}

\maketitle

\begingroup
\renewcommand{\thefootnote}{\ensuremath{\dagger}}
\footnotetext{Equal contribution.}
\renewcommand{\thefootnote}{\ensuremath{*}}
\footnotetext{Corresponding author.}
\endgroup

\begin{abstract}
Multi-view clustering aims to uncover a consensus cluster structure from heterogeneous views of the same objects. Prototype-based methods summarize the clusters of each view with semantic prototypes and align them across views. However, missing views and feature noise distort local neighborhood structures and shift view-specific prototypes, rendering cross-view correspondences ambiguous and prone to many-to-one matches. Establishing reliable and reciprocal prototype correspondences under such degradation therefore remains challenging. We propose ReCAP, an imputation-free framework for \underline{Re}ciprocal \underline{C}yclic c\underline{A}libration of cross-view \underline{P}rototypes under incomplete and noisy settings. ReCAP first applies mutual $k$-nearest-neighbor graph contrastive learning to preserve reliable local neighborhoods and stabilize prototype estimation. It then constructs sample-mediated cyclic transitions that propagate probability mass from each source prototype through the samples and prototypes of another view and back to the source view. Maximizing the probability of returning to the source prototype couples forward and backward transitions; we prove that, in the zero-loss limit, the two directional transitions reduce to a permutation and its inverse, i.e., a reciprocal one-to-one correspondence. A visitation regularizer further prevents the returned mass from collapsing onto a few prototypes. Experiments on six benchmark datasets demonstrate competitive or superior clustering performance under incomplete, noisy, and compound degradation settings, while further analyses support the effectiveness of cyclic prototype calibration. Our code is available at \url{https://github.com/UeharaSetsuYu/ReCAP}

\end{abstract}

\section{Introduction}
Multi-view clustering (MVC) aims to uncover a clustering structure shared
across heterogeneous views of the same objects in an unsupervised
manner~\citep{Survey_1}. Existing methods, however, commonly assume that multi-view observations are complete and reliable. In practice, sensor failures,
transmission errors, and storage corruption can result in missing views
and feature corruption \citep{Introduction_senior,SIIHPC,Introduction_noise}, and the two forms of degradation may co-occur. Such degradations distort intra-view structures and cross-view correspondences, hindering reliable cluster-level alignment.

\begin{figure}[t]
    \centering
    \includegraphics[width=1.0\textwidth]{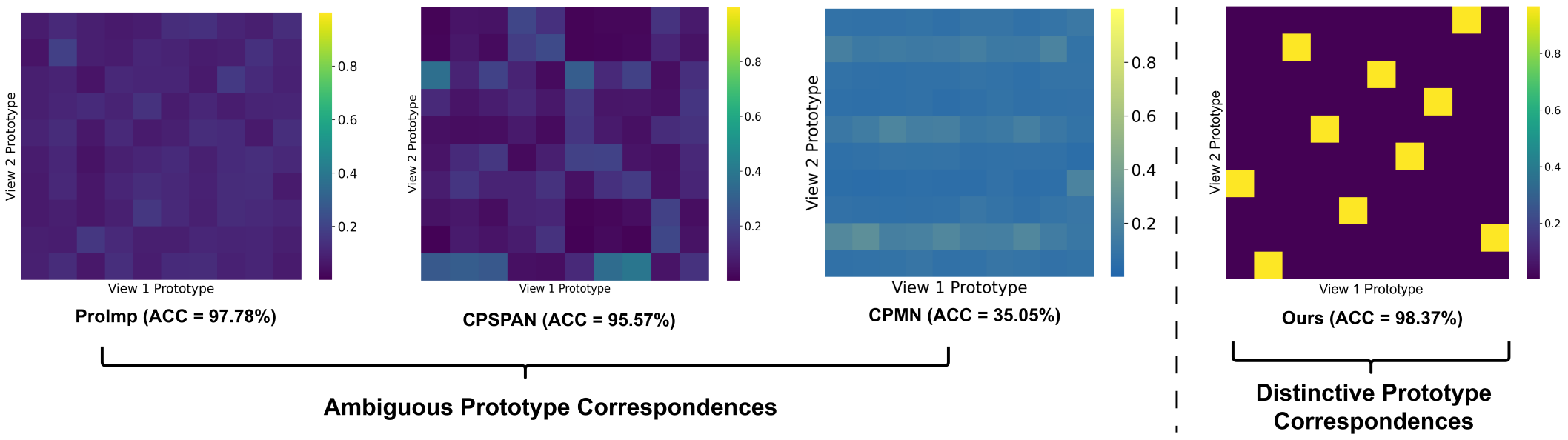}
    \caption{Cross-view prototype affinity matrices on Hdigit with a missing rate of $0.5$, computed using row-wise softmax over cosine similarities  with a shared temperature and color scale. The displayed baselines exhibit more diffuse or ambiguous affinity patterns, whereas our method produces more concentrated cross-view prototype affinities.}
    \label{Motivation}
\end{figure}

These challenges have motivated extensive research on incomplete
multi-view clustering (IMVC) and noise-robust multi-view clustering
(NRMVC). Some studies mitigate the effects of data degradation on clustering through instance-level representation learning, information recovery, or reliability estimation~\citep{DCP,AIRMVC,GLGC}. At the cluster level, prototype-based methods have attracted considerable attention for explicitly representing view-specific cluster structures through semantic centers and establishing cross-view cluster-level correspondences. For example, \citet{ProImp}
learns and enhances view-specific prototypes through a dual-attention
mechanism, and uses them to recover missing-view data.
\citet{CPSPAN} establishes cross-view prototype correspondences
through permutation-based optimal matching, while
\citet{PMIMC} introduces a robust prototype contrastive objective
to mitigate the adverse effects of prototype mismatch on representation
learning. Despite this progress, data degradation may still perturb
view-specific prototype distributions, making cross-view cluster-level
correspondences ambiguous. Similarity-driven soft alignment does not necessarily enforce reciprocal or globally one-to-one correspondences, potentially producing ambiguous or many-to-one matches. Permutation-constrained matching enforces one-to-one assignments, but its reliance on current pairwise prototype relations can still lead to erroneous correspondences under data degradation. { Permutation-based assignments can be mutually inverse by construction. \Cref{Motivation} compares the concentration of cross-view prototype affinities under a common cosine--softmax transformation. Diffuse affinities can leave several plausible matches, motivating an explicit check of round-trip consistency across views.} 

To address these limitations, we propose ReCAP, a reciprocal cyclic
prototype calibration framework for incomplete and noisy multi-view data.
ReCAP first employs mutual $k$-nearest-neighbor graph contrastive learning
to select reliable neighborhood relations and preserve local structure,
thereby providing stable representations for prototype estimation. It then
treats view-specific prototypes as semantic anchors and constructs
sample-mediated cross-view cyclic transitions: probability mass moves from
a source prototype through target-view samples to a target prototype, and
subsequently returns through source-view samples to the initial prototype.
By maximizing the cyclic return probability and regularizing the marginal
visitation distribution, ReCAP promotes reciprocal prototype
correspondences while discouraging degenerate probability concentration.
Unlike pairwise-similarity-based or single-step matching schemes, ReCAP
optimizes round-trip consistency over bidirectional prototype transitions.
Together, these components preserve intra-view neighborhood structures and
uncover a shared clustering structure across views.

The main contributions of this work are summarized as follows:
\begin{itemize}
     \item We investigate cross-view prototype alignment under view
    missingness and feature noise, identifying ambiguity in prototype correspondences and emphasizing the role of reciprocity in reliable cluster-level alignment.  

    \item We propose ReCAP, an imputation-free multi-view clustering
    framework that calibrates prototypes through sample-mediated
    cross-view cyclic transitions. By maximizing the probability of
    returning to the source prototype, ReCAP encourages reciprocal
    correspondences, supported by visitation regularization.

    \item Extensive experiments on six widely used multi-view benchmark
    datasets demonstrate superior and robust clustering performance
    under incomplete and noisy settings and their combination.
    Further analyses validate the effectiveness of reciprocal cyclic
    calibration in improving cross-view prototype alignment.
\end{itemize}

\section{Related Work}
\label{Related_Work}

\subsection{Incomplete and Noise-Robust Multi-view Clustering}
\label{Related_work_1}
Incomplete multi-view clustering (IMVC) aims to discover a consensus
clustering structure from partially observed multi-view data
\citep{Survey_1,DDR-IMVC}. Existing methods broadly follow either
imputation-based or imputation-free paradigms. The former reconstruct
missing observations, as exemplified by \citet{DCG}, which uses limited
paired samples to guide diffusion-based view generation and jointly learns
instance- and category-level interactions. The latter learns directly from
available observations: \citet{FreeCSL} constructs consensus prototypes in
a shared semantic space, while \citet{GAVIM} combines variational
information maximization, local geometry preservation, and Gramian-based
alignment. Extending IMVC to compound degradation, \citet{GLGC} employs
global--local graph-guided contrastive learning to address both missing
views and feature noise. Despite this progress, recovering missing views from scarce paired observations may propagate generation errors. Imputation-free methods avoid explicit recovery but must still estimate reliable cross-view relations from limited observations. Under compound missingness and feature
corruption, reliably calibrating view-specific cluster structures without
reconstructing missing views remains challenging.

\subsection{Prototype Learning and Cross-View Alignment}
\label{Related_Work_2}
Prototype-based methods characterize latent cluster structures using
semantic centers and exploit them for view completion or cross-view
alignment. \citet{ProImp} learns view-specific prototypes through
dual attention and reconstructs missing views from sample--prototype
relations. \citet{SIIHPC} constructs view-specific multi-scale
sample--prototype bipartite similarities and coordinates different views
through shared consensus graphs, without explicitly matching prototypes
across views. For direct prototype alignment, \citet{CPSPAN}
establishes cross-view correspondences through permutation-constrained
optimal matching, \citet{PMIMC} introduces robust prototypical contrastive learning to mitigate prototype mismatch, and \citet{CPMN} matches prototype graphs learned from correspondence-free representations.
Despite their effectiveness, similarity- and contrastive-based objectives
may produce ambiguous or many-to-one soft correspondences, whereas
permutation-based assignments depend on potentially unreliable matching
costs. More generally, these methods do not jointly constrain
prototype-level cyclic returnability and the non-degeneracy of the
resulting return distribution.

\section{Method} 
\subsection{Problem Definition}
\label{subsection_3_1}
\begin{figure*}[t]
    \centering
    \includegraphics[width=1.0\textwidth]{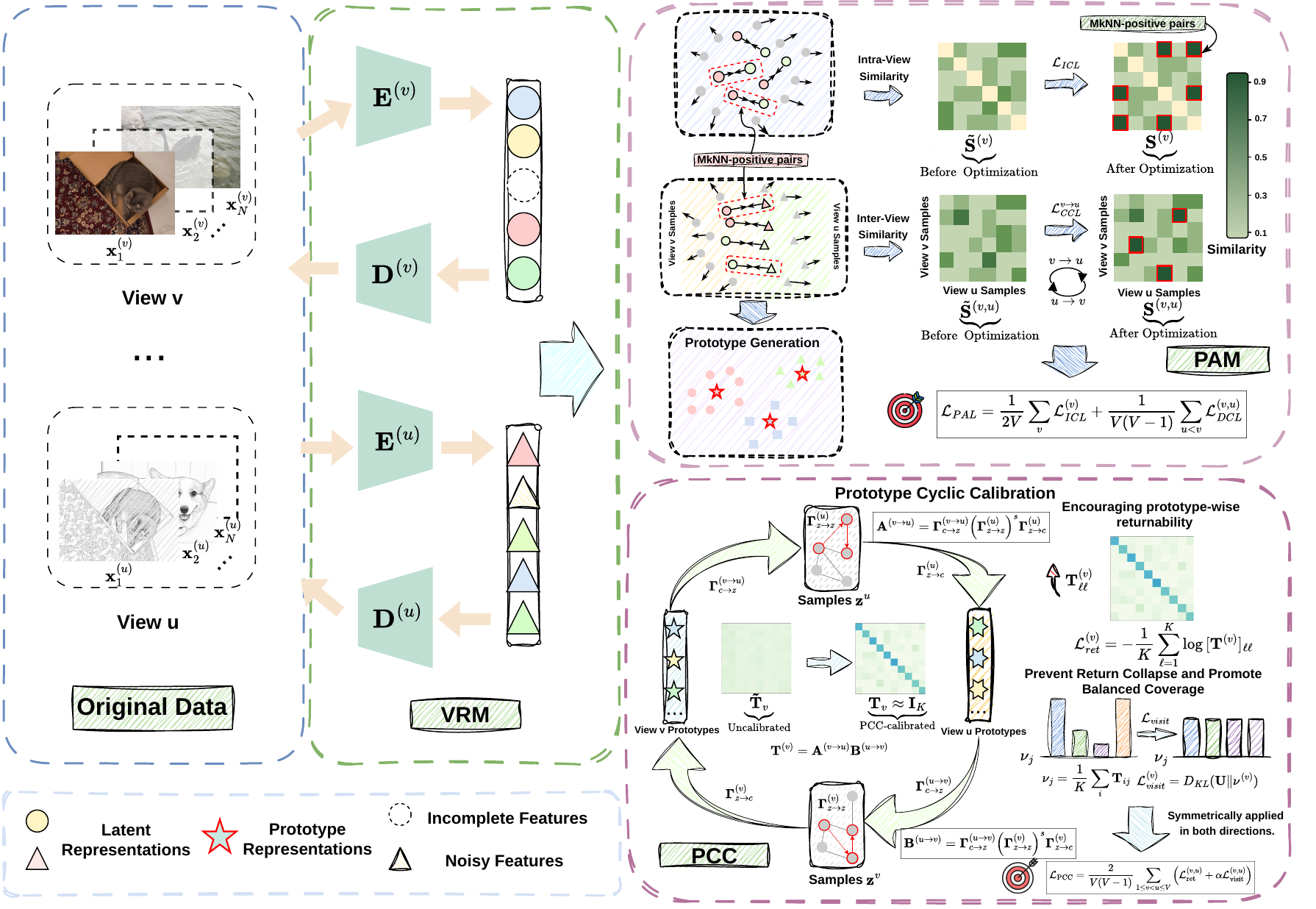}
    \caption{Overview of ReCAP, comprising the View-Specific Reconstruction
    Module (VRM), Prototype Aggregation Module (PAM), and Prototype Cyclic
    Calibration Module (PCC).}
    \label{ReCAP}
    
\end{figure*}

Given a multi-view dataset subject to view missingness and feature noise
$\mathcal{X}=\{\mathbf{X}^{(v)}\in \mathbb{R}^{N\times d_v}\}_{v=1}^{V}$ with $N$ instances and $V$ views, $\mathbf{x}_i^{(v)}\in\mathbb{R}^{d_v}$ denotes the $i$-th instance in the $v$-th view. We introduce an observation indicator matrix $\mathbf{W}\in\{0,1\}^{N\times V}$, where $W_i^{(v)}=1$ if $\mathbf{x}_i^{(v)}$ is observed and $W_i^{(v)}=0$ otherwise. Each observed instance may additionally be corrupted by feature noise. We assume that every instance is observed in at least one view, i.e., $\sum_{v=1}^{V}W_i^{(v)}\geq1$. Given the number of clusters $K$, our goal is to infer a unified partition $\mathbf{y}\in\{1,\ldots,K\}^{N}$ from the available observations without imputing the missing views. As  illustrated in~\Cref{ReCAP}, ReCAP comprises three modules: the View-Specific Reconstruction Module (VRM), the Prototype Aggregation Module (PAM), and the Prototype Cyclic Calibration Module (PCC). VRM learns view-specific representations from available observations, PAM preserves reliable local neighborhood structures for stable prototype estimation, and PCC calibrates cross-view prototype correspondences through reciprocal cyclic transitions.

\subsection{View-specific Reconstruction}
\label{VRM}
We employ a view-specific autoencoder to learn latent representations
from the available observations: 
\begin{equation}
\mathbf{z}_i^{(v)}
=
E_{\phi^{(v)}}\left(\mathbf{x}_i^{(v)}\right),
\end{equation}
where $E_{\phi^{(v)}}$ denotes the view-specific encoder parameterized
by $\phi^{(v)}$. To preserve view-specific information and avoid collapse, we minimize reconstruction error over observed samples:
\begin{equation}
\label{Reconstruction_Loss}
\mathcal{L}_{REC}
=
\frac{1}{V}
\sum_{v=1}^{V}
\frac{1}{N_v}
\sum_{i=1}^{N}
W_i^{(v)}
\left\|
\mathbf{x}_i^{(v)}
-
D_{\theta^{(v)}}\left(
\mathbf{z}_i^{(v)}
\right)
\right\|_2^2,
\end{equation}
where $D_{\theta^{(v)}}$ denotes the view-specific decoder parameterized
by $\theta^{(v)}$, and
$N_v=\sum_{i=1}^{N}W_i^{(v)}$ is the number of observed samples in the
$v$-th view. Thus, only observed samples contribute to the reconstruction
objective.

\subsection{Prototype Aggregation via Graph Contrastive Learning}
\label{PAM}
Many prototype-based multi-view clustering methods rely on complete or sufficiently many observed cross-view instance correspondences to learn consistent representations. Missing views reduce the number of observable instance pairs, limiting the supervision available for cross-view representation learning. Feature noise, meanwhile, distorts latent neighborhood structures and weakens the reliability of similarity-derived positive pairs.  Inspired by \citep{CPMN}, the Prototype Aggregation Module constructs mutual $k$-nearest-neighbor (MkNN) graphs \citep{MKNN_early,MKNN_early_2} to select locally reciprocal relations as candidate semantic positives. Graph contrastive learning is then employed to preserve these neighborhood relations, thereby stabilizing early
representations and prototype estimation for subsequent cross-view cyclic calibration.

Within each view, mutual $k$-nearest-neighbor pairs are selected as positive pairs, while the remaining distinct sample pairs are treated as negatives. The cosine similarity between two latent representations is defined as
\begin{equation}
S_{ij}^{(v)}
=\operatorname{sim}\left(\mathbf z_i^{(v)},\mathbf z_j^{(v)}\right)
=\frac{{\mathbf z_i^{(v)}}^\top\mathbf z_j^{(v)}}
{\|\mathbf z_i^{(v)}\|_2\|\mathbf z_j^{(v)}\|_2}.
\end{equation}
Let $\mathcal{P}_i^{(v)}$ denote the positive set of anchor $i$ in the $v$-th view. The intra-view graph contrastive objective is defined as
\begin{equation}
\mathcal{L}_{\mathrm{ICL}}^{(v)}
=
-\frac{1}{N_v}
\sum_{i=1}^{N_v}
\frac{1}{\left|\mathcal{P}_i^{(v)}\right|}
\sum_{j\in\mathcal{P}_i^{(v)}}
\log
\frac{
\exp\left(S_{ij}^{(v)}/\tau\right)
}{
\displaystyle
\sum_{\substack{\ell\neq i}}
\exp\left(S_{i\ell}^{(v)}/\tau\right)
},
\end{equation}
where $\tau$ denotes the temperature parameter. We further construct directional cross-view MkNN relations to model semantic
associations between different views, where the similarity from view $v$ to view $u$ is defined as $S_{ij}^{(v\rightarrow u)}
=\operatorname{sim}(\mathbf{z}_i^{(v)},\mathbf{z}_j^{(u)})$. Accordingly, the directional cross-view contrastive loss is formulated as
\begin{equation}
\mathcal{L}_{\mathrm{CCL}}^{(v\rightarrow u)}
=
-\frac{1}{N_v}
\sum_{i=1}^{N_v}
\frac{1}{\left|\mathcal{P}_i^{(v\rightarrow u)}\right|}
\sum_{j\in\mathcal{P}_i^{(v\rightarrow u)}}
\log
\frac{
\exp\left(S_{ij}^{(v\rightarrow u)}/\tau\right)
}{
\displaystyle
\sum_{\ell=1}^{N_u}
\exp\left(S_{i\ell}^{(v\rightarrow u)}/\tau\right)
}.
\end{equation}
Since cross-view MkNN relations are directional, we compute the contrastive loss in both directions to reduce directional bias. The resulting bidirectional cross-view contrastive loss is defined as
\begin{equation}
\mathcal{L}_{\mathrm{DCL}}^{(v,u)}
=
\frac{1}{2}
\left(
\mathcal{L}_{\mathrm{CCL}}^{(v\rightarrow u)}
+
\mathcal{L}_{\mathrm{CCL}}^{(u\rightarrow v)}
\right).
\end{equation}
Combining the intra-view and cross-view objectives with equal contributions, the Prototype Aggregation Loss (PAL) is formulated as
\begin{equation}
    \mathcal{L}_{PAL} = \frac{1}{2V} \sum_{v=1}^V \mathcal{L}_{ICL}^{(v)} + \frac{1}{V(V-1)}\sum_{u \mathrel{<} v} \mathcal{L}_{DCL}^{(v, u)}.
\end{equation}
Finally, K-means is periodically applied to estimate view-specific candidate centroids, which are incorporated into the learnable prototypes through a momentum update:
\begin{equation}
\mathbf{C}_{t}^{(v)}
=
\eta\mathbf{C}_{t-1}^{(v)}
+
(1-\eta)\widehat{\mathbf{C}}_{t}^{(v)},
\end{equation}
where $\widehat{\mathbf{C}}_{t}^{(v)}$ denotes the newly estimated K-means centroids matched to the current prototypes using the Hungarian
algorithm, and $\eta$ is fixed at $0.9$.

\subsection{Cross-View Prototype Calibration via Reciprocal Cyclic Transitions}
\label{PCC}
Existing methods align cross-view prototypes using pairwise similarities or structural relations. Under missingness and noise, prototype shifts and structural distortions can corrupt these one-step matches, which lack closed-loop verification.  To address this issue, inspired by \citep{ayyad2021semi}, PCC propagates probability mass from a source prototype through the sample and prototype spaces of a target view and back to the source view. It maximizes the return probability to the source prototype, promoting reciprocal cross-view prototype correspondences.

Specifically, given a source representation set
$\mathbf X=[\mathbf x_1,\ldots,\mathbf x_m]^\top
\in\mathbb R^{m\times d}$
and a destination representation set
$\mathbf Y=[\mathbf y_1,\ldots,\mathbf y_n]^\top
\in\mathbb R^{n\times d}$,
we define the transition matrix from $\mathbf X$ to $\mathbf Y$ as
\begin{equation}
\label{eq:transition_matrix}
\left[
\mathbf{\Gamma}_{\mathbf X\rightarrow\mathbf Y}
\right]_{ij}
=
\frac{
\exp\left(
\operatorname{sim}(\mathbf x_i,\mathbf y_j)/\tau
\right)
}{
\sum_{\ell=1}^{n}
\exp\left(
\operatorname{sim}(\mathbf x_i,\mathbf y_\ell)/\tau
\right)
},
\qquad
\mathbf{\Gamma}_{\mathbf X\rightarrow\mathbf Y}
\in\mathbb R^{m\times n},
\end{equation}
where $\operatorname{sim}(\cdot,\cdot)$ denotes cosine similarity and
$\tau=0.2$ is shared by all transition matrices. The softmax is applied
over the destination dimension, making
$\mathbf{\Gamma}_{\mathbf X\rightarrow\mathbf Y}$ row-stochastic.

PCC constructs a cross-view cycle over prototype and sample spaces. For views $v$ and $u$, probability mass is propagated from view-$v$ prototypes to view-$u$ prototypes through view-$u$ samples, yielding the effective transition:
\begin{equation}
\begin{aligned}
\label{eq:A_B_define}
\mathbf{A}^{(v\rightarrow u)}
&=
\mathbf{\Gamma}_{c\rightarrow z}^{(v\rightarrow u)}
\left(\mathbf{\Gamma}_{z\rightarrow z}^{(u)}\right)^s
\mathbf{\Gamma}_{z\rightarrow c}^{(u)},  \quad
\mathbf{B}^{(u\rightarrow v)}
&=
\mathbf{\Gamma}_{c\rightarrow z}^{(u\rightarrow v)}
\left(\mathbf{\Gamma}_{z\rightarrow z}^{(v)}\right)^s
\mathbf{\Gamma}_{z\rightarrow c}^{(v)},
\end{aligned}
\end{equation}
where $s$ denotes the number of intra-view sample-transition steps, and
$\left(\mathbf{\Gamma}_{z\rightarrow z}\right)^s=\mathbf{I}$ when $s=0$.
Both $\mathbf{A}^{(v\rightarrow u)}$ and
$\mathbf{B}^{(u\rightarrow v)}$ are $K\times K$ row-stochastic
prototype transition matrices.

The bidirectional cyclic transition matrices are then given by
\begin{equation}
\label{T_definition}
\mathbf{T}^{(v)}
=
\mathbf{A}^{(v\rightarrow u)}
\mathbf{B}^{(u\rightarrow v)},
\qquad
\mathbf{T}^{(u)}
=
\mathbf{B}^{(u\rightarrow v)}
\mathbf{A}^{(v\rightarrow u)}.
\end{equation}
To encourage each prototype to return to itself after the cross-view
cycle, we minimize the bidirectional return loss:
\begin{equation}
\label{Return_Loss}
\mathcal{L}_{\mathrm{ret}}^{(v, u)}
=
-\frac{1}{2K}
\sum_{\ell=1}^{K}
\left[
\log \mathbf{T}_{\ell\ell}^{(v)}
+
\log \mathbf{T}_{\ell\ell}^{(u)}
\right].
\end{equation}
Minimizing $\mathcal{L}_{\mathrm{ret}}^{(v, u)}$ promotes prototype-level cyclic returnability (Proposition~\ref{Proposition_1}) and ideally achieving reciprocal one-to-one transitions (Corollary~\ref{corollary_1}).
{ Under an additional assumption, Appendix \ref{appendix_proposition_2} derives a lower bound on semantically consistent transition mass using the cycle return probability.}
\begin{tcolorbox}[
    colback=gray!10,
    colframe=gray!50,
    boxrule=0.5pt,
    arc=2mm,
    left=2mm,
    right=2mm,
    top=1mm,
    bottom=1mm
]
\begin{proposition}[Prototype-level Cyclic Returnability Guarantee]
\label{Proposition_1}
Let $\mathbf{T}^{(v)}$ and $\mathbf{T}^{(u)}$ be the non-negative
row-stochastic cyclic transition matrices defined in
Eq.~(\ref{T_definition}). Then,
\begin{equation}
\frac{1}{4K}
\left(
\left\|\mathbf{T}^{(v)}-\mathbf{I}_K\right\|_{1,\mathrm{entry}}
+
\left\|\mathbf{T}^{(u)}-\mathbf{I}_K\right\|_{1,\mathrm{entry}}
\right)
\leq
\mathcal{L}_{\mathrm{ret}}^{(v, u)}.
\end{equation}
Consequently, in the zero-loss limit,
\begin{equation}
\mathcal{L}_{\mathrm{ret}}^{(v, u)}\rightarrow 0
\quad\Longrightarrow\quad
\mathbf{T}^{(v)},\mathbf{T}^{(u)}
\rightarrow\mathbf{I}_K.
\end{equation}
Proof details are provided in Appendix ~\ref{Appendix_Proposition_1}.

\end{proposition}
\end{tcolorbox}

\begin{tcolorbox}[
    colback=gray!10,
    colframe=gray!50,
    boxrule=0.5pt,
    arc=2mm,
    left=2mm,
    right=2mm,
    top=1mm,
    bottom=1mm
]
\begin{corollary}[Reciprocity of Prototype Transitions]
\label{corollary_1} 
Let $\mathbf{A}^{(v\rightarrow u)}$ and
$\mathbf{B}^{(u\rightarrow v)}$ be the $K\times K$ non-negative
row-stochastic directional effective transition matrices introduced
above. Along any sequence of model states for which
$\mathcal{L}_{\mathrm{ret}}\rightarrow0$, suppose that
\begin{equation}
\mathbf{A}^{(v\rightarrow u)}
\rightarrow
\mathbf{A}_{\star},
\qquad
\mathbf{B}^{(u\rightarrow v)}
\rightarrow
\mathbf{B}_{\star}.
\end{equation}
Then there exists a permutation matrix
$\boldsymbol{\Pi}^{(v\rightarrow u)}$ such that
\begin{equation}
\mathbf{A}_{\star}
=
\boldsymbol{\Pi}^{(v\rightarrow u)},
\qquad
\mathbf{B}_{\star}
=
\left(\boldsymbol{\Pi}^{(v\rightarrow u)}\right)^{-1}
=
\left(\boldsymbol{\Pi}^{(v\rightarrow u)}\right)^{\top}.
\end{equation}
\end{corollary}

The proof is provided in Appendix~\ref{Appendix_Corollary_1}.
\end{tcolorbox}


To discourage the cyclic transitions from collapsing onto a small subset of return prototypes, we regularize their marginal return distributions:
\begin{equation}
    \mathcal{L}_{visit}^{(v, u)} = \frac{1}{2}({D}_{KL}(\mathbf{U} \| \mathbf{\nu^{(v)}}) + {D}_{KL}(\mathbf{U} \| \mathbf{\nu^{(u)}})),
\end{equation}
where $\mathbf{\nu} = \sum_i \mathbf{T}_{i} / \sum_{i,j}\mathbf{T}_{ij} $, $\mathbf U$ denotes the uniform distribution. The prototype cyclic calibration loss is defined as
\begin{equation}
\label{eq:pcc_loss}
\mathcal{L}_{\mathrm{PCC}}
=
\frac{2}{V(V-1)}
\sum_{1\leq v<u\leq V}
\left(
\mathcal{L}_{\mathrm{ret}}^{(v,u)}
+
\alpha\mathcal{L}_{\mathrm{visit}}^{(v,u)}
\right),
\end{equation}
where $\alpha$ is fixed at 0.05.  

\subsection{Overall Loss Function and Optimization}
To further improve intra-cluster compactness and representation discriminability, following \citep{DEC}, we introduce an auxiliary self-training objective based on the view-specific prototypes. For an observed representation $\mathbf z_i^{(v)}$ and prototype $\mathbf c_k^{(v)}$, the corresponding soft assignment is computed using
Student's $t$-distribution:
\begin{equation}
    {q}_{ik}^{(v)} = \frac{(1 + \|\mathbf{z}_i^{(v)} - \mathbf{c}_k^{(v)}\|_2^2)^{-1}}{\sum_{j = 1}^K(1 + \|\mathbf{z}_i^{(v)} - \mathbf{c}_j^{(v)}\|_2^2)^{-1}}
\end{equation}
Subsequently, an auxiliary target distribution $p_{ik}^{(v)}$ is constructed to sharpen the soft assignment $q_{ik}^{(v)}$:
\begin{equation}
    p_{ik}^{(v)} = \frac{({q}_{ik}^{(v)})^2 / \sum_j {q}_{jk}^{(v)}}{\sum_{k'}(({q}_{ik'}^{(v)})^2 / \sum_j {q}_{jk'}^{(v)})}
\end{equation}
Finally, we impose a clustering constraint by minimizing the KL divergence between $\mathbf P^{(v)}$ and $\mathbf Q^{(v)}$ for each view:
\begin{equation}
    \mathcal{L}_{CLU} = \sum_vD_{KL}(\mathbf P^{(v)} \| \mathbf Q^{(v)})
\end{equation}

Overall, the total objective is formulated as:
\begin{equation}
    \mathcal{L}_{ALL} = \mathcal{L}_{REC} + \omega_1(t) \mathcal{L}_{PAL} + \omega_2(t) \mathcal{L}_{PCC} + \omega_3(t) \mathcal{L}_{CLU}
\end{equation}
where t denotes the training epoch, and $\omega_1(t)$, $\omega_2(t)$, and $\omega_3(t)$ are progressive loss weights defined as:
\begin{equation}
    \omega_1(t)= \lambda_1( 1 - 0.5r_t), 
    \omega_2(t)= \lambda_2r_t,
    \omega_3(t)= \lambda_3r_t.
\end{equation}
where $\lambda_1$, $\lambda_2$, and
$\lambda_3$ are hyperparameters. The progressive coefficient $r_t$ is
defined below, where $t_s$ and $T_w$ denote the durations of structural
warm-up and progressive weight ramp-up, respectively, and are set to
$20$ and $50$:
\begin{equation}
r_t=
\begin{cases}
0, & t<t_s,\\[2mm]
\min\left(1,\dfrac{t-t_s+1}{T_w}\right), & t\geq t_s,
\end{cases}
\end{equation}

{ 
After training, we average the observed view embeddings for each sample, \(\bar z_i=\sum_v W_i^{(v)}z_i^{(v)}/\sum_v W_i^{(v)}\). We then apply a single \(K\)-means to all fused embeddings to obtain a unified partition, with \(K\) given as in \Cref{subsection_3_1}. When a sample has only one observed view, its fused embedding is the embedding of that view. View-specific prototype assignments are used during training, while the final labels are produced by global \(K\)-means.}

\section{Experiment}
\label{Experiment}
In this section, we conduct extensive experiments to evaluate the effectiveness of ReCAP, guided by the following research questions --
\noindent\textbf{Q1 (performance \& robustness):}
Does ReCAP achieve superior and robust clustering performance under incomplete, noisy, and compound incomplete--noisy settings (\Cref{Section_Performance})?
\noindent\textbf{Q2 (cyclic prototype calibration effectiveness):}
Does the cyclic calibration effectively promote semantically reliable and structurally reciprocal prototype correspondences across views (\Cref{Section_Prototype_Alignment})?
Additional experiments are provided in the Appendix.

\subsection{Experimental Setup}
\label{sec:experimental_setup}

\noindent\textbf{Datasets and baselines.}
We conduct experiments on six widely used multi-view datasets:
DHA \citep{DHA}, CUB \citep{Cub},
Hdigit \citep{Hdigit}, Caltech5V
\citep{Caltech5V}, Reuters \citep{Reuters}, and
NUS-WIDE \citep{NUS_WIDE}. We compare ReCAP with nine
representative methods: CPSPAN \citep{CPSPAN},
ProImp \citep{ProImp}, DCP \citep{DCP},
SMILE \citep{SMILE}, CAMERA \citep{CAMERA},
PMIMC \citep{PMIMC}, CPMN \citep{CPMN},
GLGC \citep{GLGC}, and DIMVC-HIA
\citep{DIMVC-HIA}. Baselines restricted to two-view data are omitted from multi-view
datasets. We follow the parameter-selection protocols of the original
papers. Dataset, baseline, and implementation details are provided in Appendix~\ref{Appendix_Datasets}-\ref{Appendix_Setting}.

\noindent\textbf{Evaluation metrics.}
We evaluate clustering performance using clustering accuracy (ACC),
adjusted Rand index (ARI), and normalized mutual information (NMI), and
report the mean and standard deviation over five independent runs. To evaluate cross-view prototype alignment, we use the Semantic Reliability Score (SRS) to measure semantic consistency and prototype purity, and Structural Correspondence Reliability (SCR) to measure correspondence certainty and reciprocity. Their harmonic mean defines the Comprehensive Prototype Alignment Score (CPAS):
\begin{equation}
\label{eq:cpas}
\mathrm{CPAS}
=
\frac{2\,\mathrm{SRS}\cdot\mathrm{SCR}}
{\mathrm{SRS}+\mathrm{SCR}}
\in[0,1].
\end{equation}
Higher values indicate better alignment. These metrics are used only for
post-hoc evaluation; their definitions are provided in
Appendix~\ref{Appendix_Define_1}.

\newcommand{\res}[2]{%
    \ensuremath{#1{\scriptstyle\,\pm\,#2}}%
}

\newcommand{\best}[2]{%
    \ensuremath{\mathbf{#1}{\scriptstyle\,\pm\,#2}}%
}

\newcommand{\second}[2]{%
    \ensuremath{\underline{#1}{\scriptstyle\,\pm\,#2}}%
}

\begin{table*}[t]
\centering
\caption{Clustering performance (\%) under partially incomplete multi-view settings. The best results are shown in bold, and the second-best results are underlined. }
\label{tab:partial_incomplete}

\setlength{\tabcolsep}{3.6pt}
\renewcommand{\arraystretch}{1.08}
\small

\begin{adjustbox}{max width=\textwidth}
\begin{tabular}{@{}lccccccccc@{}}
\toprule

\addlinespace[2pt]

\multirow{2}{*}{Method}
& \multicolumn{3}{c}{DHA}
& \multicolumn{3}{c}{CUB}
& \multicolumn{3}{c}{Hdigit} \\
\cmidrule(lr){2-4}
\cmidrule(lr){5-7}
\cmidrule(lr){8-10}

& ACC & ARI & NMI
& ACC & ARI & NMI
& ACC & ARI & NMI \\

\midrule

CPSPAN (CVPR'23)
& \res{64.39}{2.67} & \res{52.34}{1.13} & \res{76.51}{0.35}
& \res{68.67}{3.86} & \res{52.55}{3.64} & \res{67.99}{2.55}
& \res{95.57}{0.64} & \res{80.47}{1.35} & \res{89.69}{1.17} \\

ProImp (IJCAI'23)
& \res{66.46}{1.89} & \res{53.06}{1.48} & \res{75.29}{0.64}
& \res{70.40}{4.52} & \res{53.82}{3.12} & \res{65.94}{1.73}
& \second{97.78}{0.07} & \second{95.14}{0.15} & \res{93.79}{0.21} \\

DCP (TPAMI'23)
& \res{34.95}{1.47} & \res{12.91}{2.23} & \res{47.40}{1.55}
& \res{21.67}{3.31} & \res{3.17}{3.47} & \res{22.88}{7.29}
& \res{96.15}{3.91} & \res{93.89}{3.91} & \second{93.99}{1.31} \\

SMILE (TPAMI'24)
& \second{79.75}{1.59} & \second{69.23}{1.31} & \second{82.93}{0.70}
& \res{68.48}{3.05} & \res{51.81}{2.77} & \res{63.25}{1.62}
& \res{95.63}{0.19} & \res{90.58}{0.39} & \res{89.01}{0.34} \\

CAMERA (TPAMI'25)
& \res{69.77}{2.98} & \res{58.70}{2.32} & \res{79.01}{0.91}
& \second{73.97}{2.86} & \second{56.84}{2.74} & \second{68.48}{1.44}
& \res{97.55}{0.15} & \res{94.63}{0.32} & \res{93.26}{0.39} \\

PMIMC (TIP'25)
& \res{46.71}{5.04} & \res{32.30}{5.13} & \res{63.72}{4.08}
& \res{64.70}{3.73} & \res{50.19}{4.30} & \res{65.57}{2.96}
& \res{83.56}{4.62} & \res{70.43}{6.39} & \res{76.23}{3.78} \\

CPMN (NeurIPS'25)
& \res{53.66}{2.68} & \res{34.17}{1.86} & \res{61.39}{1.36}
& \res{38.40}{2.26} & \res{19.17}{2.42} & \res{36.08}{2.15}
& \res{35.05}{4.51} & \res{15.06}{3.14} & \res{26.82}{3.56} \\

GLGC (CVPR'26)
& \res{72.71}{1.97} & \res{58.05}{2.86} & \res{76.87}{1.51}
& \res{35.50}{2.27} & \res{12.32}{1.54} & \res{31.57}{1.85}
& \res{96.20}{0.18} & \res{91.74}{0.40} & \res{90.24}{0.42} \\


DIMVC-HIA (AAAI'26)
& \res{50.35}{3.81} & \res{35.57}{3.97} & \res{61.27}{3.04}
& \res{17.77}{1.73} & \res{1.54}{0.83} & \res{9.70}{2.99}
& \res{15.73}{2.06} & \res{1.54}{1.23} & \res{4.55}{2.10} \\


\textbf{Ours}
& \best{80.08}{1.96} & \best{69.24}{1.70} & \best{84.22}{0.81}
& \best{81.17}{2.29} & \best{65.06}{2.66} & \best{72.62}{2.01}
& \best{98.37}{0.17} & \best{96.41}{0.36} & \best{95.36}{0.38} \\

\midrule
\addlinespace[2pt]

\addlinespace[2pt]

\multirow{2}{*}{Method}
& \multicolumn{3}{c}{Reuters}
& \multicolumn{3}{c}{Caltech5V}
& \multicolumn{3}{c}{NUS-WIDE} \\
\cmidrule(lr){2-4}
\cmidrule(lr){5-7}
\cmidrule(lr){8-10}

& ACC & ARI & NMI
& ACC & ARI & NMI
& ACC & ARI & NMI \\

\midrule

CPSPAN (CVPR'23)
& \res{39.27}{1.69} & \res{10.77}{1.55} & \res{16.18}{2.53}
& \second{80.46}{3.26} & \second{65.45}{2.84} & \second{71.30}{1.91}
& \res{13.54}{0.51} & \res{3.12}{0.14} & \res{17.69}{0.29} \\

DCP (TPAMI'23)
& \res{30.02}{4.89} & \res{5.69}{3.69} & \res{15.50}{5.20}
& \res{44.86}{2.64} & \res{19.51}{3.54} & \res{45.46}{2.63}
& \res{12.93}{0.62} & \res{2.05}{0.31} & \res{14.92}{0.27} \\

PMIMC (TIP'25)
& \second{44.48}{2.50} & \second{19.58}{1.32} & \second{25.32}{1.76}
& \res{76.49}{3.22} & \res{58.35}{3.36} & \res{64.48}{2.10}
& \res{12.78}{0.26} & \res{2.95}{0.18} & \res{17.61}{0.50} \\

GLGC (CVPR'26)
& \res{31.72}{1.82} & \res{7.46}{1.20} & \res{12.93}{1.88}
& \res{72.00}{7.52} & \res{52.98}{7.46} & \res{61.35}{5.60}
& \res{16.11}{0.46} & \second{5.38}{0.34} & \second{20.01}{0.35} \\

DIMVC-HIA (AAAI'26)
& \res{42.87}{3.88} & \res{15.70}{3.00} & \res{20.99}{3.46}
& \res{71.10}{3.10} & \res{51.37}{2.91} & \res{57.56}{1.51}
& \best{16.99}{1.69} & \res{4.81}{0.89} & \res{16.59}{7.97} \\


\textbf{Ours}
& \best{53.42}{1.72} & \best{24.78}{1.95} & \best{29.82}{2.01}
& \best{88.89}{0.40} & \best{78.66}{0.64} & \best{80.72}{0.64}
& \second{16.19}{0.38} & \best{5.68}{0.14} & \best{20.98}{0.40} \\

\bottomrule
\end{tabular}
\end{adjustbox}

\end{table*}


\begin{table*}[t]
\centering
\caption{Clustering performance (\%) under partially noisy multi-view settings. The best results are shown in bold, and the second-best results are underlined. NaN indicates a failed run with no meaningful result.}
\label{tab:partial_noisy}

\setlength{\tabcolsep}{3.6pt}
\renewcommand{\arraystretch}{1.08}
\small

\begin{adjustbox}{max width=\textwidth}
\begin{tabular}{@{}lccccccccc@{}}
\toprule



\multirow{2}{*}{Method}
& \multicolumn{3}{c}{DHA}
& \multicolumn{3}{c}{CUB}
& \multicolumn{3}{c}{Hdigit} \\

\cmidrule(lr){2-4}
\cmidrule(lr){5-7}
\cmidrule(lr){8-10}

& ACC & ARI & NMI
& ACC & ARI & NMI
& ACC & ARI & NMI \\

\midrule

CPSPAN (CVPR'23)
& \res{40.21}{3.34} & \res{23.69}{3.24} & \res{58.86}{3.04}
& \res{30.40}{4.59} & \res{8.96}{7.78} & \res{29.38}{8.10}
& \res{93.21}{0.86} & \res{85.64}{1.69} & \res{85.44}{1.08} \\

ProImp (IJCAI'23)
& \res{42.32}{3.70} & \res{27.51}{3.62} & \res{58.10}{3.27}
& \res{48.53}{4.37} & \res{32.48}{3.05} & \res{51.06}{2.48}
& \res{74.23}{6.11} & \res{67.40}{7.12} & \res{80.27}{3.83} \\

DCP (TPAMI'23)
& \res{11.43}{0.71} & \res{0.06}{0.15} & \res{13.25}{1.13}
& \res{15.43}{1.15} & \res{0.32}{0.52} & \res{3.74}{1.24}
& \res{88.14}{0.15} & \res{85.97}{0.38} & \res{91.66}{0.35} \\

SMILE (TPAMI'24)
& \second{82.28}{1.39} & \second{73.27}{1.37} & \res{84.87}{0.48}
& \res{71.02}{4.44} & \res{58.53}{2.67} & \res{68.74}{1.79}
& \res{96.70}{0.14} & \res{92.83}{0.30} & \res{91.32}{0.27} \\

CAMERA (TPAMI'25)
& \res{80.95}{1.99} & \res{72.05}{1.50} & \second{86.56}{0.36}
& \second{80.87}{1.03} & \second{65.84}{1.64} & \second{75.21}{1.72}
& \second{99.77}{0.02} & \second{99.50}{0.06} & \second{99.25}{0.07} \\

PMIMC (TIP'25)
& \res{42.59}{2.43} & \res{27.16}{1.83} & \res{59.21}{1.53}
& \res{49.70}{2.30} & \res{32.90}{1.68} & \res{55.32}{1.30}
& \res{93.00}{1.28} & \res{86.13}{1.81} & \res{87.79}{3.09} \\

CPMN (NeurIPS'25)
& \res{32.67}{2.00} & \res{14.95}{3.02} & \res{43.98}{3.11}
& \res{65.10}{3.37} & \res{49.13}{2.82} & \res{63.60}{1.64}
& \res{47.52}{2.04} & \res{30.96}{1.02} & \res{41.65}{1.45} \\

GLGC (CVPR'26)
& \res{74.37}{2.90} & \res{61.54}{3.03} & \res{80.23}{1.36}
& \res{53.17}{2.29} & \res{33.22}{2.13} & \res{47.42}{1.66}
& \res{96.36}{0.28} & \res{92.11}{0.59} & \res{90.88}{0.65} \\

DIMVC-HIA (AAAI'26)
& \res{72.26}{2.98} & \res{61.16}{3.57} & \res{78.73}{1.90}
& \res{67.20}{5.51} & \res{49.12}{5.98} & \res{63.45}{3.28}
& NaN & NaN & NaN
\\


\textbf{Ours}
& \best{84.97}{1.24} & \best{77.14}{1.28} & \best{88.52}{0.71} 
& \best{84.67}{1.89} & \best{72.53}{1.90} & \best{80.38}{1.12}  
& \best{99.81}{0.02} & \best{99.57}{0.05} & \best{99.36}{0.07} \\


\midrule
\addlinespace[2pt]

\addlinespace[2pt]

\multirow{2}{*}{Method}
& \multicolumn{3}{c}{Reuters}
& \multicolumn{3}{c}{Caltech5V}
& \multicolumn{3}{c}{NUS-WIDE} \\

\cmidrule(lr){2-4}
\cmidrule(lr){5-7}
\cmidrule(lr){8-10}

& ACC & ARI & NMI
& ACC & ARI & NMI
& ACC & ARI & NMI \\

\midrule

CPSPAN (CVPR'23)
& \res{20.27}{0.86} & \res{0.13}{0.11} & \res{0.86}{0.20}
& \res{64.11}{4.76} & \res{45.12}{5.22} & \res{51.98}{3.66}
& \res{12.62}{0.88} & \res{2.04}{0.30} & \res{13.25}{0.53} \\

DCP (TPAMI'23)
& \res{19.43}{0.62} & \res{0.04}{0.11} & \res{0.69}{0.15}
& \res{31.51}{1.95} & \res{12.24}{3.00} & \res{18.57}{2.61}
& \res{8.42}{0.61} & \res{0.01}{0.05} & \res{7.46}{0.13} \\

PMIMC (TIP'25)
& \second{36.33}{1.60} & \second{10.99}{0.98} & \second{14.99}{0.98}
& \res{70.86}{4.62} & \second{58.17}{3.12} & \res{50.92}{4.60}
& \res{13.08}{0.53} & \res{3.34}{0.35} & \res{17.55}{0.58} \\

GLGC (CVPR'26)
& \res{35.25}{5.30} & \res{9.62}{3.83} & \res{12.59}{5.37}
& \second{73.74}{0.90} & \res{54.31}{0.87} & \second{62.13}{1.07}
& \res{14.49}{0.39} & \second{4.19}{0.35} & \second{18.72}{0.41} \\

DIMVC-HIA (AAAI'26)
& \res{17.02}{0.74} & \res{0.01}{0.03} & \res{0.10}{0.14}
& \res{66.41}{2.31} & \res{45.63}{6.40} & \res{54.74}{4.24}
& \second{15.44}{1.27} & \res{1.96}{0.77} & \res{8.62}{0.76} \\


\textbf{Ours}
& \best{52.87}{0.51} & \best{24.45}{0.48} & \best{30.31}{0.47} 
& \best{91.31}{0.41} & \best{83.34}{0.63} & \best{85.44}{0.56}
& \best{16.73}{0.37} & \best{6.05}{0.18} & \best{22.35}{0.38} \\

\bottomrule
\end{tabular}
\end{adjustbox}

\end{table*}



\begin{table*}[t]
\centering
\caption{Clustering performance (\%) under partially noisy and incomplete multi-view settings. The best results are shown in bold, and the second-best results are underlined.}
\label{tab:partial_noisy_incomplete}

\setlength{\tabcolsep}{3.6pt}
\renewcommand{\arraystretch}{1.08}
\small

\begin{adjustbox}{max width=\textwidth}
\begin{tabular}{@{}lccccccccc@{}}
\toprule



\multirow{2}{*}{Method}
& \multicolumn{3}{c}{DHA}
& \multicolumn{3}{c}{CUB}
& \multicolumn{3}{c}{Hdigit} \\

\cmidrule(lr){2-4}
\cmidrule(lr){5-7}
\cmidrule(lr){8-10}

& ACC & ARI & NMI
& ACC & ARI & NMI
& ACC & ARI & NMI \\

\midrule

CPSPAN (CVPR'23)
& \res{35.86}{1.66} & \res{20.04}{1.12} & \res{55.31}{0.82}
& \res{31.30}{2.91} & \res{14.53}{1.04} & \res{33.44}{2.47}
& \res{91.37}{0.89} & \res{81.96}{1.76} & \res{81.99}{1.34} \\

ProImp (IJCAI'23)
& \res{39.00}{2.75} & \res{23.78}{1.85} & \res{51.61}{2.39}
& \res{43.97}{2.56} & \res{27.06}{2.30} & \res{43.63}{2.84}
& \res{57.38}{3.34} & \res{46.94}{3.37} & \res{62.52}{1.55} \\

DCP (TPAMI'23)
& \res{11.97}{0.53} & \res{0.08}{0.13} & \res{13.34}{0.44}
& \res{14.53}{1.06} & \res{0.23}{0.19} & \res{4.51}{0.34}
& \res{78.79}{4.26} & \res{69.53}{6.33} & \res{79.53}{1.64} \\

SMILE (TPAMI'24)
& \second{78.99}{0.54} & \second{68.22}{1.33} & \second{82.07}{0.97}
& \res{65.30}{4.06} & \res{50.18}{2.23} & \res{62.77}{1.76}
& \res{95.37}{0.16} & \res{90.04}{0.34} & \res{88.55}{0.37} \\

CAMERA (TPAMI'25)
& \res{70.18}{3.36} & \res{57.04}{2.92} & \res{78.03}{1.35}
& \second{73.97}{1.19} & \second{55.15}{1.77} & \best{66.62}{1.21}
& \second{96.97}{0.16} & \second{93.39}{0.34} & \second{91.88}{0.40} \\

PMIMC (TIP'25)
& \res{39.71}{3.45} & \res{26.13}{3.64} & \res{58.43}{3.34}
& \res{30.87}{2.19} & \res{15.38}{3.26} & \res{34.55}{2.97}
& \res{51.26}{6.56} & \res{34.86}{8.44} & \res{50.34}{6.70} \\

CPMN (NeurIPS'25)
& \res{52.17}{1.75} & \res{32.37}{1.34} & \res{60.01}{0.67}
& \res{43.93}{2.16} & \res{23.63}{0.95} & \res{40.64}{2.02}
& \res{37.76}{1.38} & \res{18.48}{1.36} & \res{30.29}{2.54} \\

GLGC (CVPR'26)
& \res{61.90}{2.69} & \res{44.49}{3.65} & \res{67.98}{2.67}
& \res{33.77}{2.05} & \res{10.31}{2.34} & \res{28.89}{1.77}
& \res{88.29}{0.63} & \res{75.56}{1.32} & \res{75.08}{0.91} \\

DIMVC-HIA (AAAI'26)
& \res{50.02}{6.74} & \res{35.38}{5.30} & \res{60.92}{3.53}
& \res{16.27}{1.84} & \res{0.83}{0.79} & \res{5.75}{1.61}
& \res{14.47}{1.19} & \res{0.79}{0.30} & \res{2.88}{0.69} \\


\textbf{Ours}
& \best{79.50}{1.66} & \best{69.14}{1.96} & \best{83.96}{1.13}
& \best{74.93}{1.73} & \best{55.55}{1.44} & \second{66.07}{0.72}
& \best{98.09}{0.06} & \best{95.81}{0.13} & \best{94.64}{0.11} \\


\midrule
\addlinespace[2pt]


\multirow{2}{*}{Method}
& \multicolumn{3}{c}{Reuters}
& \multicolumn{3}{c}{Caltech5V}
& \multicolumn{3}{c}{NUS-WIDE} \\

\cmidrule(lr){2-4}
\cmidrule(lr){5-7}
\cmidrule(lr){8-10}

& ACC & ARI & NMI
& ACC & ARI & NMI
& ACC & ARI & NMI \\

\midrule

CPSPAN (CVPR'23)
& \res{19.90}{0.52} & \res{0.08}{0.14} & \res{0.77}{0.23}
& \res{63.59}{5.40} & \res{43.04}{6.46} & \res{49.24}{4.55}
& \res{12.41}{0.69} & \res{2.04}{0.40} & \res{12.71}{0.55} \\

DCP (TPAMI'23)
& \res{18.83}{0.30} & \res{0.03}{0.04} & \res{0.84}{0.19}
& \res{27.66}{2.78} & \res{6.75}{2.65} & \res{14.34}{3.06}
& \res{9.42}{0.35} & \res{0.04}{0.12} & \res{6.54}{0.64} \\

PMIMC (TIP'25)
& \res{20.25}{0.76} & \res{0.15}{0.16} & \res{0.86}{0.25}
& \res{29.39}{1.40} & \res{8.07}{1.11} & \res{13.68}{2.06}
& \res{8.82}{0.30} & \res{0.49}{0.10} & \res{9.27}{0.52} \\

GLGC (CVPR'26)
& \second{29.77}{2.93} & \second{5.12}{1.26} & \second{8.70}{1.91}
& \second{71.49}{7.37} & \second{52.47}{8.02} & \second{59.67}{5.99}
& \second{15.26}{0.89} & \second{4.52}{0.43} & \second{17.88}{0.32} \\

DIMVC-HIA (AAAI'26)
& \res{24.67}{1.89} & \res{1.89}{0.75} & \res{3.19}{0.83}
& \res{67.23}{5.17} & \res{45.10}{3.72} & \res{49.24}{2.70}
& \res{12.16}{0.37} & \res{1.93}{0.32} & \res{11.77}{0.45} \\


\textbf{Ours}
& \best{52.50}{1.06} & \best{24.28}{0.65} & \best{29.24}{0.50}
& \best{88.01}{0.67} & \best{77.23}{1.34} & \best{78.87}{1.27}
& \best{15.40}{0.35} & \best{4.92}{0.25} & \best{19.96}{0.38} \\

\bottomrule
\end{tabular}
\end{adjustbox}

\end{table*}

\begin{figure}[h]
    \centering
    \includegraphics[width=0.32\linewidth]{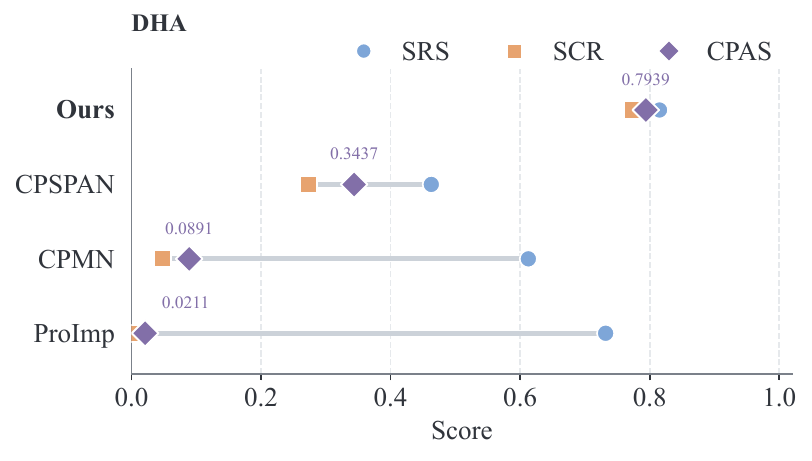}
    \hfill
    \includegraphics[width=0.32\linewidth]{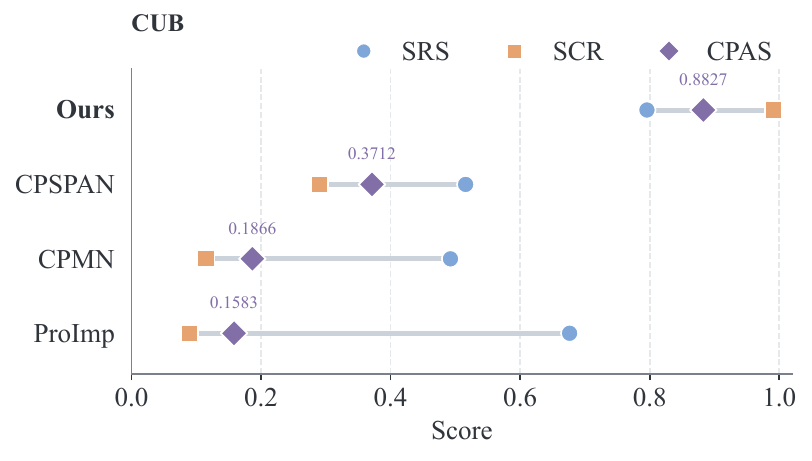}
    \hfill
    \includegraphics[width=0.32\linewidth]{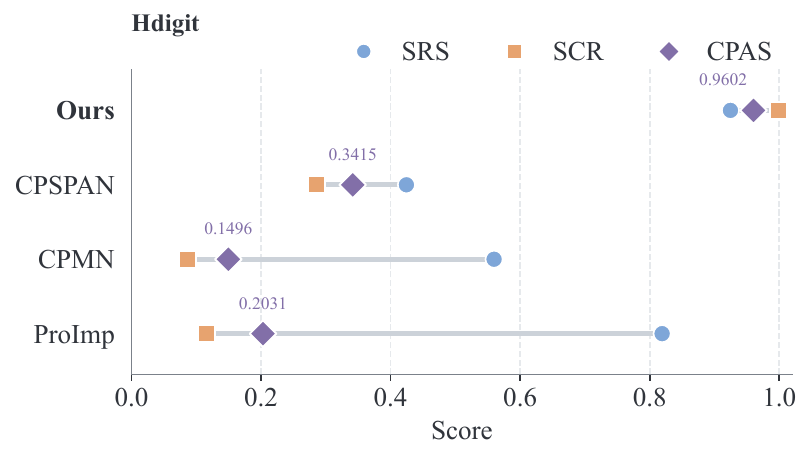}
    \caption{Prototype alignment under $50\%$ view incompleteness. Circles,
    squares, and diamonds denote SRS, SCR, and CPAS, respectively; connecting
    lines show the SRS--SCR gap.}
    \label{CSPA}
\end{figure}
 

\subsection{Performance Comparison (\textbf{Q1})}
\label{Section_Performance}
To answer \textbf{Q1}, we compare ReCAP with representative baselines under incomplete, noisy, and compound incomplete-and-noisy settings, with the corresponding degradation rates set to $0.5$. As shown in \Cref{tab:partial_incomplete,tab:partial_noisy,tab:partial_noisy_incomplete}, under view incompleteness, ReCAP achieves the best ARI and NMI on all six
datasets and the best ACC on five of them. In particular, it improves ACC
over the strongest competitors by 7.20, 8.94, and 8.43 percentage points
on CUB, Reuters, and Caltech5V, respectively. On NUS-WIDE, although its ACC
is slightly lower than the best result, ReCAP achieves the highest ARI and
NMI with a lower ACC variance. Under feature noise, ReCAP obtains the best
results across all dataset--metric combinations; under compound
degradation, it remains best in all but one case while maintaining generally
low variances. Results under fully degraded settings and varying degradation
rates are provided in Appendix~\ref{Appendix_Comparison}.

\subsection{Model Discussion (\textbf{Q2})}
\label{Section_Prototype_Alignment}

\paragraph{Semantic and Structural Alignment.}
 We assess cross-view prototype correspondences using SRS, SCR, and CPAS (\Cref{eq:cpas}). As shown in~\Cref{CSPA}, ReCAP scores highest on Hdigit, DHA, and CUB. Although competing prototype-based methods maintain moderate SRS, their lower SCR reflects weaker correspondence certainty and reciprocity. Consequently, ReCAP attains higher CPAS by better preserving both semantic reliability and structural reciprocity.

\begin{figure}[h]
    \centering
    \includegraphics[width=0.32\linewidth]{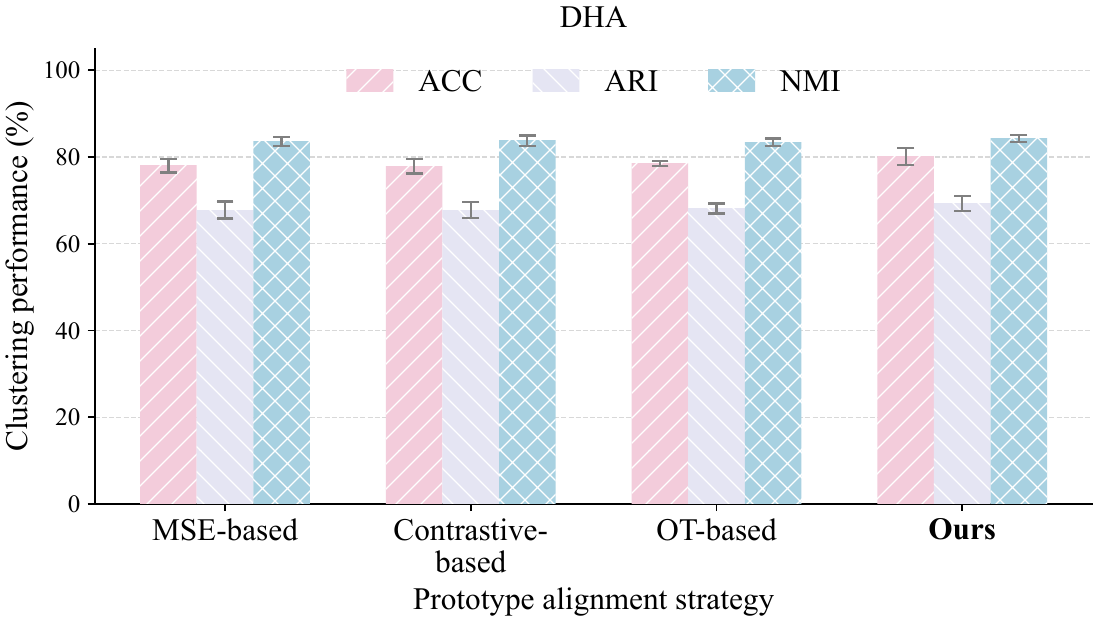}
    \hfill
    \includegraphics[width=0.32\linewidth]{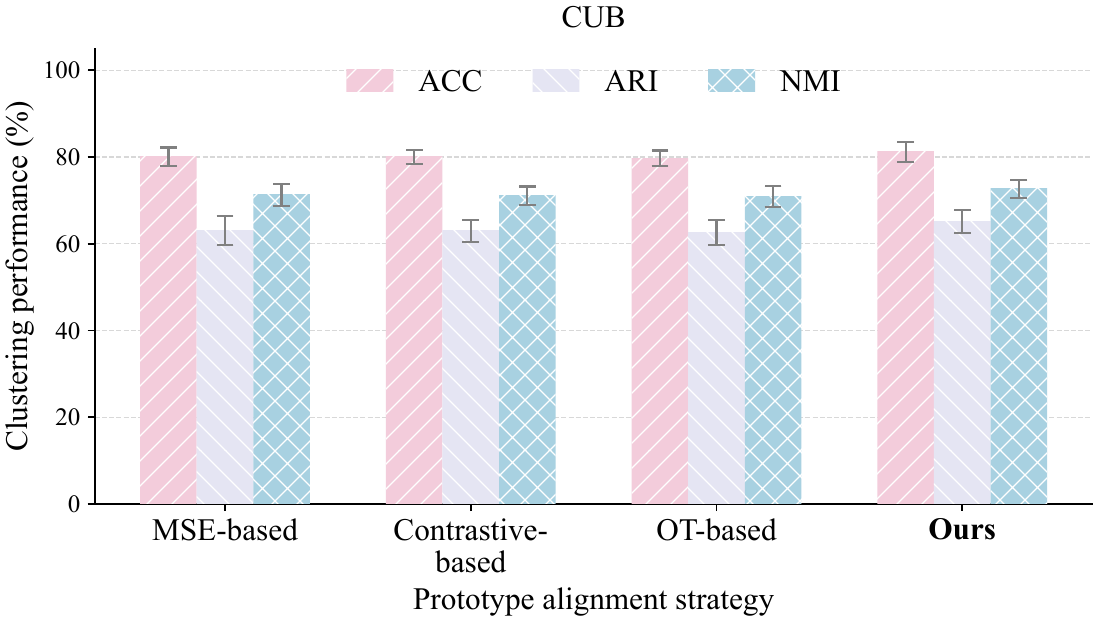}
    \hfill
    \includegraphics[width=0.32\linewidth]{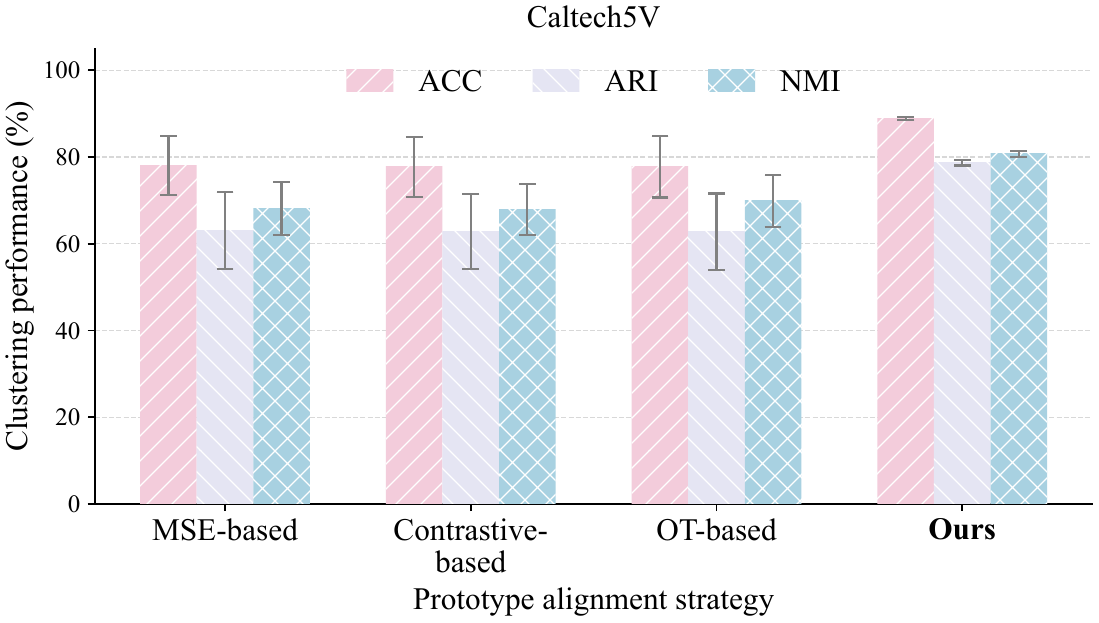}
    \caption{Comparison of prototype alignment replacement strategies in the PCC module.}
    \label{fig:pcc_replacement}
\end{figure}

\paragraph{Prototype Alignment Strategy Ablation.}
We replace PCC with MSE-, Contrastive-, and OT-based objectives while
keeping all other components fixed. As shown in
\Cref{fig:pcc_replacement}, PCC performs best across all datasets and
metrics, exceeding the strongest alternative by over 10 percentage points on Caltech5V while substantially reducing variance. These results demonstrate that PCC establishes more reliable cross-view prototype correspondences, thereby improving clustering robustness.

\paragraph{Effect of Sample-Mediated Cyclic Transitions.}
To assess whether sample representations provide a useful semantic bridge,
we compare the proposed sample-mediated cycle with a direct prototype
cycle. As shown in \Cref{tab:transition_path}, the sample-mediated cycle
consistently improves ACC, ARI, NMI, and CPAS across all three datasets.
The gains are particularly pronounced on Caltech5V, where ACC, ARI, and
NMI increase by 10.99, 15.64, and 12.77 percentage points, respectively,
with substantially lower variance. These results suggest that sample-mediated propagation yields more reliable cross-view transitions than direct prototype cycles.
\begin{table}[h]
\centering
\caption{
Direct vs. sample-mediated prototype cycles under the partially incomplete setting.
}
\label{tab:transition_path}
\small
\setlength{\tabcolsep}{5pt}
\renewcommand{\arraystretch}{1.12}
\resizebox{\linewidth}{!}{
\begin{tabular}{cccccccc}
\toprule
Dataset & Transition Path
& ACC (\%)
& ARI (\%)
& NMI (\%)
& SRS
& SCR
& CPAS \\
\midrule

\multirow{2}{*}{Caltech5V}
& Direct prototype cycle
& \res{77.90}{7.10}
& \res{63.02}{8.80}
& \res{67.95}{5.94}
& {0.7090}
& {0.8479}
& {0.7722} \\
& Sample-mediated cycle
& \best{88.89}{0.40}
& \best{78.66}{0.64}
& \best{80.72}{0.64}
& \textbf{0.8010}
& \textbf{0.8945}
& \textbf{0.8452} \\
\addlinespace[2pt]

\multirow{2}{*}{Reuters}
& Direct prototype cycle
& \res{48.10}{2.56}
& \res{20.09}{2.04}
& \res{24.59}{2.53}
& {0.3711}
& {0.9448}
& {0.5329} \\
& Sample-mediated cycle
& \best{53.42}{1.72}
& \best{24.78}{1.95}
& \best{29.82}{2.01}
& \textbf{0.5700}
& \textbf{0.9991}
& \textbf{0.7259} \\
\addlinespace[2pt]

\multirow{2}{*}{CUB}
& Direct prototype cycle
& \res{79.37}{1.39}
& \res{61.90}{1.90}
& \res{70.31}{1.71}
& {0.7752}
& {0.8876}
& {0.8276} \\
& Sample-mediated cycle
& \best{81.17}{2.29}
& \best{65.06}{2.66}
& \best{72.62}{2.01}
& \textbf{0.7957}
& \textbf{0.9911}
& \textbf{0.8827} \\
\bottomrule
\end{tabular}
}
\end{table}

{ 
\paragraph{Component-wise Analysis of Prototype Calibration.}
To isolate the contributions of individual calibration mechanisms,
we consider four variants: (i) \textbf{Cross-view PRW} returns to source prototypes through samples from another view with sample-level visitation; (ii) \textbf{Sample-level visitation} retains the full cross-view prototype cycle but applies visitation regularization at the sample level; (iii) \textbf{Return to $v$ only} and
\textbf{Return to $u$ only} retain a single-direction return loss with bidirectional prototype-level visitation. The results are reported in \Cref{tab:component_ablation}.

Under identical sample-level visitation regularization, the complete cross-view cycle improves ACC over Cross-view PRW by 3.79 and 0.90 percentage points on Caltech5V and CUB, respectively. Full ReCAP further improves ACC by 4.75 and 1.00 percentage points over Cross-view PRW, with higher SCR, indicating stronger structural reciprocity. Compared with Sample-level visitation, ReCAP achieves comparable or better clustering performance and higher SCR and CPAS, supporting the role of prototype-level visitation regularization in structural calibration. Moreover, the single-direction return variants achieve clustering performance close to full ReCAP but yield lower SCR and CPAS, suggesting that bidirectional return constraints improve the structural consistency of cross-view prototype correspondences.
}

\begin{table}[t]
\centering
\caption{Component-wise ablation of prototype calibration under the partially incomplete setting.}
\label{tab:component_ablation}
\small
\setlength{\tabcolsep}{5pt}
\renewcommand{\arraystretch}{1.12}
\resizebox{\linewidth}{!}{
\begin{tabular}{cccccccc}
\toprule
Dataset & Variant
& ACC (\%)
& ARI (\%)
& NMI (\%)
& SRS
& SCR
& CPAS \\
\midrule

\multirow{5}{*}{Caltech5V}
& Cross-view PRW
& \res{84.14}{0.63}
& \res{70.54}{1.67}
& \res{75.01}{1.31}
& \textbf{0.8035}
& \underline{0.8389}
& \underline{0.8190} \\

& Sample-level visitation
& \res{87.93}{1.58}
& \res{76.86}{3.05}
& \res{79.07}{2.45}
& \textbf{0.8035}
& 0.7493
& 0.7752 \\

& Return to \(v\) only
& \second{88.66}{0.82}
& \second{78.24}{1.64}
& \second{80.18}{1.37}
& 0.8006
& 0.7492
& 0.7738 \\

& Return to \(u\) only
& \res{88.44}{0.95}
& \res{77.82}{1.78}
& \res{79.77}{1.35}
& 0.7987
& 0.7471
& 0.7717 \\

& \textbf{Ours}
& \best{88.89}{0.40}
& \best{78.66}{0.64}
& \best{80.72}{0.64}
& \underline{0.8010}
& \textbf{0.8945}
& \textbf{0.8452} \\

\midrule

\multirow{5}{*}{CUB}
& Cross-view PRW
& \res{80.17}{0.43}
& \res{63.08}{0.68}
& \res{71.15}{1.08}
& \underline{0.8105}
& \underline{0.9006}
& \underline{0.8532} \\

& Sample-level visitation
& \second{81.07}{2.49}
& \second{64.92}{3.42}
& \res{72.47}{2.66}
& \textbf{0.8138}
& 0.8134
& 0.8136 \\

& Return to \(v\) only
& \res{80.63}{2.55}
& \res{64.49}{3.17}
& \best{72.64}{2.02}
& 0.8102
& 0.8114
& 0.8108 \\

& Return to \(u\) only
& \res{79.53}{2.93}
& \res{63.79}{2.84}
& \res{72.09}{1.82}
& 0.8060
& 0.8052
& 0.8056 \\

& \textbf{Ours}
& \best{81.17}{2.29}
& \best{65.06}{2.66}
& \second{72.62}{2.01}
& 0.7957
& \textbf{0.9911}
& \textbf{0.8827} \\

\bottomrule
\end{tabular}
}
\end{table}

\noindent\textbf{Additional Experiments.}
We provide further experiments, including component ablations and evaluations of cyclic prototype calibration (Appendix~\ref{Appendix_Ablation}); sensitivity and robustness (Appendix~\ref{Appendix_hyperparameters}); convergence and computational
efficiency (Appendix~\ref{Appendix_Covergence}); and qualitative results (Appendix~\ref{Appendix_Visualization}).

\section{Conclusion}
In this work, we investigated cross-view prototype alignment for incomplete
and noisy multi-view clustering and characterized correspondence ambiguity
in terms of prototype reciprocity and coverage. To address this issue, we
proposed ReCAP, a prototype calibration framework based on reciprocal
cyclic transitions. Its cyclic-return objective promotes reciprocal
cross-view correspondences, while visitation regularization prevents the
marginal transition distribution from collapsing onto a few prototypes.
Together, these objectives facilitate the discovery of a shared clustering
structure without imputing missing views. Experiments on six widely used multi-view datasets demonstrate that ReCAP achieves competitive or superior clustering performance under incomplete, noisy, and compound degradation settings. These results establish reciprocal cyclic calibration as an effective alternative to conventional pairwise prototype matching.

\subsubsection*{Acknowledgments}
This work was supported by the Natural Science Foundation of Fujian Province (No. 2024J01067), the  National Natural Science Foundation of China (No. U1805263), and the Provincial Artificial Intelligence Project of the Fujian Provincial Department of Industry and Information Technology (No. FJ-AI-2026-M-018).


\subsection*{AI use statement}
In this work, we used LLMs to assist with the translation, proofreading, and light language refinement of the manuscript. We also used LLMs to help identify potential bugs in the code and improve the clarity of mathematical derivations. All AI-assisted content was manually reviewed and verified by the authors, and we take full responsibility for the final content of this work.

\subsection*{Reproducibility statement}

We provide detailed descriptions of the datasets, experimental settings, implementation details, and hyperparameter configurations in the main text and Appendix. Additional ablation studies, sensitivity analyses, and theoretical derivations are also included in the Appendix. The code repository contains the implementation of the main components of our method and supports end-to-end training and evaluation on a representative dataset.

\bibliography{iclr2027_conference}
\bibliographystyle{iclr2027_conference}

\clearpage
\appendix
\startcontents[appendix]

\begingroup
\setlength{\parindent}{0pt}

{\Huge\bfseries Appendix\par}

\vspace{1.2em}

{\LARGE\bfseries Table of Contents\par}

\vspace{0.15em}
\noindent\rule{\linewidth}{0.5pt}
\vspace{0.45em}

\printcontents[appendix]{app}{1}{}

\vspace{0.35em}
\noindent\rule{\linewidth}{0.5pt}

\endgroup

 
\section{Notation and Terminology}
\label{Appendix_Notation}

Throughout this paper, we use the following notation:

\begin{description}[
    leftmargin=2.6cm,
    labelwidth=2.2cm,
    labelsep=0.4cm,
    font=\normalfont
]
    \item[$N$] Number of samples.
    \item[$V$] Number of views.
    \item[$K$] Number of prototypes or clusters. 
    \item[$C$] Number of ground-truth classes.
    \item[$\Omega_v$] Set of observed samples in view $v$.
    \item[$\mathbf{x}_{i}^{(v)}$] The \(i\)-th raw input sample in the \(v\)-th view  
    \item[$\mathbf{z}_i^{(v)}$] Latent representation of sample $i$ in view $v$.
    \item[$\mathbf{c}_k^{(v)}$] Prototype $k$ in view $v$.
    \item[$q_{ik}^{(v)}$] Soft assignment of sample $i$ to prototype $k$.
    \item[$\mathbf{h}_k^{(v)}$] Class-semantic distribution of prototype $k$.
    \item[$s_{kl}^{(v,u)}$] Semantic similarity between cross-view prototypes.
    \item[$\mathbf{A}^{(v\rightarrow u)},\mathbf{B}^{(u\rightarrow v)}$] Prototype transition matrix from view $v$ to view $u$, or vice versa. 
\end{description}

\clearpage

\section{A Conditional Lower Bound on Semantically Consistent Transition Mass}
\label{appendix_proposition_2}
{ We derive a conditional lower bound on semantically consistent cross-view prototype transition mass in terms of the cycle return probability.
\begin{tcolorbox}[
    colback=gray!10,
    colframe=gray!50,
    boxrule=0.5pt,
    arc=2mm,
    left=2mm,
    right=2mm,
    top=1mm,
    bottom=1mm
]
\begin{proposition}[{ A Lower Bound on Semantically Consistent Transition Masss}]
{  \label{Proposition_2}
 Let \(A\in\mathbb{R}^{K_v\times K_u}\) and \(B\in\mathbb{R}^{K_u\times K_v}\) be the row-stochastic prototype transition matrices for \(v\to u\) and \(u\to v\). For a nonempty prototype \(i\) in view \(v\), let \(S_i\) contain the nonempty prototypes in view \(u\) with the same majority ground-truth class. Write \(p_i=\sum_{j\in S_i}A_{ij}\) for the semantically consistent transition mass and \(R_i=(AB)_{ii}\) for the cycle return probability.}

{ If there exists \(\varepsilon\in[0,1)\) such that \(B_{ji}\leq\varepsilon\) for every \(j\notin S_i\), then
\[
{
p_i \geq \left[\frac{R_i-\varepsilon}{1-\varepsilon}\right]_+,
\qquad [x]_+=\max\{x,0\}.
}
\]
For \(R_i>0\), writing \(\ell_i=-\log R_i\) gives the equivalent bound \(\big[(e^{-\ell_i}-\varepsilon)/(1-\varepsilon)\big]_+\). As long as the assumption holds with the same \(\varepsilon\), decreasing the cycle return loss weakly increases this lower bound, with a strict increase in the regime \(R_i>\varepsilon\).}

\end{proposition}
\end{tcolorbox}

\begin{proof} 
Split the return probability according to whether the intermediate target belongs to \(S_i\). Using \(B_{ji}\leq1\) for \(j\in S_i\) and \(B_{ji}\leq\varepsilon\) for \(j\notin S_i\), we obtain
\begin{equation}\label{eq:Ri-bound}
\begin{aligned}
R_i
&=\sum_{j\in S_i} A_{ij}B_{ji}
  +\sum_{j\notin S_i} A_{ij}B_{ji}\\
&\leq p_i+\varepsilon(1-p_i)
 =\varepsilon+(1-\varepsilon)p_i.
\end{aligned}
\end{equation}

Since \(1-\varepsilon>0\) and \(p_i\geq0\), it follows that

\begin{equation}\label{eq:pi-bound}
p_i \ge \left[\frac{R_i-\varepsilon}{1-\varepsilon}\right]_+ = \left[\frac{e^{-\ell_i}-\varepsilon}{1-\varepsilon}\right]_+, \qquad [x]_+ = \max\{0,x\}.
\end{equation}

Equivalently, the probability mass assigned to semantically inconsistent targets satisfies
\begin{equation}
    1-p_i\leq \min\left\{1,\frac{1-R_i}{1-\varepsilon}\right\}.
\end{equation}
For fixed \(\varepsilon\) satisfying the assumption, lowering the cycle loss tightens the bound when \(R_i>\varepsilon\). 
\end{proof}
}

\section{Proof of Prototype-Level Cyclic Returnability Guarantee}
\label{Appendix_Proposition_1}

Proposition~\ref{Proposition_1} establishes an upper bound on the
deviation of the cyclic transition matrices from the identity matrix in
terms of the return loss. We provide its proof below.

\begin{proof}
Consider either cyclic transition matrix
$\mathbf{T}\in\mathbb{R}^{K\times K}$.
Since $\mathbf{T}$ is non-negative and row-stochastic, it satisfies
\begin{equation}
T_{ij}\geq0,
\qquad
\sum_{j=1}^{K}T_{ij}=1.
\end{equation}

For each row $i$, we have

\begin{equation}
\begin{split}
\sum_{j=1}^{K} \left|T_{ij}-\delta_{ij}\right| &= |T_{ii}-1| + \sum_{j\neq i}|T_{ij}| \\
&= (1-T_{ii}) + \sum_{j\neq i}T_{ij} \\
&= 2(1-T_{ii})
\end{split}
\end{equation}

where $\delta_{ij}$ denotes the Kronecker delta. Summing over all
rows yields
\begin{equation}
\left\|\mathbf{T}-\mathbf{I}_K\right\|_{1,\mathrm{entry}}
=
2\sum_{i=1}^{K}(1-T_{ii})
=
2\left(K-\operatorname{Tr}(\mathbf{T})\right).
\end{equation}

For $0<T_{ii}\leq1$, the inequality
$-\log T_{ii}\geq1-T_{ii}$ gives

\begin{equation}
\begin{aligned}
-\frac{1}{K}\sum_{i=1}^{K}\log T_{ii}
&\geq
\frac{1}{K}\sum_{i=1}^{K}(1-T_{ii})\\
&=
\frac{1}{2K}
\left\|\mathbf{T}-\mathbf{I}_K\right\|_{1,\mathrm{entry}}.
\end{aligned}
\end{equation}

Applying this inequality separately to
$\mathbf{T}^{(v)}$ and $\mathbf{T}^{(u)}$ gives
\begin{equation}\label{eq:ret-bound-vu}
\begin{aligned}
\frac{1}{2K}
\left\|\mathbf{T}^{(v)}-\mathbf{I}_K\right\|_{1,\mathrm{entry}}
&\leq
\mathcal{L}_{\mathrm{ret}}^{(v)},\\
\frac{1}{2K}
\left\|\mathbf{T}^{(u)}-\mathbf{I}_K\right\|_{1,\mathrm{entry}}
&\leq
\mathcal{L}_{\mathrm{ret}}^{(u)}.
\end{aligned}
\end{equation}

Adding the two inequalities and using
\begin{equation}
\mathcal{L}_{\mathrm{ret}}
=
\frac{1}{2}
\left(
\mathcal{L}_{\mathrm{ret}}^{(v)}
+
\mathcal{L}_{\mathrm{ret}}^{(u)}
\right)
\end{equation}
yields
\begin{equation}
\frac{1}{4K}
\left(
\left\|\mathbf{T}^{(v)}-\mathbf{I}_K\right\|_{1,\mathrm{entry}}
+
\left\|\mathbf{T}^{(u)}-\mathbf{I}_K\right\|_{1,\mathrm{entry}}
\right)
\leq
\mathcal{L}_{\mathrm{ret}}.
\end{equation}

Therefore, if $\mathcal{L}_{\mathrm{ret}}\rightarrow0$, both
non-negative deviation terms must converge to zero. Hence,
\begin{equation}
\mathbf{T}^{(v)}\rightarrow\mathbf{I}_K,
\qquad
\mathbf{T}^{(u)}\rightarrow\mathbf{I}_K.
\end{equation}
\end{proof}

\section{Proof of Reciprocity in the Zero-Loss Limit}
\label{Appendix_Corollary_1}

\begin{proof}
For notational simplicity, let
$\mathbf{A}$ and $\mathbf{B}$ denote
$\mathbf{A}^{(v\rightarrow u)}$ and
$\mathbf{B}^{(u\rightarrow v)}$, respectively.
By construction, both matrices are non-negative and row-stochastic.

Consider a sequence of model states satisfying
$\mathcal{L}_{\mathrm{ret}}\rightarrow0$, along which
\begin{equation}
\mathbf{A}\rightarrow\mathbf{A}_{\star},
\qquad
\mathbf{B}\rightarrow\mathbf{B}_{\star}.
\end{equation}
Since the set of non-negative row-stochastic matrices is closed,
$\mathbf{A}_{\star}$ and $\mathbf{B}_{\star}$ remain non-negative
and row-stochastic.

By Proposition~\ref{Proposition_1},
\begin{equation}
\mathbf{A}\mathbf{B}\rightarrow\mathbf{I}_K,
\qquad
\mathbf{B}\mathbf{A}\rightarrow\mathbf{I}_K.
\end{equation}
By continuity of matrix multiplication, it follows that
\begin{equation}
\mathbf{A}_{\star}\mathbf{B}_{\star}
=
\mathbf{I}_K,
\qquad
\mathbf{B}_{\star}\mathbf{A}_{\star}
=
\mathbf{I}_K.
\label{eq:inverse_limits}
\end{equation}

Let $\mathbf b_{\star,k}^{\top}$ denote the $k$-th row of
$\mathbf{B}_{\star}$. The $i$-th row of
$\mathbf{A}_{\star}\mathbf{B}_{\star}=\mathbf{I}_K$ satisfies
\begin{equation}
\mathbf e_i^{\top}
=
\sum_{k=1}^{K}
[\mathbf{A}_{\star}]_{ik}
\mathbf b_{\star,k}^{\top}.
\label{eq:convex_rows}
\end{equation}
Because $\mathbf{A}_{\star}$ is row-stochastic, the right-hand side
of \eqref{eq:convex_rows} is a convex combination of the rows of
$\mathbf{B}_{\star}$, each of which is a probability vector.
Since $\mathbf e_i$ is an extreme point of the probability simplex,
\begin{equation}
[\mathbf{A}_{\star}]_{ik}>0
\quad\Longrightarrow\quad
\mathbf b_{\star,k}^{\top}
=
\mathbf e_i^{\top}.
\label{eq:extreme_point}
\end{equation}

Equation~\ref{eq:inverse_limits} implies that
$\mathbf{B}_{\star}$ is invertible and therefore cannot contain
duplicate rows. Hence, for each $i$, there is exactly one index
$\pi(i)$ for which
$[\mathbf{A}_{\star}]_{i,\pi(i)}>0$.
Since each row of $\mathbf{A}_{\star}$ sums to one,
\begin{equation}
[\mathbf{A}_{\star}]_{i,\pi(i)}=1,
\qquad
\mathbf b_{\star,\pi(i)}^{\top}
=
\mathbf e_i^{\top}.
\end{equation}

Distinct source indices must correspond to distinct target indices;
otherwise, the same row of $\mathbf{B}_{\star}$ would equal two
different standard basis vectors. Thus, $\pi$ is a bijection over
$\{1,\ldots,K\}$, and there exists a permutation matrix
$\boldsymbol{\Pi}^{(v\rightarrow u)}$ such that
\begin{equation}
\mathbf{A}_{\star}
=
\boldsymbol{\Pi}^{(v\rightarrow u)}.
\end{equation}
Finally, by \eqref{eq:inverse_limits},
\begin{equation}
\mathbf{B}_{\star}
=
\left(\boldsymbol{\Pi}^{(v\rightarrow u)}\right)^{-1}
=
\left(\boldsymbol{\Pi}^{(v\rightarrow u)}\right)^{\top}.
\end{equation}
\end{proof}

\section{Detailed Information About The Datasets}
\label{Appendix_Datasets}
We employ six widely used open-source datasets, including DHA, CUB, Hdigit, Caltech5V, Reuters, and NUS-WIDE. The detailed information is presented as follows: 
\begin{itemize}
    \item \textbf{CUB}. CUB is a typical image--text multimodal dataset. We use a commonly adopted multi-view subset containing 600 samples from 10 categories with two views. The first view consists of 1,024-dimensional visual features that characterize the appearance, shape, and texture of bird images, while the second view contains 300-dimensional textual semantic features derived from the corresponding descriptions. The two views represent the same objects from visual and linguistic modalities, providing complementary cross-modal information.
    \item \textbf{DHA}. DHA (Depth-included Human Action) is a multimodal dataset for human action recognition. The version used in our experiments contains 483 samples from 23 action categories with two views. The two views are represented by 110-dimensional depth features and 6,144-dimensional RGB visual features, respectively. The depth view mainly captures spatial structure, body contours, and pose variations, whereas the RGB view describes appearance, texture, and motion information, providing complementary descriptions of human actions across modalities.
    
    \item \textbf{Hdigit}. Hdigit is a two-view handwritten digit dataset constructed from MNIST and USPS, containing 10,000 samples from 10 digit classes. The first view consists of 784-dimensional MNIST features corresponding to $(28\times28)$ grayscale handwritten digit images, while the second view contains 256-dimensional USPS features corresponding to $(16\times16)$ digit images. Although the two views share the same class semantics, they exhibit noticeable differences in image resolution, handwriting style, and data distribution, making Hdigit suitable for evaluating cross-domain multi-view representation learning.
    
    \item \textbf{Caltech5V}. Caltech5V is a multi-view image dataset derived from Caltech image data. The version used in our experiments contains 1,400 samples from 7 categories with five views. These views are represented by different visual descriptors, including 40-dimensional Wavelet Moments (WM), 254-dimensional CENTRIST, 1,984-dimensional Histogram of Oriented Gradients (HOG), 512-dimensional GIST, and 928-dimensional Local Binary Pattern (LBP) features. They characterize the same image from complementary perspectives, including texture, local structure, edges and shapes, global scene structure, and local texture patterns.

    \item \textbf{NUS-WIDE}. NUS-WIDE is a large-scale Web image dataset. We use a multi-view subset containing 2,000 samples from 31 categories with five views. The five views consist of 65-dimensional Color Histogram (CH), 226-dimensional Color Moments (CM), 145-dimensional Color Correlogram (CORR), 74-dimensional Edge Distribution Histogram (EDH), and 129-dimensional Wavelet Texture (WT) features. These descriptors characterize complementary visual properties, including color distribution, color statistics, spatial color correlations, edge structures, and texture information.
    
    \item \textbf{Reuters}. Reuters is a representative multilingual multi-view text dataset. The Reuters version used in our experiments contains 1,200 samples from 6 categories with five views, where each view is represented by a 2,000-dimensional text feature vector. The five views correspond to English, French, German, Italian, and Spanish documents. Although the language-specific views differ substantially in vocabulary space and linguistic expression, they convey the same underlying news semantics, making the dataset suitable for evaluating cross-view semantic consistency across heterogeneous language spaces.

\end{itemize}

\section{Detailed information on the compared methods}
\label{Appendix_Baseline}
We compare our method with several state-of-the-art methods. The detailed information is presented as follows:
\begin{itemize}
    \item \textbf{CPSPAN}. CPSPAN \citep{CPSPAN} is a deep incomplete multi-view clustering method that jointly performs sample- and prototype-level alignment. It uses pair-observed samples as proxy supervision to establish instance correspondences and employs prototype alignment to mitigate distribution shifts caused by missing observations, thereby learning consistent clustering structures from incomplete data. \textbf{The method supports multi-view datasets with more than two views.}

    \item \textbf{ProImp}. ProImp \citep{ProImp} is a prototype-based imputation method for incomplete multi-view clustering. It employs a dual-stream network with attention and contrastive learning to capture view-specific prototypes and sample-to-prototype relationships. Missing information is reconstructed using prototypes from the unavailable view and relationships transferred from observed views, preserving instance commonality and view versatility. \textbf{The method is restricted to datasets with exactly two views.}
    
    \item \textbf{DCP}. DCP \citep{DCP} provides an information-theoretic framework for cross-view consistency learning and missing-view recovery. It maximizes cross-view mutual information through contrastive learning while recovering missing information via dual prediction with conditional-entropy minimization, integrating representation learning and data recovery into a unified framework. \textbf{The method supports multi-view datasets with more than two views.}
    
    \item \textbf{SMILE}. SMILE \citep{SMILE} is designed for fully incomplete multi-view clustering without requiring paired samples. It exploits invariant semantic distributions shared across views to reduce distribution discrepancies and learn consensus semantics, which are subsequently used to realign defective instances and obtain a unified clustering structure under missing-instance and missing-correspondence scenarios. \textbf{Following the requirements of its original implementation, this baseline is evaluated only on two-view datasets, and remains applicable under fully incomplete settings with a missing rate of \(1.0\).}
    
    \item \textbf{CAMERA}. CAMERA \citep{CAMERA} addresses incomplete multi-view representation learning through community structures. It introduces community commonality to improve view-specific cluster compactness and community versatility to preserve view diversity. These properties are incorporated into a dual-stream network to balance sample restoration, cross-view alignment, and view-specific information preservation. \textbf{The method is restricted to datasets with exactly two views, and remains applicable under fully incomplete settings with a missing rate of \(1.0\).}
    
    \item \textbf{PMIMC}. PMIMC \citep{PMIMC} addresses prototype misalignment and imputation instability in incomplete multi-view clustering. It employs relational consistency learning to reduce cross-view heterogeneity and robust prototype contrastive learning to alleviate prototype misalignment. Prototype-based imputation further improves the reliability of missing-view recovery under high missing rates. \textbf{The method supports multi-view datasets with more than two views.}
    
    \item \textbf{CPMN}. CPMN \citep{CPMN} targets fully incomplete multi-view clustering without cross-view correspondences. It employs correspondence-free graph contrastive learning based on mutual \(k\)-nearest neighbors to capture intrinsic structures and initialize view-specific prototypes. Cross-view prototype graph matching then resolves category-level semantic misalignment, followed by prototype-aware contrastive learning to enhance semantic consistency. \textbf{The method is restricted to datasets with exactly two views, and remains applicable under fully incomplete settings with a missing rate of \(1.0\).}
    
    \item \textbf{GLGC}. GLGC \citep{GLGC} provides a unified contrastive learning framework for incomplete and noisy multi-view clustering without explicit imputation. It constructs a global affinity graph to discover additional semantically related pairs and employs local-graph weighted contrastive learning to strengthen reliable cross-view pairs while suppressing noise-contaminated ones, improving robustness under compound degradation. \textbf{The method supports multi-view datasets with more than two views, and remains applicable under fully incomplete settings with a missing rate of \(1.0\).}
    
    \item \textbf{DIMVC-HIA}. DIMVC-HIA \citep{DIMVC-HIA} addresses incomplete multi-view clustering through hierarchical imputation and semantic alignment. It estimates missing cluster assignments using cross-view contrastive similarities and reconstructs missing latent features from intra-view, intra-cluster statistics. Energy-based semantic alignment and contrastive assignment alignment further enhance cluster compactness and cross-view consistency. \textbf{The method supports multi-view datasets with more than two views.}
\end{itemize}

For all methods, hyperparameters follow the tuning strategies specified in their original papers. We use identical view-missing and feature-noise generation mechanisms across methods. Each method is independently run five times with different random seeds, and the mean and standard deviation are reported.

\section{Detailed information on the experimental settings}
\label{Appendix_Setting}
This section provides the details of the experimental setup, as follows:

\begin{itemize}
    \item \textbf{Network Architecture}. ReCAP employs an MLP-based autoencoder architecture, with the feature layer dimensions set to: $ d_v \to 1024 \to 1024 \to 1024 \to d$, $d = 128$. Meanwhile, the model maintains a learnable prototype matrix of size $K\times d$ for each of the $V$ views, which is used to store and update the view-specific cluster prototypes.

    \item \textbf{Training Strategy.} We first pretrain the MLP for warm-up and then proceed to the formal training stage. The learning rate is updated using a cosine annealing schedule implemented by  \texttt{CosineAnnealingLR}~\citep{CosineLR} and the initial learning rate is set to $1\times10^{-4}$. Select Adam as the optimizer \citep{kingma2014adam}. For DHA, we instead use a fixed learning rate of $1\times10^{-4}$ throughout training. Before prototype alignment, the model first undergoes a feature aggregation warm-up stage to obtain stable latent representations. We first warm up representation learning for $20$ epochs, followed by a $50$-epoch curriculum phase during which the loss weights are progressively adjusted.

    \item \textbf{Data degradation protocol}. We evaluate ReCAP under incomplete (I), noisy (N), and compound incomplete--noisy (IN) settings. Before degradation, the features of each view are normalized independently. Given a degradation rate $r\in[0,1]$, we randomly select $\lfloor rN\rfloor$ instances without replacement for each active degradation.
    
    For the incomplete setting, each selected instance is assigned a nontrivial binary observation mask, such that at least one view is observed and at least one view is missing. Formally,  $1\leq\sum_{v=1}^{V}W_i^{(v)}\leq V-1$ for every selected incomplete instance. Missing observations are zero-filled, while the observation mask is provided to the model to exclude unavailable views from training. For the noisy setting, one view is randomly selected for each noisy instance and corrupted by additive Gaussian noise: 
   \( \widetilde{\mathbf{x}}_i^{(v)}
    =
    \mathbf{x}_i^{(v)}
    +
    \boldsymbol{\epsilon}_i^{(v)},
    \qquad
    \boldsymbol{\epsilon}_i^{(v)}
    \sim
    \mathcal{N}(\mathbf{0},\sigma^2\mathbf{I}),\)
    where $\sigma=0.1$. The remaining views are unchanged, and the noise
    locations are not provided to the model.  For the compound IN setting, the incomplete and noisy subsets are sampled independently, each at rate $r$, and their overlap is allowed. Missingness  is applied first, after which Gaussian noise is injected only into observed views. Thus, $r$ denotes the sample-level rate of each active degradation rather than the proportion of samples simultaneously affected by both degradations.
    
    \item \textbf{Experiment Setting}. 
    We implement ReCAP using PyTorch and conduct all experiments on an
    NVIDIA GeForce RTX 3080Ti GPU. Each view is processed by an independent
    autoencoder, whose output dimension is fixed at $128$. The number of
    clusters is set to the ground-truth number of categories following the
    standard multi-view clustering protocol.The dataset-specific training configurations are summarized in \Cref{tab:settings}.
    
    For prototype aggregation, the number of mutual nearest neighbors is set
    to $k=6$ for all datasets. In PCC, we use direct sample-mediated
    transitions ($s=0$) on DHA and CUB, and shallow two-step propagation
    ($s=2$) on Hdigit, Caltech5V, Reuters, and NUS-WIDE. The sensitivity to
    the propagation depth is reported in Appendix~\ref{Appendix_hyperparameters}. 
    
    We first pretrain the view-specific autoencoders and then jointly optimize
    all objectives for the number of epochs listed in \Cref{tab:settings}. During joint optimization, the first
    $20$ epochs are used to warm up representation learning, followed by a
    $50$-epoch curriculum phase during which the loss weights are
    progressively adjusted. The visitation regularization coefficient and
    prototype momentum are fixed to $\alpha=0.05$ and $\eta=0.9$, respectively.
\begin{table*}[t]
\centering
\caption{Implementation settings.
P/T denotes pretraining/training epochs.}
\label{tab:settings}
\footnotesize
\setlength{\tabcolsep}{4pt}

\makebox[\textwidth][c]{%
\begin{tabular}{@{}ccccc@{}}
\toprule
Dataset & Batch Size & Epochs (P/T) & $s$ & $\boldsymbol{\lambda}$ \\
\midrule
DHA       & 483  & 250/200 & 0 & $(1,0.1,10)$ \\
CUB       & 600  & 150/300 & 0 & $(1,1,1)$ \\
Hdigit    & 1024 & 100/300 & 2 & $(1,1,1)$ \\
Caltech5V & 1024 & 100/300 & 2 & $(10,10,0.1)$ \\
NUS-WIDE  & 1024 & 100/300 & 2 & $(100,0.1,10)$ \\
Reuters   & 512  & 100/100 & 2 & $(1,1,1)$ \\
\bottomrule
\end{tabular}%
}
\end{table*}
    
\end{itemize}

\section{Details of the Comprehensive Prototype Alignment Score}
\label{Appendix_Define_1}
This section details the Comprehensive Prototype Alignment Score (CPAS) defined in \Cref{eq:cpas}, including its Semantic Reliability Score (SRS) and Structural Correspondence Reliability (SCR).

\textbf{Semantic Reliability Score.} SRS combines Prototype Semantic Correspondence (PSC) and Hard Prototype Purity (H-Purity), which measure cross-view semantic consistency and prototype-level semantic purity, respectively. For PSC, we first define the semantic distribution of each prototype as follows:
$$
q_{ik}^{(v)}
=
\frac{\left(1+\|\mathbf z_i^{(v)}-\mathbf c_k^{(v)}\|_2^2\right)^{-1}}
{\sum_{r=1}^{K}\left(1+\|\mathbf z_i^{(v)}-\mathbf c_r^{(v)}\|_2^2\right)^{-1}},
$$
where $\mathbf z_i^{(v)}$ and $\mathbf c_k^{(v)}$ denote the representation of sample $i$ and prototype $k$ in view $v$, respectively, and $q_{ik}^{(v)}$ is their soft assignment computed using Student's $t$-distribution \citep{DEC}. Given the ground-truth labels $y_i$, the semantic distribution of prototype $k$ over class $c$ is defined as:
$$
    h_{kc}^{(v)}
=
\frac{
\sum_{i\in\Omega_v}
q_{ik}^{(v)}\mathbb I(y_i=c)
}{
\sum_{i\in\Omega_v}q_{ik}^{(v)}
},
$$
where $\Omega_v$ denotes the set of observed samples in view $v$. The
resulting semantic distribution
$$
\mathbf{h}_k^{(v)}
=
[h_{k1}^{(v)},\ldots,h_{kC}^{(v)}]
$$
characterizes the class-semantic distribution captured by prototype $k$.
Since ground-truth labels are used, SRS and CPAS serve only as post-training
evaluation metrics and are not involved in unsupervised training.
We further compute the semantic similarity between cross-view prototypes.
For prototype $k$ in view $v$ and prototype $l$ in view $u$, we compute the Jensen--Shannon divergence between their semantic distributions as
$$
\mathbf{m}_{kl}^{(v,u)}
=
\frac{1}{2}
\left(
\mathbf{h}_k^{(v)}+\mathbf{h}_l^{(u)}
\right),
$$
$$
\operatorname{JSD}
\left(
\mathbf{h}_k^{(v)},\mathbf{h}_l^{(u)}
\right)
=
\frac{1}{2}
D_{\mathrm{KL}}
\left(
\mathbf{h}_k^{(v)}
\middle\|
\mathbf{m}_{kl}^{(v,u)}
\right)
+
\frac{1}{2}
D_{\mathrm{KL}}
\left(
\mathbf{h}_l^{(u)}
\middle\|
\mathbf{m}_{kl}^{(v,u)}
\right).
$$
The divergence is normalized and converted into a semantic similarity:
$$
s_{kl}^{(v,u)}
=
1-
\frac{
\operatorname{JSD}
\left(
\mathbf{h}_k^{(v)},\mathbf{h}_l^{(u)}
\right)
}{
\log 2
}.
$$
When the two prototypes have identical class-semantic distributions,
$s_{kl}^{(v,u)}=1$.
Finally, based on Eq.~\ref{eq:A_B_define}, we obtain the prototype transition
matrix $\mathbf{A}^{(v\rightarrow u)}$, where $A_{kl}^{(v\rightarrow u)}$
denotes the probability of transitioning from prototype $k$ in view $v$
to prototype $l$ in view $u$. The directional PSC is defined as
$$
\mathrm{PSC}^{v\rightarrow u}
=
\frac{1}{K}
\sum_{k=1}^{K}
\sum_{l=1}^{K}
A_{kl}^{(v\rightarrow u)}
s_{kl}^{(v,u)}.
$$
The bidirectional PSC is then given by
$$
\mathrm{PSC}^{(v,u)}
=
\frac{1}{2}
\left(
\mathrm{PSC}^{v\rightarrow u}
+
\mathrm{PSC}^{u\rightarrow v}
\right).
$$
A higher PSC indicates that the prototype transition probabilities are more
concentrated on semantically similar target prototypes. However, PSC has an inherent limitation: when different prototypes exhibit similarly ambiguous class distributions, their JSD can remain small. We therefore complement PSC with a prototype purity measure.

Each sample is assigned to its most probable prototype:
$$
\hat{k}_i^{(v)}=\arg\max_k q_{ik}^{(v)}.
$$
The resulting class distribution of prototype $k$ is
$$
\bar h_{kc}^{(v)}
=
\frac{
\sum_{i\in\Omega_v}
\mathbb I(\hat{k}_i^{(v)}=k)\mathbb I(y_i=c)
}{
\sum_{i\in\Omega_v}
\mathbb I(\hat{k}_i^{(v)}=k)
}.
$$
Its entropy-based purity is defined as
$$
\operatorname{H-Purity}_k^{(v)}
=
1-
\frac{
-\sum_{c=1}^{C}\bar h_{kc}^{(v)}\log\bar h_{kc}^{(v)}
}{
\log C
}.
$$
We average it across prototypes and views:
$$
\operatorname{H-Purity}^{(v)}
=
\frac{1}{K}\sum_{k=1}^{K}\operatorname{H-Purity}_k^{(v)},
\qquad
\operatorname{H-Purity}^{(v,u)}
=
\frac{\operatorname{H-Purity}^{(v)}+\operatorname{H-Purity}^{(u)}}{2}.
$$
Finally, the Semantic Reliability Score (SRS) is defined as the harmonic
mean of PSC and H-Purity:
$$
\boxed{
\mathrm{SRS}^{(v,u)}
=
\frac{
2\,\mathrm{PSC}^{(v,u)}
\operatorname{H-Purity}^{(v,u)}
}{
\mathrm{PSC}^{(v,u)}
+
\operatorname{H-Purity}^{(v,u)}
}
}.
$$

\textbf{Structural Correspondence Reliability}. SCR does not rely on ground-truth labels. It evaluates the certainty of
prototype mappings through MTM and the reciprocity of cross-view prototype
correspondences through RMR.
To quantitatively evaluate the certainty of cross-view prototype matching, we introduce the Matching Trustworthiness Measure (MTM), which is defined as follows:
$$
MTM^{(v,u)}
=
1-\frac{1}{2}
\left[
\mathcal{H}_{\tau}(\mathbf{S}^{v,u})
+
\mathcal{H}_{\tau}(\mathbf{S}^{u,v})
\right],
\qquad
{MTM}^{(v,u)}\in[0,1],
$$
where \(\mathbf{S}_{ij}^{v,u} = \frac{(\mathbf{c}_i^{(v)})^T \mathbf{c}_j^{(u)}}{\|\mathbf{c}_i^{(v)}\|_2 \|\mathbf{c}_j^{(u)}\|_2},\) \(\mathbf{S}_{ij}^{v, u} = \mathbf{S}_{ji}^{u, v}\). $\mathcal{H}_{\tau}(\cdot)$ denotes the normalized entropy of
the row-wise softmax correspondence distribution, which is defined as follows: 
$$
\mathcal H_\tau(\mathbf S)
=
-\frac{1}{K\log K}
\sum_{i,j}P_{ij}\log P_{ij},
\qquad
\mathbf P=\operatorname{Softmax}_{\mathrm{row}}(\mathbf S/\tau),
$$
where \(\tau\) denotes the temperature coefficient and is fixed at 0.2. \(\mathcal{H}_{\tau}(\mathbf{S}^{v,u})\) and \(\mathcal{H}_{\tau}(\mathbf{S}^{u,v})\) denote the normalized entropies of the cross-view prototype correspondences in the two directions, respectively. A larger \(MTM^{(v, u)}\) indicates more certain cross-view prototype matching, whereas a smaller \(MTM^{(v, u)}\) suggests more ambiguous and random correspondences. 

However, MTM may remain high when multiple prototypes are confidently mapped
to the same target prototype. We therefore introduce the Reciprocal Matching
Rate (RMR) to assess one-to-one correspondence reciprocity. Let the directional hard prototype mappings be
$$
f(k)
=
\operatorname*{argmax}_l A_{kl}^{(v\rightarrow u)},
\qquad
g(l)
=
\operatorname*{argmax}_k B_{lk}^{(u\rightarrow v)}.
$$
If prototype $k$ satisfies
$$
g(f(k))=k,
$$
its forward match can return to itself through the reverse match. The
Reciprocal Matching Rate (RMR) is defined as
$$
\mathrm{RMR}^{(v,u)}
=
\frac{1}{K}
\sum_{k=1}^{K}
\mathbb I\big[g(f(k))=k\big].
$$
When the two views contain the same number of prototypes,
$\mathrm{RMR}=1$ indicates that the bidirectional hard mappings form
mutually inverse one-to-one correspondences. A many-to-one mapping prevents
at least some source prototypes from returning to themselves, thereby
reducing RMR.

Finally, the Structural Correspondence Reliability (SCR) is defined as the
harmonic mean of MTM and RMR:
$$
\boxed{
\mathrm{SCR}^{(v,u)}
=
\frac{
2\,\mathrm{MTM}^{(v,u)}
\mathrm{RMR}^{(v,u)}
}{
\mathrm{MTM}^{(v,u)}
+
\mathrm{RMR}^{(v,u)}
}
}.
$$

Finally, CPAS is defined as the harmonic mean of SRS and SCR:
$$
\boxed{
\mathrm{CPAS}^{(v,u)}
=
\frac{
2\,\mathrm{SRS}^{(v,u)}
\mathrm{SCR}^{(v,u)}
}{
\mathrm{SRS}^{(v,u)}
+
\mathrm{SCR}^{(v,u)}
}
}.
$$

\section{Additional Evaluation Metrics for Prototype Correspondence}
\label{Appendix_Additional_Metrics}
{  This section introduces two metrics for evaluating cross-view semantic alignment, namely Semantic Matching Accuracy (SMA) and Class Coverage Rate (CCR), as well as Path Consistency (PC) for assessing consistency across multiple views.

\textbf{Semantic Matching Accuracy (SMA): } 
Let $c_k^{(v)}$ denote the majority ground-truth class among the observed samples assigned to prototype $k$ in view $v$, with empty prototypes denoted by $\varnothing$. The hard prototype correspondence is defined as:

$$f(k)=\operatorname*{argmax}_{\ell\in\{1,\ldots,K\}}A_{k\ell}.$$

The SMA is defined as:

$$\operatorname{SMA^{(v, u)}}=\frac{1}{K}\sum_{k=1}^{K}\mathbb{I}\!\left[c_k^{(v)}\neq\varnothing\;\land\;c_{f(k)}^{(u)}\neq\varnothing\;\land\;c_k^{(v)}=c_{f(k)}^{(u)}\right]$$

The final SMA for each run is obtained by averaging over all directed view pairs:

$$\operatorname{SMA}=\frac{1}{V(V-1)}\sum_{v=1}^{V}\sum_{\substack{u=1\\u\neq v}}^{V}\operatorname{SMA}^{(v, u)}$$

where $V$ is the number of views, $K$ is the number of prototypes per view, and $\mathbb{I}[\cdot]$ denotes the indicator function. SMA measures the proportion of cross-view prototype correspondences that are also semantically consistent under hard prototype matching.

\textbf{Class Coverage Rate (CCR): }
Inspired by \citep{CCR}, we define the Class Coverage Rate (CCR) to evaluate the extent to which the prototypes in each view cover the ground-truth classes. Let $\mathcal{C}$ denote the set of ground-truth classes in the dataset, and $c_k^{(v)}$ denote the majority ground-truth class of prototype $k$ in view $v$, with empty prototypes denoted by $\varnothing$. The set of classes represented by the prototypes in view $v$ is defined as:

$$\mathcal{C}_{\mathrm{proto}}^{(v)}=\left\{c_k^{(v)}\mid k\in\{1,\ldots,K\},\;c_k^{(v)}\neq\varnothing\right\}.$$

The Class Coverage Rate for an individual view is defined as:

$${\operatorname{CCR}^{(v)}=\frac{\left|\mathcal{C}_{\mathrm{proto}}^{(v)}\right|}{|\mathcal{C}|}}$$

Averaging over all views yields the final CCR for each run:

$${\operatorname{CCR}=\frac{1}{V}\sum_{v=1}^{V}\operatorname{CCR}^{(v)}=\frac{1}{V|\mathcal{C}|}\sum_{v=1}^{V}\left|\mathcal{C}_{\mathrm{proto}}^{(v)}\right|}$$

where $V$ is the number of views, $K$ is the number of prototypes per view, and $|\cdot|$ denotes the number of distinct elements in a set. Ground-truth labels are used solely for evaluation.

\textbf{Path Consistency (PC): } Inspired by \citep{HiWA_PC}, let $V$ denote the number of views, each containing $K$ prototypes, and let $A^{v\to u}\in\mathbb{R}^{K\times K}$ denote the directed transition matrix from view $v$ to view $u$. The corresponding hard matching is defined as:

$$f_{v\to u}(k)=\operatorname*{argmax}_{\ell\in\{1,\ldots,K\}}A^{v\to u}_{k\ell}.$$

For three distinct views $v,u,w$, we compare the direct mapping $v\to w$ with the composed mapping $v\to u\to w$ through an intermediate view, and define PC as:

$${\operatorname{PC}_{v,u,w}=\frac{1}{K}\sum_{k=1}^{K}\mathbb{I}\!\left[f_{v\to w}(k)=f_{u\to w}\!\left(f_{v\to u}(k)\right)\right]}$$

Averaging over all ordered triplets of distinct views yields the final path consistency rate for each run:

$${\operatorname{\bar{PC}} =\frac{1}{V(V-1)(V-2)}\sum_{\substack{v,u,w\in\{1,\ldots,V\}\\v\neq u,\;u\neq w,\;v\neq w}}\operatorname{PC}_{v,u,w}}$$

where $\mathbb{I}[\cdot]$ denotes the indicator function. PC measures whether the direct and indirect paths reach the same target prototype. It does not require ground-truth class labels and does not directly assess semantic correctness. The indirect mapping is obtained by sequentially composing two hard prototype matchings.}

\section{Comparison Results}
\label{Appendix_Comparison}
This section presents clustering performance across varying degradation rates.

\paragraph{Results under a degradation rate of 1.0.}
\Cref{tab:fully_incomplete,tab:fully_noisy,tab:fully_noisy_incomplete} report the results at a degradation rate of $1.0$. Under full incompleteness, ReCAP achieves the best results across all datasets and metrics, except for ARI on CUB, where it ranks third, and ARI and NMI on Hdigit, where it ranks second. When the noise rate is set to $1.0$, ReCAP ranks first across all metrics on five datasets, while ranking third on Hdigit. When both the missing and noise rates are set to $1.0$, ReCAP achieves the best reported results across all datasets and metrics. These results indicate that ReCAP remains competitive under severe individual and compound degradation.

\begin{figure}[h]
    \centering

    \begin{subfigure}[b]{0.32\linewidth}
        \centering
        \includegraphics[width=\linewidth]{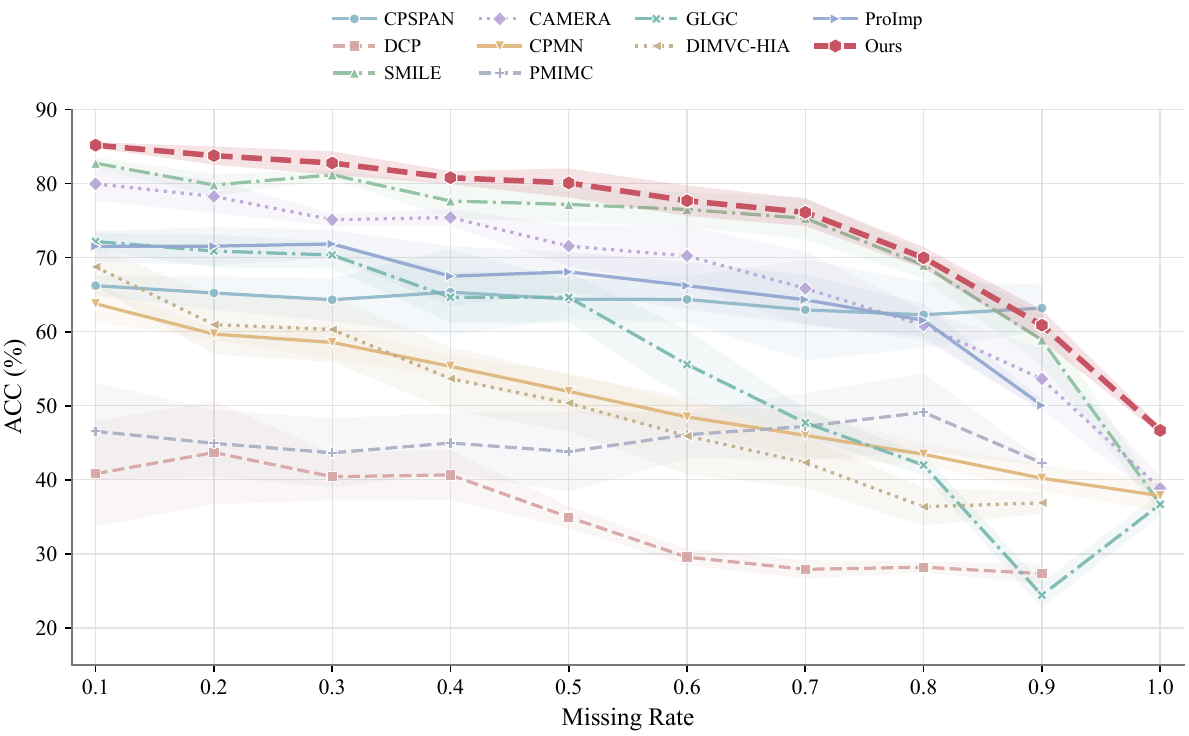}
        \caption{ACC}
        \label{fig:missing_sub1}
    \end{subfigure}
    \hfill
    \begin{subfigure}[b]{0.32\linewidth}
        \centering
        \includegraphics[width=\linewidth]{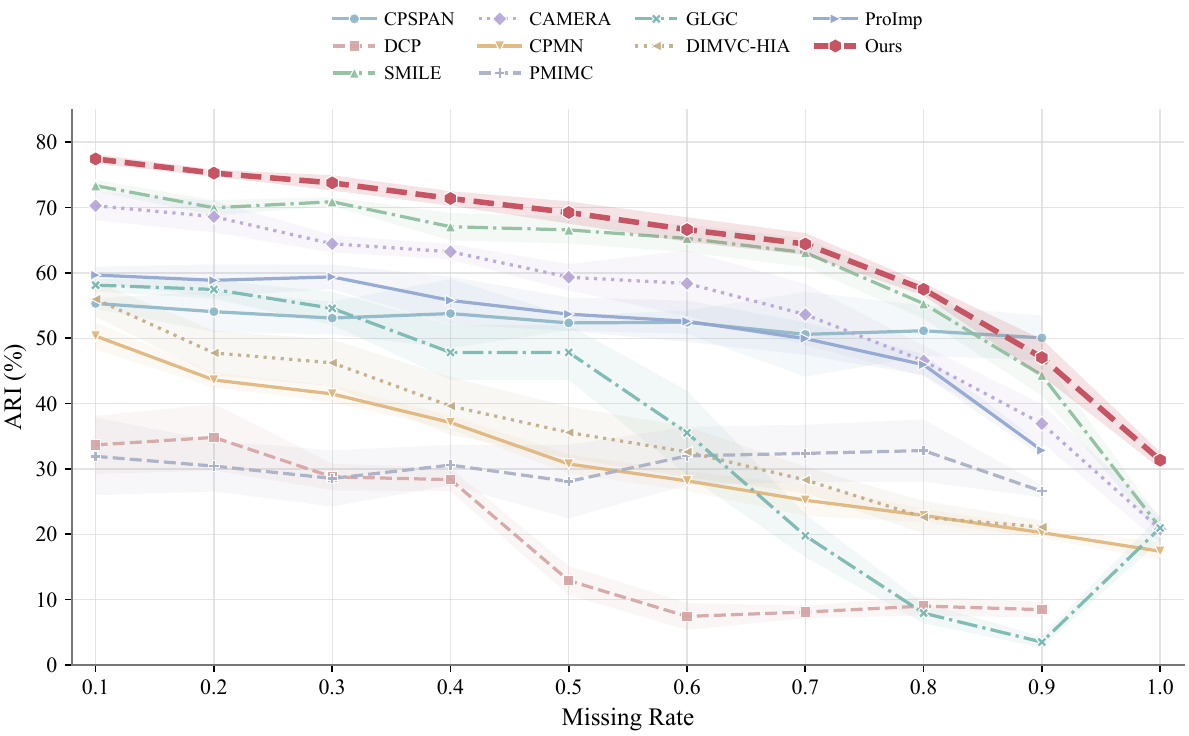}
        \caption{ARI}
        \label{fig:missing_sub2}
    \end{subfigure}
    \hfill
    \begin{subfigure}[b]{0.32\linewidth}
        \centering
        \includegraphics[width=\linewidth]{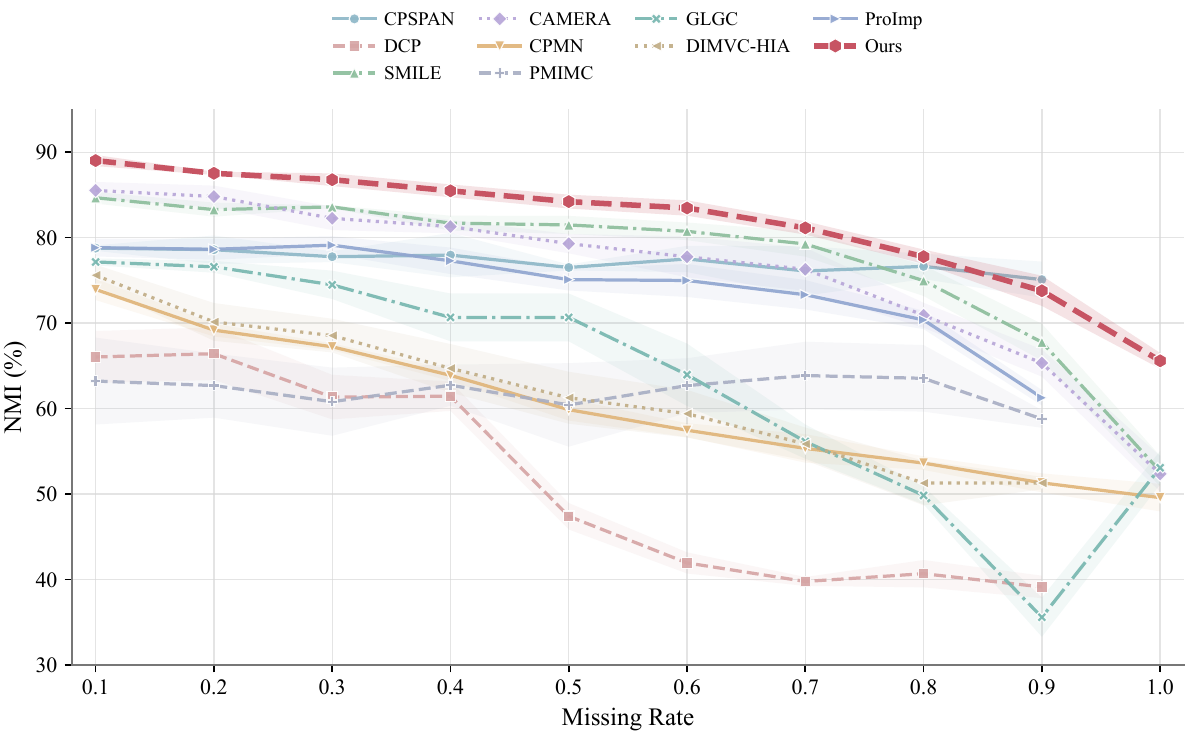}
        \caption{NMI}
        \label{fig:missing_sub3}
    \end{subfigure}

    \caption{Clustering performance comparison under different missing rates.}
    \label{Robust_Incomplete}
\end{figure}

\begin{figure}[h]
    \centering

    \begin{subfigure}[b]{0.32\linewidth}
        \centering
        \includegraphics[width=\linewidth]{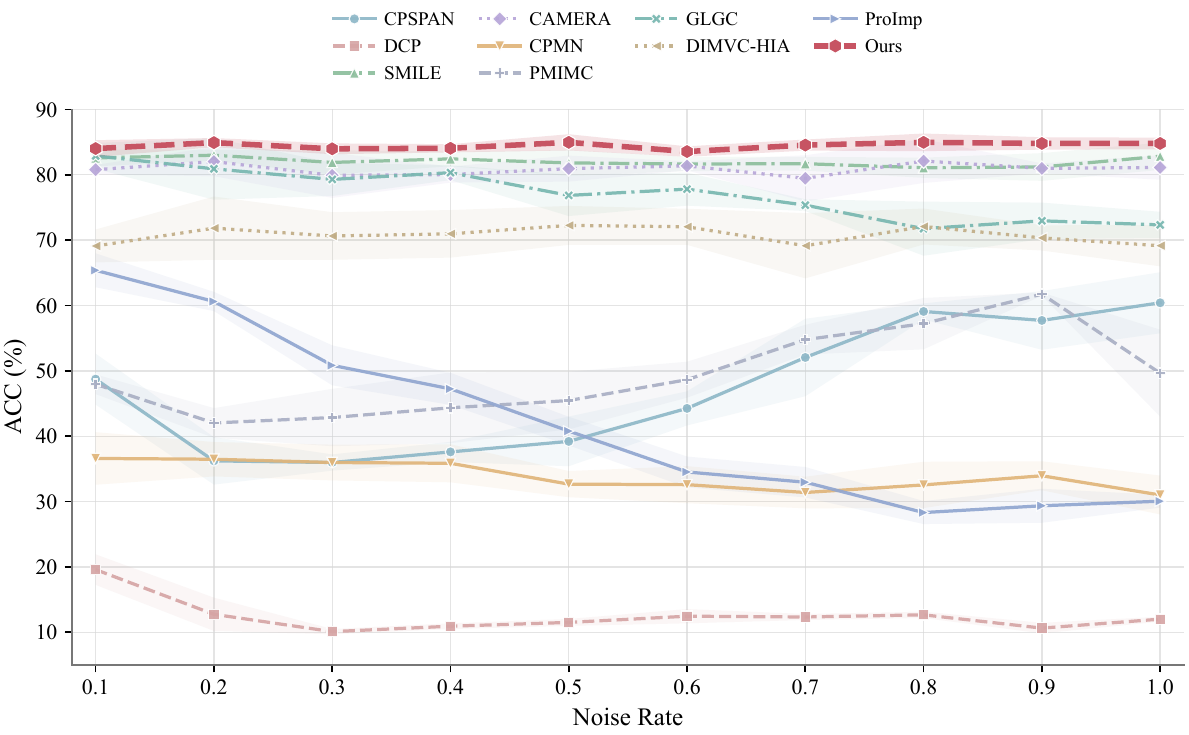}
        \caption{ACC}
        \label{fig:noise_sub1}
    \end{subfigure}
    \hfill
    \begin{subfigure}[b]{0.32\linewidth}
        \centering
        \includegraphics[width=\linewidth]{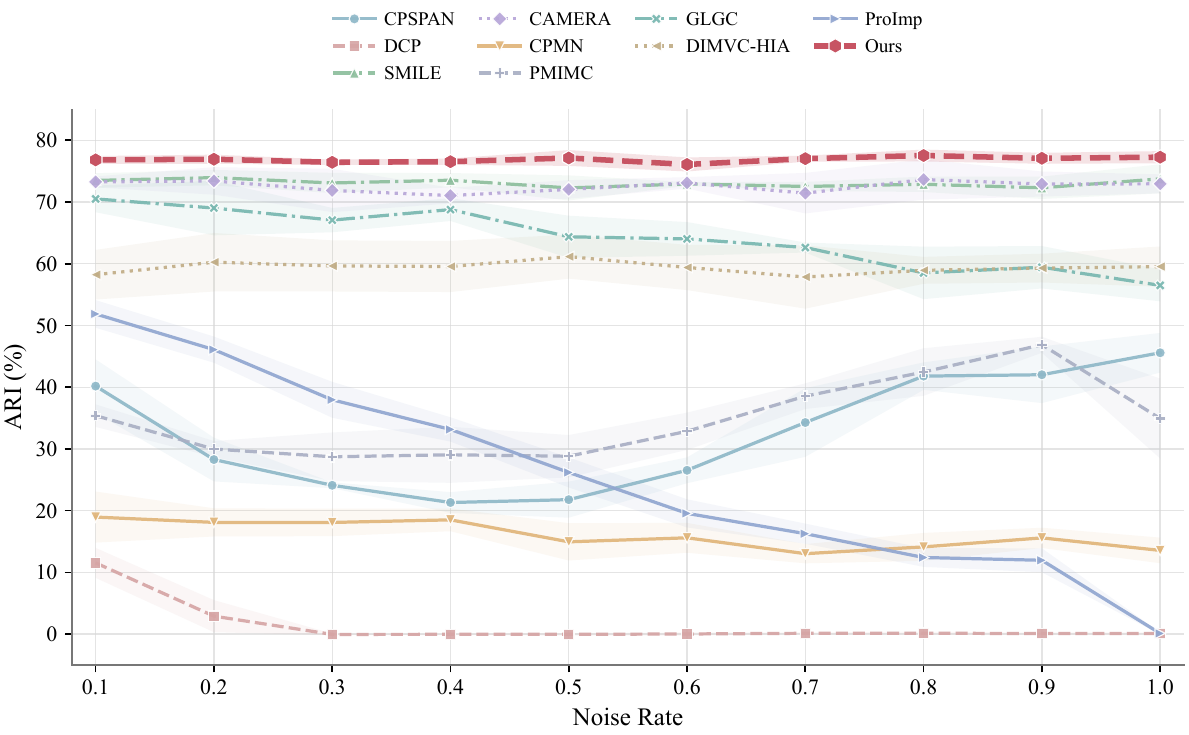}
        \caption{ARI}
        \label{fig:noise_sub2}
    \end{subfigure}
    \hfill
    \begin{subfigure}[b]{0.32\linewidth}
        \centering
        \includegraphics[width=\linewidth]{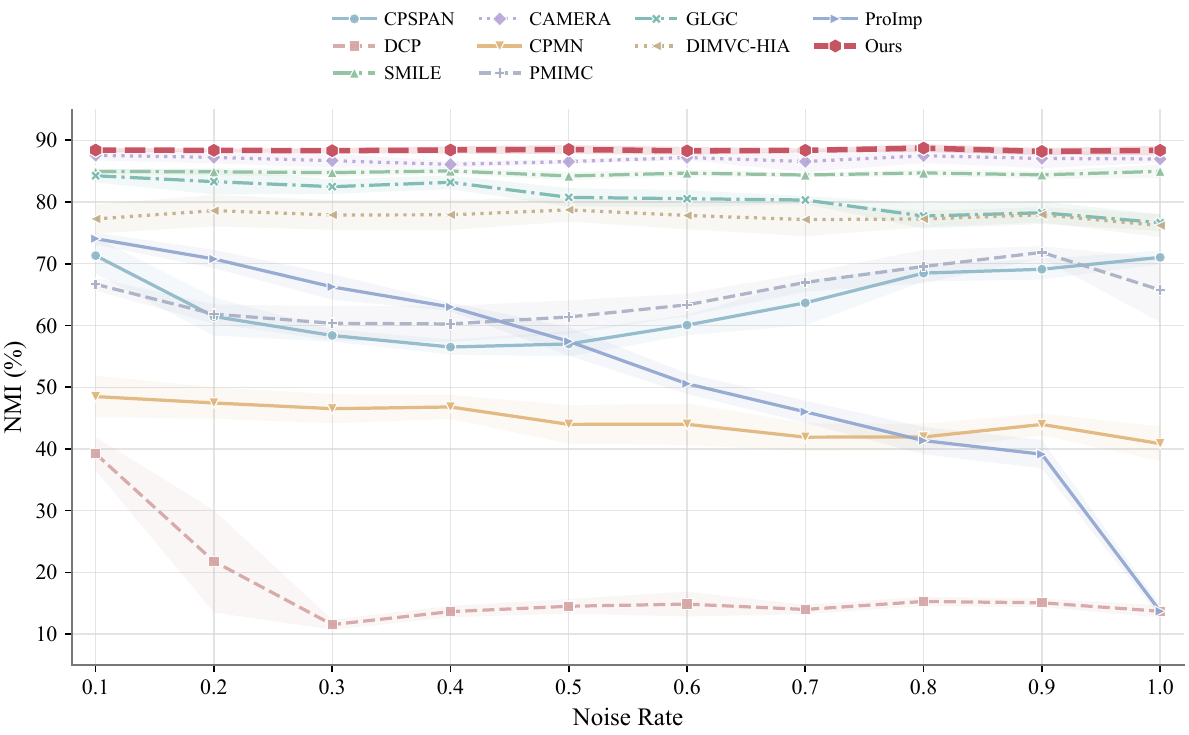}
        \caption{NMI}
        \label{fig:noise_sub3}
    \end{subfigure}

    \caption{Clustering performance comparison under different noise rates.}
    \label{Robust_Noise}
\end{figure}

\begin{figure}[!h]
    \centering

    \begin{subfigure}[b]{0.32\linewidth}
        \centering
        \includegraphics[width=\linewidth]{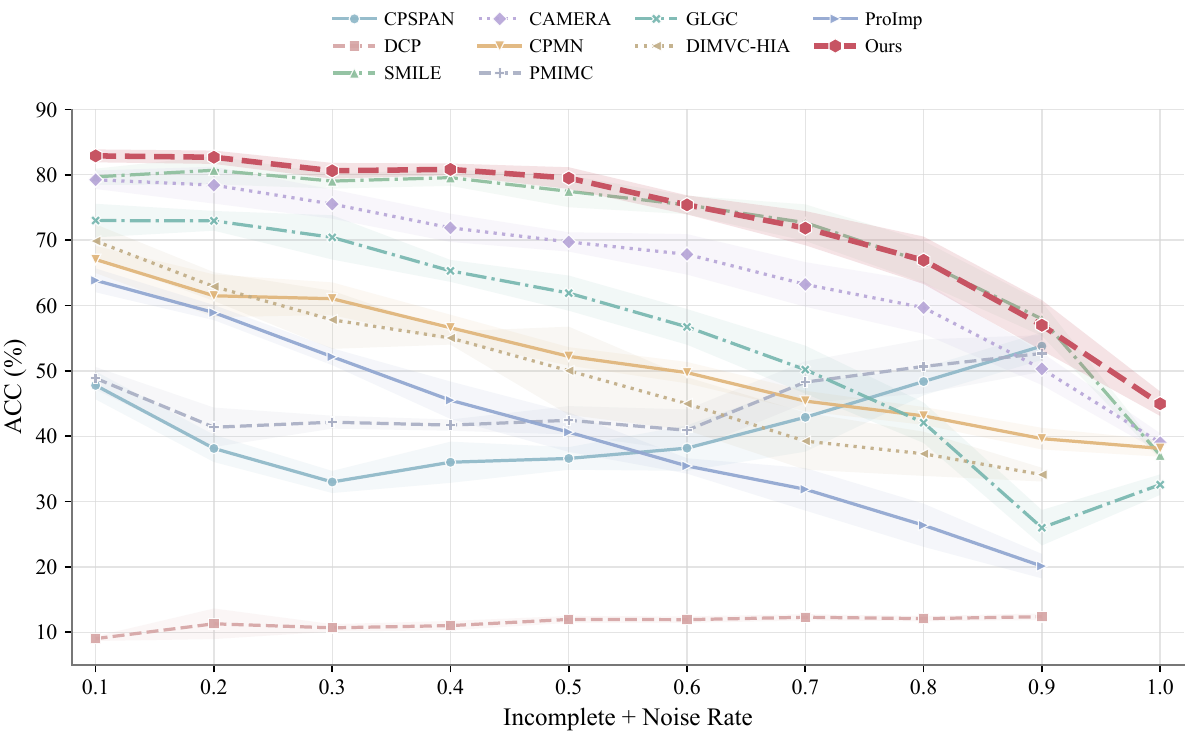}
        \caption{ACC}
        \label{fig:compound_sub1}
    \end{subfigure}
    \hfill
    \begin{subfigure}[b]{0.32\linewidth}
        \centering
        \includegraphics[width=\linewidth]{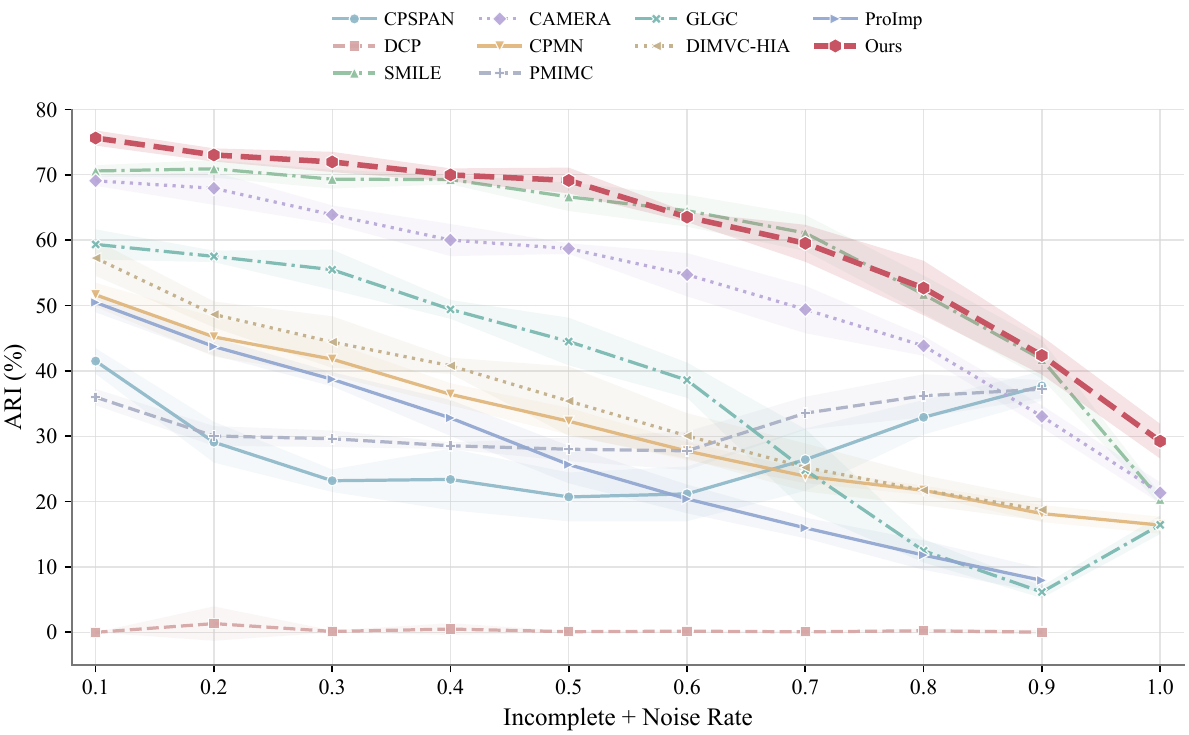}
        \caption{ARI}
        \label{fig:compound_sub2}
    \end{subfigure}
    \hfill
    \begin{subfigure}[b]{0.32\linewidth}
        \centering
        \includegraphics[width=\linewidth]{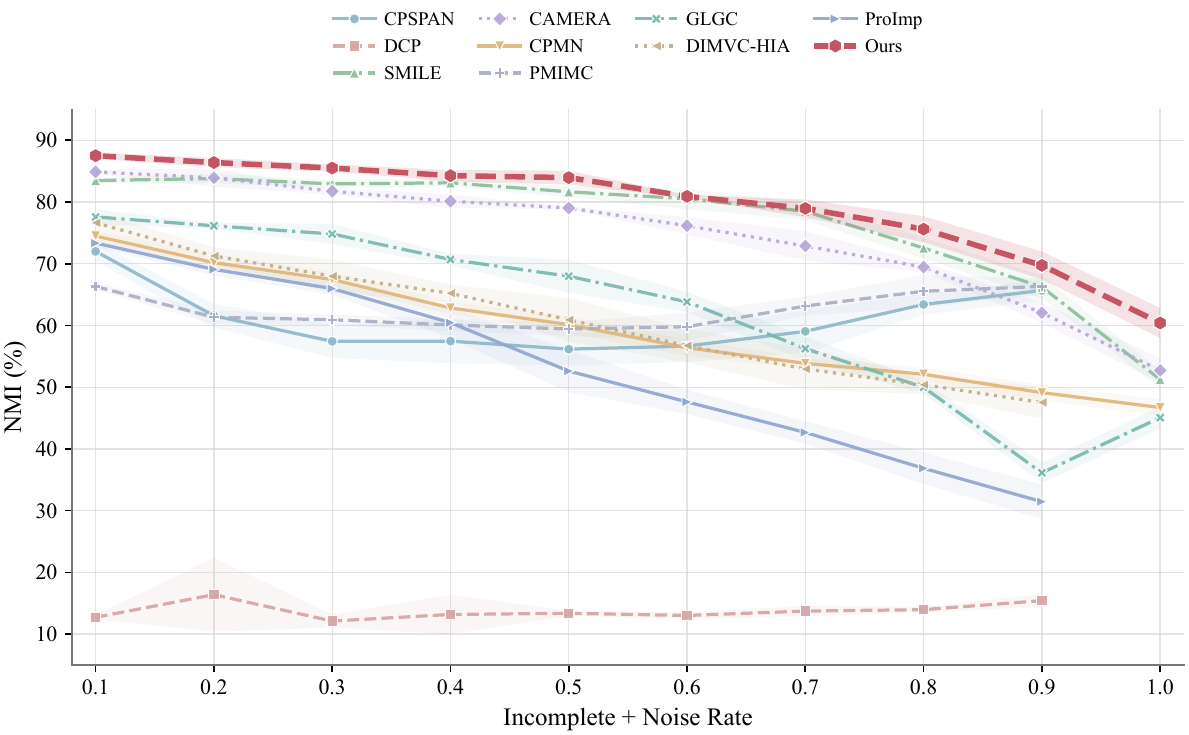}
        \caption{NMI}
        \label{fig:compound_sub3}
    \end{subfigure}

    \caption{Clustering performance comparison under different incomplete \& noise rates.}
    \label{Robust_Incomplete_Noise}
\end{figure}

\paragraph{Robustness to Varying Degradation Rates.}
As shown in \Cref{Robust_Incomplete,Robust_Noise,Robust_Incomplete_Noise}, we use DHA as a representative dataset to evaluate ReCAP under increasing rates of view incompleteness, feature noise, and their combination. Under view incompleteness, the performance of most methods declines as the missing rate increases, whereas ReCAP remains leading or competitive across the evaluated rates and degrades more gradually. Under feature noise, ReCAP shows relatively small performance variations, while several baselines exhibit non-monotonic trends as the noise rate changes. Such fluctuations may reflect differences in the sampled corruption patterns and stochastic optimization rather than consistent benefits from stronger noise. Under compound degradation, ReCAP again maintains leading or competitive performance across most degradation rates. Overall, these trends indicate that ReCAP is less sensitive to increasing individual and compound data degradation.

\begin{table*}[h]
\centering
\caption{Clustering performance (\%) under fully incomplete multi-view settings.}
\label{tab:fully_incomplete}

\setlength{\tabcolsep}{3.6pt}
\renewcommand{\arraystretch}{1.08}
\small

\begin{adjustbox}{max width=\textwidth}
\begin{tabular}{@{}lccccccccc@{}}
\toprule



\multirow{2}{*}{Method}
& \multicolumn{3}{c}{DHA}
& \multicolumn{3}{c}{CUB}
& \multicolumn{3}{c}{Hdigit} \\

\cmidrule(lr){2-4}
\cmidrule(lr){5-7}
\cmidrule(lr){8-10}

& ACC & ARI & NMI
& ACC & ARI & NMI
& ACC & ARI & NMI \\

\midrule

SMILE (TPAMI'24)
& \res{36.52}{1.40} & \res{20.65}{0.96} & \res{52.18}{0.83}
& \res{38.43}{4.27} & \res{18.88}{3.54} & \res{33.81}{3.74}
& \res{32.40}{2.59} & \res{14.24}{2.22} & \res{24.40}{2.61} \\

CAMERA (TPAMI'25)
& \second{38.84}{1.75} & \res{20.76}{2.12} & \res{52.35}{2.08}
& \second{42.87}{1.82} & \res{22.34}{1.16} & \res{37.66}{1.20}
& \res{27.35}{1.09} & \res{8.88}{0.86} & \res{15.84}{1.64} \\

CPMN (NeurIPS'25)
& \res{36.23}{0.74} & \res{15.49}{2.05} & \res{46.39}{1.26}
& \res{42.73}{3.21} & \second{23.75}{3.42} & \res{40.75}{3.98}
& \res{30.25}{2.05} & \res{12.91}{1.86} & \res{23.43}{2.13} \\

GLGC (CVPR'26)
& \res{37.68}{2.96} & \second{22.46}{2.12} & \second{54.15}{2.27}
& \res{42.23}{2.22} & \best{24.07}{2.16} & \second{42.72}{3.10}
& \second{32.60}{2.31} & \best{17.25}{2.37} & \best{32.06}{2.61} \\


\textbf{Ours}
& \best{46.67}{0.55} & \best{31.34}{1.26} & \best{65.59}{0.92}
& \best{44.80}{2.43} & \res{22.74}{2.95} & \best{43.37}{2.50}
& \best{33.97}{1.73} & \second{14.68}{1.32} & \second{27.99}{1.61} \\


\midrule
\addlinespace[2pt]


\multirow{2}{*}{Method}
& \multicolumn{3}{c}{Reuters}
& \multicolumn{3}{c}{Caltech5V}
& \multicolumn{3}{c}{NUS-WIDE} \\

\cmidrule(lr){2-4}
\cmidrule(lr){5-7}
\cmidrule(lr){8-10}

& ACC & ARI & NMI
& ACC & ARI & NMI
& ACC & ARI & NMI \\

\midrule

GLGC (CVPR'26)
& \res{30.87}{2.54} & \res{6.48}{0.84} & \res{10.97}{1.00}
& \res{58.71}{4.74} & \res{37.66}{4.76} & \res{48.05}{4.50}
& \res{13.68}{0.37} & \res{3.63}{0.35} & \res{16.92}{0.37} \\


\textbf{Ours}
& \best{52.45}{1.35} & \best{24.53}{1.67} & \best{29.94}{1.73}
& \best{84.44}{1.02} & \best{70.38}{1.96} & \best{72.53}{1.62}
& \best{14.92}{0.44} & \best{4.29}{0.10} & \best{18.46}{0.38} \\

\bottomrule
\end{tabular}
\end{adjustbox}

\end{table*}


\begin{table*}[h]
\centering
\caption{Clustering performance (\%) under fully noisy multi-view settings. NaN indicates a failed run with no meaningful result.}
\label{tab:fully_noisy}

\setlength{\tabcolsep}{3.6pt}
\renewcommand{\arraystretch}{1.08}
\small

\begin{adjustbox}{max width=\textwidth}
\begin{tabular}{@{}lccccccccc@{}}
\toprule



\multirow{2}{*}{Method}
& \multicolumn{3}{c}{DHA}
& \multicolumn{3}{c}{CUB}
& \multicolumn{3}{c}{Hdigit} \\

\cmidrule(lr){2-4}
\cmidrule(lr){5-7}
\cmidrule(lr){8-10}

& ACC & ARI & NMI
& ACC & ARI & NMI
& ACC & ARI & NMI \\

\midrule

CPSPAN (CVPR'23)
& \res{60.42}{4.67} & \res{45.58}{3.21} & \res{71.04}{1.10}
& \res{51.30}{3.04} & \res{33.29}{2.27} & \res{47.26}{2.09}
& \res{92.11}{0.65} & \res{83.33}{1.28} & \res{82.78}{1.00} \\

ProImp (IJCAI'23)
& \res{30.06}{0.98} & \res{13.19}{1.35} & \res{40.38}{1.52}
& \res{44.73}{4.37} & \res{25.20}{2.98} & \res{41.57}{3.70}
& \res{97.99}{0.10} & \res{95.59}{0.21} & \res{94.53}{0.22} \\

DCP (TPAMI'23)
& \res{12.01}{0.37} & \res{0.11}{0.16} & \res{13.70}{1.01}
& \res{13.00}{0.69} & \res{0.09}{0.23} & \res{2.99}{0.42}
& \res{82.97}{4.51} & \res{77.29}{6.96} & \res{86.64}{2.01} \\

SMILE (TPAMI'24)
& \second{82.22}{1.33} & \res{72.69}{1.17} & \res{84.73}{0.39}
& \res{72.60}{5.37} & \res{59.32}{2.66} & \res{68.83}{1.56}
& \res{96.50}{0.13} & \res{92.39}{0.28} & \res{90.88}{0.29} \\

CAMERA (TPAMI'25)
& \res{81.12}{1.87} & \second{72.95}{1.54} & \second{86.98}{0.61}
& \second{81.26}{4.21} & \second{67.31}{5.54} & \second{76.74}{3.65}
& \best{99.76}{0.03} & \best{99.47}{0.08} & \best{99.22}{0.10} \\

PMIMC (TIP'25)
& \res{49.65}{6.65} & \res{34.93}{6.47} & \res{65.76}{5.20}
& \res{63.77}{3.38} & \res{53.82}{4.70} & \res{70.08}{2.68}
& \second{99.71}{0.03} & \second{99.35}{0.07} & \second{99.01}{0.09} \\

CPMN (NeurIPS'25)
& \res{31.30}{3.57} & \res{13.56}{3.03} & \res{40.87}{3.20}
& \res{67.53}{6.14} & \res{52.32}{6.45} & \res{65.99}{4.50}
& \res{37.68}{2.16} & \res{21.89}{3.88} & \res{31.63}{4.96} \\

GLGC (CVPR'26)
& \res{71.68}{3.05} & \res{56.83}{3.99} & \res{76.73}{2.25}
& \res{42.27}{3.36} & \res{25.62}{2.78} & \res{44.54}{2.82}
& \res{90.48}{1.19} & \res{80.18}{2.34} & \res{79.66}{2.15} \\

DIMVC-HIA (AAAI'26)
& \res{69.15}{3.15} & \res{59.54}{3.26} & \res{76.19}{1.87}
& \res{54.17}{6.04} & \res{35.82}{5.01} & \res{51.48}{4.32}
& NaN & NaN & NaN
\\


\textbf{Ours}
& \best{84.80}{0.89} & \best{77.27}{0.98} & \best{88.38}{0.72}
& \best{83.03}{2.22} & \best{70.24}{1.86} & \best{79.13}{0.97}
& \res{98.91}{0.36}  & \res{97.60}{0.78}  & \res{96.96}{0.85} \\


\midrule
\addlinespace[2pt]


\multirow{2}{*}{Method}
& \multicolumn{3}{c}{Reuters}
& \multicolumn{3}{c}{Caltech5V}
& \multicolumn{3}{c}{NUS-WIDE} \\

\cmidrule(lr){2-4}
\cmidrule(lr){5-7}
\cmidrule(lr){8-10}

& ACC & ARI & NMI
& ACC & ARI & NMI
& ACC & ARI & NMI \\

\midrule

CPSPAN (CVPR'23)
& \res{20.15}{0.64} & \res{0.25}{0.17} & \res{0.94}{0.25}
& \res{67.51}{2.32} & \res{48.27}{1.70} & \res{54.01}{1.76}
& \res{11.84}{0.46} & \res{2.26}{0.26} & \res{13.54}{0.70} \\

DCP (TPAMI'23)
& \res{18.02}{0.33} & \res{0.00}{0.02} & \res{1.14}{0.37}
& \res{30.04}{1.98} & \res{10.98}{1.32} & \res{17.01}{1.29}
& \res{9.82}{1.48} & \res{0.02}{0.06} & \res{6.31}{0.28} \\

PMIMC (TIP'25)
& \second{52.22}{1.66} & \second{23.55}{1.55} & \second{29.80}{1.58}
& \second{82.66}{0.77} & \second{68.03}{1.08} & \second{73.11}{0.62}
& \res{14.21}{0.45} & \res{4.11}{0.31} & \second{19.15}{0.37} \\

GLGC (CVPR'26)
& \res{29.32}{2.54} & \res{4.63}{1.04} & \res{6.53}{0.85}
& \res{72.74}{6.88} & \res{55.49}{8.55} & \res{63.40}{5.65}
& \second{15.25}{0.34} & \second{4.63}{0.41} & \res{18.53}{0.57} \\

DIMVC-HIA (AAAI'26)
& \res{23.40}{5.99} & \res{5.65}{5.55} & \res{12.09}{9.46}
& \res{23.12}{1.40} & \res{1.34}{0.31} & \res{2.80}{0.54}
& \res{14.42}{1.02} & \res{0.75}{0.78} & \res{5.30}{1.86} \\


\textbf{Ours}
& \best{52.48}{0.69} & \best{24.24}{0.56} & \best{29.83}{0.79}
& \best{91.13}{0.37} & \best{82.94}{0.78} & \best{84.91}{0.89}
& \best{16.40}{0.38} & \best{5.83}{0.24} & \best{22.07}{0.37} \\

\bottomrule
\end{tabular}
\end{adjustbox}

\end{table*}


\begin{table*}[h]
\centering
\caption{Clustering performance (\%) under fully noisy and incomplete multi-view settings.}
\label{tab:fully_noisy_incomplete}

\setlength{\tabcolsep}{3.6pt}
\renewcommand{\arraystretch}{1.08}
\small

\begin{adjustbox}{max width=\textwidth}
\begin{tabular}{@{}lccccccccc@{}}
\toprule


\multirow{2}{*}{Method}
& \multicolumn{3}{c}{DHA}
& \multicolumn{3}{c}{CUB}
& \multicolumn{3}{c}{Hdigit} \\

\cmidrule(lr){2-4}
\cmidrule(lr){5-7}
\cmidrule(lr){8-10}

& ACC & ARI & NMI
& ACC & ARI & NMI
& ACC & ARI & NMI \\

\midrule

SMILE (TPAMI'24)
& \second{38.51}{2.51} & \second{20.83}{1.47} & \res{51.35}{1.36}
& \res{37.30}{2.54} & \res{16.98}{2.50} & \res{31.19}{3.20}
& \res{32.61}{1.68} & \res{13.71}{1.47} & \res{23.61}{1.65} \\

CAMERA (TPAMI'25)
& \res{38.47}{1.12} & \res{20.49}{1.66} & \second{51.68}{1.63}
& \res{36.67}{1.41} & \res{17.77}{1.06} & \res{33.31}{1.24}
& \res{28.21}{1.23} & \res{9.46}{1.08} & \res{16.83}{1.58} \\

CPMN (NeurIPS'25)
& \res{38.05}{1.45} & \res{17.84}{1.62} & \res{47.61}{1.11}
& \second{40.53}{3.72} & \second{20.71}{2.07} & \second{37.61}{2.57}
& \res{33.08}{3.15} & \res{13.58}{2.45} & \res{23.96}{3.08} \\

GLGC (CVPR'26)
& \res{32.59}{1.57} & \res{16.44}{1.41} & \res{45.07}{1.77}
& \res{30.07}{2.08} & \res{11.47}{0.97} & \res{24.55}{1.78}
& \second{33.17}{1.39} & \second{16.08}{1.05} & \second{28.68}{1.69} \\

\textbf{Ours}
& \best{44.97}{1.87} & \best{29.24}{2.66} & \best{60.41}{2.44}
& \best{41.20}{3.08} & \best{21.23}{2.47} & \best{40.27}{3.59}
& \best{37.37}{4.22} & \best{16.24}{2.10} & \best{30.22}{3.95} \\


\midrule
\addlinespace[2pt]

\multirow{2}{*}{Method}
& \multicolumn{3}{c}{Reuters}
& \multicolumn{3}{c}{Caltech5V}
& \multicolumn{3}{c}{NUS-WIDE} \\

\cmidrule(lr){2-4}
\cmidrule(lr){5-7}
\cmidrule(lr){8-10}

& ACC & ARI & NMI
& ACC & ARI & NMI
& ACC & ARI & NMI \\

\midrule

GLGC (CVPR'26)
& \second{21.45}{0.48} & \second{0.63}{0.18} & \second{1.62}{0.31}
& \second{51.04}{5.02} & \second{24.75}{5.23} & \second{37.29}{4.80}
& \second{11.27}{0.43} & \second{1.35}{0.27} & \second{12.34}{0.42} \\

\textbf{Ours}
& \best{48.13}{0.74} & \best{19.75}{0.77} & \best{24.15}{0.94}
& \best{80.70}{0.72} & \best{64.53}{1.16} & \best{67.00}{1.02}
& \best{13.58}{0.24} & \best{3.74}{0.20} & \best{17.36}{0.30} \\

\bottomrule
\end{tabular}
\end{adjustbox}

\end{table*}

\section{Ablation Studies}
\label{Appendix_Ablation}
This section presents the impact of key module designs on model performance.

\paragraph{Loss Component Ablation.} We conduct ablation studies on the dual-view CUB dataset and the multi-view Caltech5V dataset under incomplete multi-view settings with varying missing rates, and the clustering results are reported in ~\Cref{Ablation_Loss}. Specifically, we employ the autoencoder trained solely with the reconstruction loss as the baseline and activate the remaining objectives individually and in combination associated with the remaining modules to evaluate the effectiveness of individual components and their combinations. As can be observed, introducing \(\mathcal{L}_{PCC}\) alone leads to a degradation in clustering performance. This result suggests that without sufficient representation learning and prototype warm-up, the model is unable to establish reliable prototypes with meaningful semantic structures at the early training stage. Performing cross-view prototype alignment under such conditions may reinforce inaccurate prototype correspondences and further amplify the representation discrepancy across views, thereby deteriorating the underlying clustering structure. Moreover, CUB and Caltech5V exhibit different dependencies on the proposed components. On CUB, the model relies more heavily on \(\mathcal{L}_{CLU}\). Sharpening the cluster assignments first produces more compact and discriminative cluster structures, which subsequently provide a more reliable semantic basis for cross-view prototype alignment and facilitate further performance improvements. In contrast, on Caltech5V, \(\mathcal{L}_{PAL}\) alone is sufficient to construct a relatively high-quality and structurally stable prototype space. Consequently, incorporating cross-view prototype alignment on top of such prototypes yields a more pronounced improvement in clustering performance.

Overall, ReCAP achieves the best performance on both datasets when all components are jointly incorporated. Notably, the complete model not only provides consistent improvements in clustering accuracy (ACC), but also achieves more substantial gains in ARI and NMI. These results demonstrate the complementary effects among the proposed modules: their integration improves not only the correctness of sample assignments but also the overall quality and structural consistency of the resulting clusters.

\begin{table}[!h]
    
    \centering
    \caption{
        Ablation study of different loss components on CUB and Caltech5V.
        Results are reported as mean$\pm$standard deviation (\%).
        The best results are highlighted in bold.
    }
    \label{tab:loss_ablation}
    \setlength{\tabcolsep}{2.5pt}
    \renewcommand{\arraystretch}{1.12}

    \resizebox{\textwidth}{!}{%
    \begin{tabular}{@{}cccccccccccccccc@{}}
        \toprule
        \multirow{3}{*}{$\mathcal{L}_{REC}$}
        & \multirow{3}{*}{$\mathcal{L}_{PAL}$}
        & \multirow{3}{*}{$\mathcal{L}_{PCC}$}
        & \multirow{3}{*}{$\mathcal{L}_{CLU}$}
        & \multicolumn{6}{c}{CUB}
        & \multicolumn{6}{c}{Caltech5V} \\
        \cmidrule(lr){5-10}
        \cmidrule(lr){11-16}

        & & & 
        & \multicolumn{3}{c}{Rate $=0.3$}
        & \multicolumn{3}{c}{Rate $=0.5$}
        & \multicolumn{3}{c}{Rate $=0.3$}
        & \multicolumn{3}{c}{Rate $=0.5$} \\
        \cmidrule(lr){5-7}
        \cmidrule(lr){8-10}
        \cmidrule(lr){11-13}
        \cmidrule(lr){14-16}

        & & &
        & ACC
        & ARI
        & NMI
        & ACC
        & ARI
        & NMI
        & ACC
        & ARI
        & NMI
        & ACC
        & ARI
        & NMI \\
        \midrule

        \cmark & & &
        & \ms{44.10}{1.20}
        & \ms{33.85}{1.28}
        & \ms{50.65}{1.62}
        & \ms{37.43}{3.93}
        & \ms{21.44}{3.87}
        & \ms{42.08}{3.44}
        & \ms{42.20}{4.95}
        & \ms{29.53}{7.03}
        & \ms{37.95}{5.74}
        & \ms{29.23}{4.72}
        & \ms{15.38}{4.54}
        & \ms{21.37}{4.84} \\

        \cmark & \cmark & &
        & \ms{76.10}{3.57}
        & \ms{58.73}{4.72}
        & \ms{68.84}{3.32}
        & \ms{76.17}{1.85}
        & \ms{56.65}{2.92}
        & \ms{66.51}{2.20}
        & \ms{77.53}{4.83}
        & \ms{60.77}{6.04}
        & \ms{67.04}{3.84}
        & \ms{78.27}{4.59}
        & \ms{61.08}{6.01}
        & \ms{66.53}{3.78} \\

        \cmark & & \cmark &
        & \ms{35.40}{3.26}
        & \ms{23.07}{2.51}
        & \ms{40.74}{1.91}
        & \ms{30.77}{1.85}
        & \ms{16.07}{1.29}
        & \ms{35.07}{2.73}
        & \ms{34.94}{3.35}
        & \ms{11.51}{3.21}
        & \ms{17.33}{4.20}
        & \ms{26.66}{1.85}
        & \ms{11.45}{1.54}
        & \ms{16.33}{1.78} \\

        \cmark & & & \cmark
        & \ms{44.03}{3.81}
        & \ms{33.86}{3.82}
        & \ms{52.51}{2.86}
        & \ms{36.10}{3.35}
        & \ms{23.56}{3.64}
        & \ms{44.92}{3.79}
        & \ms{41.36}{1.88}
        & \ms{22.70}{2.73}
        & \ms{31.02}{3.22}
        & \ms{33.74}{3.86}
        & \ms{16.30}{0.84}
        & \ms{24.07}{0.95} \\

        \cmark & \cmark & \cmark &
        & \ms{68.97}{2.54}
        & \ms{57.47}{2.75}
        & \ms{68.68}{2.33}
        & \ms{63.73}{3.64}
        & \ms{48.87}{2.65}
        & \ms{62.00}{2.55}
        & \ms{89.11}{1.22}
        & \ms{78.69}{2.30}
        & \ms{80.94}{1.75}
        & \ms{83.81}{2.35}
        & \ms{69.60}{3.61}
        & \ms{73.75}{2.31} \\

        \cmark & \cmark & & \cmark
        & \ms{82.90}{1.74}
        & \ms{68.14}{2.60}
        & \ms{75.09}{1.83}
        & \ms{80.33}{1.48}
        & \ms{63.40}{2.37}
        & \ms{71.34}{1.98}
        & \ms{77.66}{7.55}
        & \ms{64.67}{8.59}
        & \ms{69.61}{6.04}
        & \ms{77.87}{7.13}
        & \ms{63.01}{8.84}
        & \ms{68.02}{5.96} \\

        \cmark & & \cmark & \cmark
        & \ms{37.77}{2.35}
        & \ms{25.44}{2.55}
        & \ms{43.75}{2.40}
        & \ms{35.43}{1.40}
        & \ms{21.95}{2.50}
        & \ms{41.77}{2.32}
        & \ms{35.46}{1.78}
        & \ms{15.63}{2.09}
        & \ms{21.73}{2.70}
        & \ms{32.87}{1.15}
        & \ms{14.10}{1.54}
        & \ms{20.17}{1.94} \\

        \rowcolor{gray!8}
        \cmark & \cmark & \cmark & \cmark
        & \bms{83.37}{2.43}
        & \bms{69.10}{3.40}
        & \bms{76.36}{2.30}
        & \bms{81.17}{2.29}
        & \bms{65.06}{2.66}
        & \bms{72.62}{2.01}
        & \bms{89.96}{0.94}
        & \bms{80.73}{1.58}
        & \bms{82.81}{1.51}
        & \bms{88.89}{0.40}
        & \bms{78.66}{0.64}
        & \bms{80.72}{0.64} \\
    
        \bottomrule
        \label{Ablation_Loss}
    \end{tabular}%
    }
\end{table}

\paragraph{PCC Objective Ablation.}
\Cref{tab:pcc_ablation} isolates the contributions of the cyclic-return objective $\mathcal{L}_{\mathrm{ret}}$ and visitation regularizer $\mathcal{L}_{\mathrm{visit}}$. Using $\mathcal{L}_{\mathrm{ret}}$ alone already yields strong performance on both datasets, whereas $\mathcal{L}_{\mathrm{visit}}$ alone is markedly less effective, particularly on Caltech5V. This difference reflects their distinct roles: $\mathcal{L}_{\mathrm{ret}}$ provides a prototype-specific cyclic correspondence signal, while $\mathcal{L}_{\mathrm{visit}}$ only regulates the marginal coverage of the returned probability mass. Adding $\mathcal{L}_{\mathrm{visit}}$ to the return objective improves ACC and ARI on CUB while maintaining comparable NMI. On Caltech5V, the combined objective improves ACC, ARI, and NMI over the return-only variant by $0.83$, $1.52$, and $1.36$ percentage points, respectively. It also reduces the standard deviation of every metric relative to the return-only variant. These results indicate that $\mathcal{L}_{\mathrm{ret}}$ provides the primary calibration signal, while $\mathcal{L}_{\mathrm{visit}}$ discourages degenerate marginal visitation and improves run-to-run stability.

\begin{table*}[t]
\centering
\caption{Ablation study of $\mathcal{L}_{\mathrm{ret}}$ and
$\mathcal{L}_{\mathrm{visit}}$. The best and second-best results are
highlighted in bold and underlined, respectively.}
\label{tab:pcc_ablation}
\small
\setlength{\tabcolsep}{4.5pt}
\renewcommand{\arraystretch}{1.12}
\begin{tabular}{ccccc ccc}
\toprule
$\mathcal{L}_{\mathrm{ret}}$
& $\mathcal{L}_{\mathrm{visit}}$
& \multicolumn{3}{c}{CUB}
& \multicolumn{3}{c}{Caltech5V} \\
\cmidrule(lr){3-5}
\cmidrule(lr){6-8}
& & ACC & ARI  & NMI 
& ACC & ARI  & NMI  \\
\midrule

\checkmark & 
& \second{81.00}{3.24}
& \second{64.82}{4.29}
& \best{72.69}{3.16}
& \second{88.06}{1.34}
& \second{77.14}{2.53}
& \second{79.36}{2.16} \\

& \checkmark
& \res{80.07}{0.95}
& \res{62.98}{1.25}
& \res{70.90}{1.23}
& \res{77.87}{7.13}
& \res{62.86}{8.84}
& \res{67.79}{5.98} \\

\checkmark & \checkmark
& \best{81.17}{2.29}
& \best{65.06}{2.66}
& \second{72.62}{2.01}
& \best{88.89}{0.40}
& \best{78.66}{0.64}
& \best{80.72}{0.64} \\

\bottomrule
\end{tabular}
\end{table*}

\begin{figure}[!h]
    \centering

    \begin{subfigure}[b]{0.32\linewidth}
        \centering
        \includegraphics[width=\linewidth]{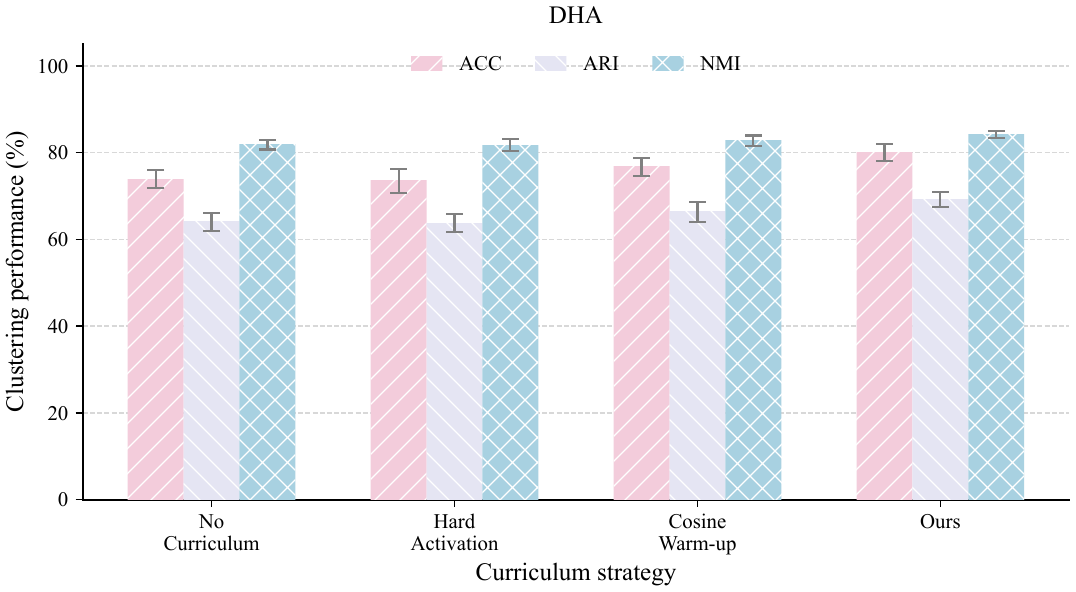}
        \caption{DHA}
        \label{fig:curriculum_sub1}
    \end{subfigure}
    \hfill
    \begin{subfigure}[b]{0.32\linewidth}
        \centering
        \includegraphics[width=\linewidth]{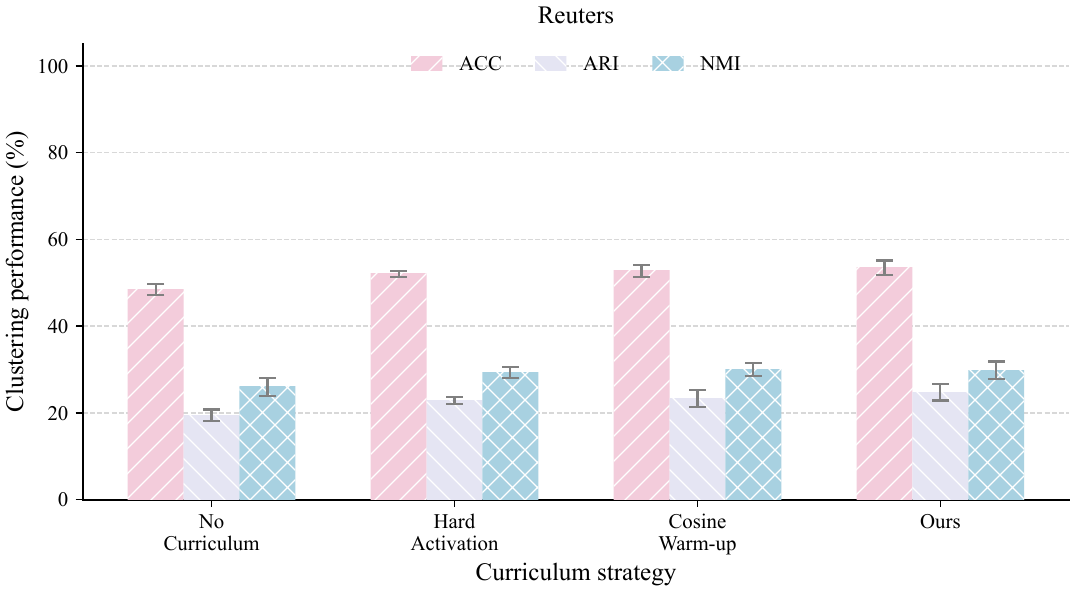}
        \caption{Reuters}
        \label{fig:curriculum_sub2}
    \end{subfigure}
    \hfill
    \begin{subfigure}[b]{0.32\linewidth}
        \centering
        \includegraphics[width=\linewidth]{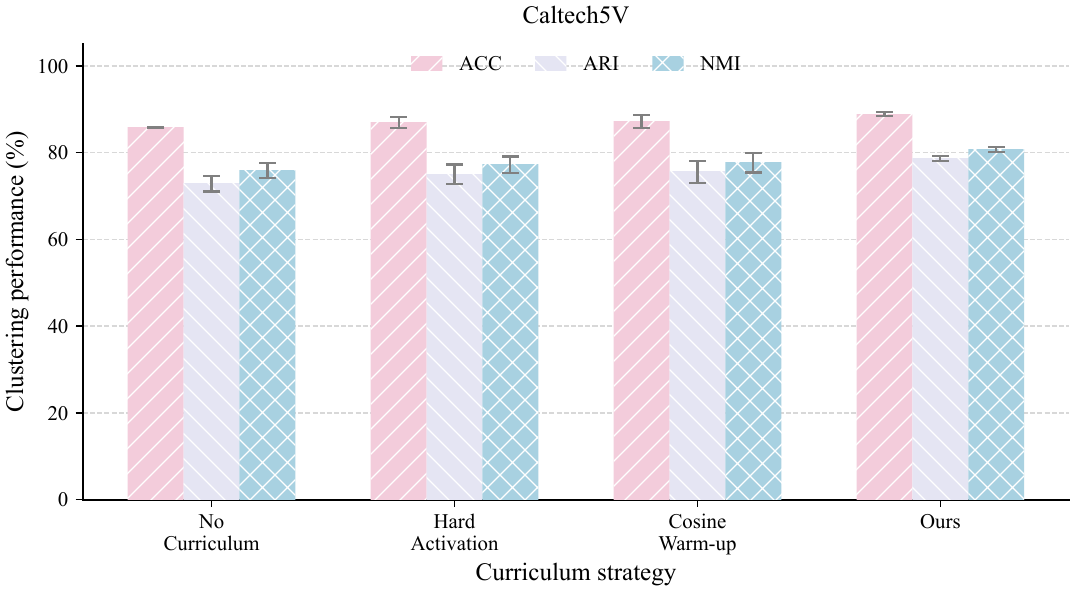}
        \caption{Caltech5V}
        \label{fig:curriculum_sub3}
    \end{subfigure}

    \caption{Effect of different warm-up scheduling strategies on clustering performance.}
    \label{Curriculum}
\end{figure}

\paragraph{Effect of Warm-up Scheduling Strategies.} 
We further examine how different objective scheduling strategies affect performance under the incomplete setting with a missing rate of $0.5$. We compare four variants: (i) \emph{No Curriculum}, where all objectives are optimized with their full weights from the start; (ii) \emph{Hard Activation}, where the prototype-related objectives are switched to their full weights at the scheduled epoch; (iii) \emph{Cosine Warm-up}, which gradually increases their weights according to a cosine schedule; and (iv) \emph{Linear Warm-up}, adopted as the default in ReCAP, where the corresponding weights increase linearly during the warm-up stage. As shown in \Cref{Curriculum}, gradually introducing the prototype-related objectives is generally more effective than applying them at full strength either from the beginning or through abrupt activation. Cosine warm-up already yields strong results, while linear warm-up performs best in eight of the nine dataset--metric combinations. The difference is especially clear on Caltech5V, where the linear schedule achieves the highest ACC, ARI, and NMI and also shows noticeably smaller standard deviations across runs. Overall, these results favor a smooth introduction of the prototype-related objectives when training with incomplete views, with the linear schedule providing the most consistent performance among the tested strategies.

{ 
\paragraph{Semantic Consistency of Prototype Correspondences.}
To evaluate the semantic consistency of cross-view prototype correspondences, we use three metrics: Semantic Matching Accuracy (SMA), prototype Purity, and Class Coverage Rate (CCR), as defined in Appendix \ref{Appendix_Define_1} and \ref{Appendix_Additional_Metrics}. We compare ReCAP with two variants: (i) \textbf{Direct Prototype Cycle}, which constructs cyclic transitions directly between prototypes, and (ii) \textbf{w/o PCC}, which removes the PCC module. The results are reported in \Cref{tab:semantic_consistency}.
PCC improves SMA by 6 percentage points over w/o PCC on both CUB and Caltech5V. Compared with direct prototype cycles, PCC improves Purity by 0.03 on CUB and 0.13 on Caltech5V, while achieving the highest CCR on both datasets. These results suggest that sample-mediated cyclic calibration improves the semantic consistency of cross-view prototype correspondences.
}

\begin{table}[t]
\centering
\caption{Semantic consistency of prototype correspondences under the incomplete setting with a missing rate of 0.5.}
\label{tab:semantic_consistency}
\small
\setlength{\tabcolsep}{7pt}
\renewcommand{\arraystretch}{1.12}
\begin{tabular}{ ccccc}
\toprule
Dataset & Variant & SMA (\%) & Purity & CCR (\%) \\
\midrule

\multirow{3}{*}{CUB}
& w/o PCC
& \res{91.00}{11.00}
& \res{0.69}{0.02}
& \res{97.00}{4.00} \\

& Direct Prototype Cycle
& \res{91.00}{7.00}
& \res{0.70}{0.02}
& \res{97.00}{2.00} \\

& PCC
& \best{97.00}{4.00}
& \best{0.73}{0.02}
& \best{99.00}{2.00} \\

\addlinespace[2pt]

\multirow{3}{*}{Caltech5V}
& w/o PCC
& \res{79.00}{4.00}
& \res{0.58}{0.01}
& \res{94.00}{2.00} \\

& Direct Prototype Cycle
& \res{79.00}{3.00}
& \res{0.58}{0.01}
& \res{95.00}{2.00} \\

& PCC
& \best{85.00}{4.00}
& \best{0.71}{0.02}
& \best{98.00}{1.00} \\

\bottomrule
\end{tabular}
\end{table}

{ 

\paragraph{Multi-View Path Consistency Analysis.} 
To assess multi-view mapping coordination, we compare PC (Appendix \ref{Appendix_Additional_Metrics}) with and without PCC. PC measures the agreement between direct prototype mappings and indirect mappings through an intermediate view, as shown in \Cref{tab:multiview-path-consistency}.  With PCC, PC improves by 10.78–15.19 percentage points across the three datasets under the incomplete setting. These results suggest that joint PCC optimization improves agreement between direct and indirect prototype mappings, providing empirical evidence of multi-view path coordination. 
}

\begin{table}[t]
\centering
\caption{Path consistency (PC) with and without PCC in the incomplete-view setting. $\Delta$PC is the difference in percentage points.}
\label{tab:multiview-path-consistency}
\begin{tabular}{lccc}
\toprule
Dataset & w/o PCC (\%) & PCC (\%) & $\Delta$PC (pp) \\
\midrule
Caltech5V & \res{78.38}{0.99} & \best{93.57}{3.06} & $+15.19$ \\
Reuters   & \res{89.22}{6.00} & \best{100.00}{0.00} & $+10.78$ \\
NUS-WIDE  & \res{36.83}{3.00} & \best{51.98}{3.73} & $+15.15$ \\
\bottomrule
\end{tabular}
\end{table}


\section{Hyperparameter Analysis}
\label{Appendix_hyperparameters}
This section further investigates the sensitivity of ReCAP to its key hyperparameters. 

\paragraph{Sensitivity Analysis of Loss Weights. }Specifically, we analyze the weighting coefficients associated with different loss terms on the CUB and DHA datasets under incomplete multi-view settings with missing rates of 0.3 and 0.5, respectively. The corresponding results are illustrated in~\Cref{Hyperparameter_DHA} and ~\Cref{hyperparameter_CUB}. When evaluating the interaction between any two hyperparameters, the remaining one is fixed at its empirically optimal value, allowing the influence of different parameter combinations to be examined more clearly.
For DHA with a missing rate of 0.5, when fixing \(\lambda_1=1\) and varying \(\lambda_2\) and \(\lambda_3\), the clustering performance is mainly affected by \(\lambda_2\). When \(\lambda_2\) takes relatively small values, ReCAP maintains favorable clustering performance over a relatively broad range of \(\lambda_3\), particularly when \(\lambda_3 \leq 10\), indicating a certain degree of robustness to \(\lambda_3\). Further observations from the \((\lambda_1,\lambda_2)\) and \((\lambda_1,\lambda_3)\) settings show that the clustering performance is more sensitive to \(\lambda_1\). As \(\lambda_1\) decreases, ACC, ARI, and NMI exhibit varying degrees of degradation, suggesting that an appropriate weight for the corresponding loss term is important for preserving a stable clustering structure.
A broadly similar trend can be observed on CUB with a missing rate of 0.3, where the model also exhibits noticeable sensitivity to \(\lambda_1\). In particular, when jointly varying \(\lambda_1\) and \(\lambda_3\), the clustering performance improves considerably as both hyperparameters increase, indicating a stronger complementary effect between the corresponding objectives on CUB. Overall, ReCAP maintains relatively stable clustering performance over a reasonably broad range of hyperparameter settings, while the optimal balance among different loss terms remains moderately dataset-dependent.

\begin{figure}[!h]
    \centering

    \begin{subfigure}[t]{0.32\columnwidth}
        \centering
        \includegraphics[width=\linewidth]{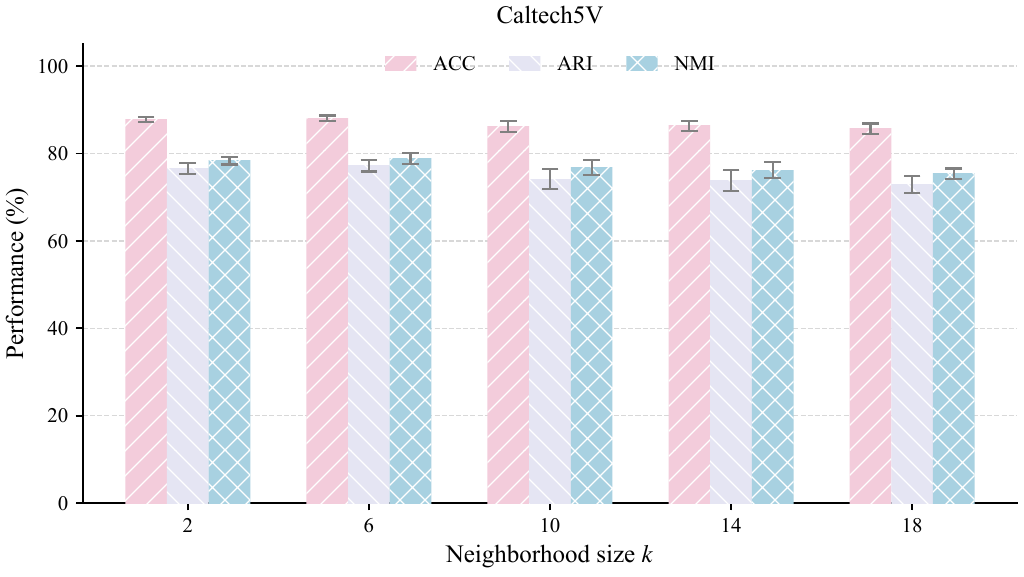}
        \caption{Caltech5V}
        \label{fig:k_caltech5v}
    \end{subfigure}
    \hfill
    \begin{subfigure}[t]{0.32\columnwidth}
        \centering
        \includegraphics[width=\linewidth]{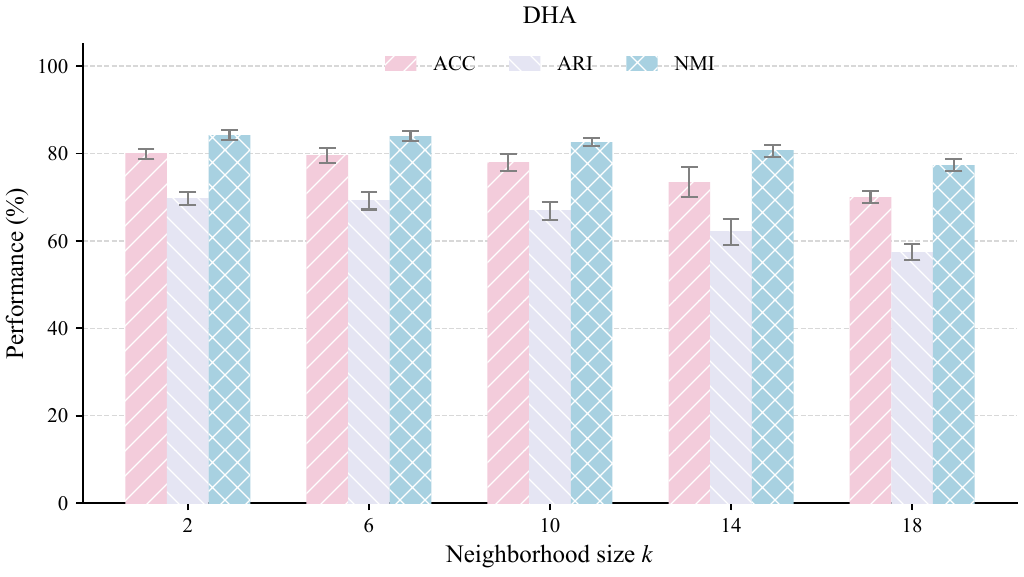}
        \caption{DHA}
        \label{fig:k_dha}
    \end{subfigure}
    \hfill
    \begin{subfigure}[t]{0.32\columnwidth}
        \centering
        \includegraphics[width=\linewidth]{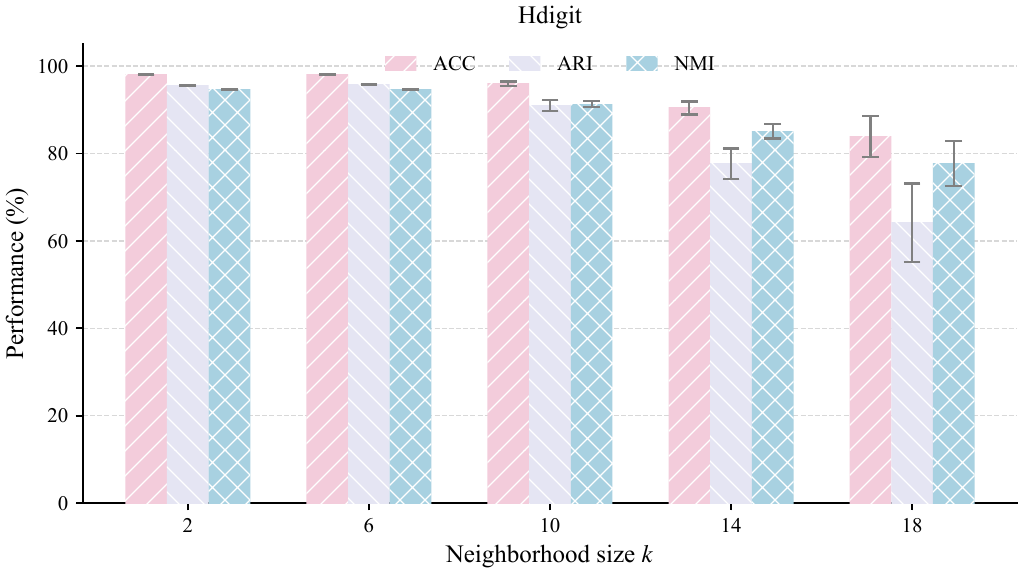}
        \caption{Hdigit}
        \label{fig:k_hdigit}
    \end{subfigure}

    \caption{Sensitivity analysis of $k$ on different datasets.}
    \label{Top_k}
\end{figure}

\paragraph{Sensitivity Analysis of k in MkNN.} To investigate the influence of the neighborhood size \(k\) in the MkNN algorithm of the PAM, we conduct a sensitivity analysis on Hdigit, DHA, and Caltech5V under a composite incomplete-and-noisy setting with the ratio set to 0.5. The results are shown in~\Cref{Top_k}. Caltech5V remains relatively stable across different values of \(k\). As \(k\) increases, the average performance decreases slightly while the standard deviation increases noticeably, with \(k=6\) showing the best stability. In contrast, the clustering performance of DHA and Hdigit decreases as \(k\) increases, accompanied by larger fluctuations. Overall, a small or moderate \(k\) is more suitable for preserving reliable local neighborhood structures, whereas an excessively large \(k\) may introduce noisy relations and degrade clustering performance.

\paragraph{Sensitivity to the Number of Intra-View Transition Steps.}
We investigate the influence of the intra-view propagation depth
$s\in\{0,1,2,3,4\}$. As shown in Figure~10, CUB achieves its best
performance at $s=0$, indicating that direct sample-mediated prototype
transitions are sufficient, whereas additional diffusion may blur its
local correspondence structure. In contrast, Caltech5V benefits from
shallow propagation and achieves the best performance with the lowest
variance at $s=2$. Further increasing $s$ degrades its performance,
suggesting that excessive probability diffusion may lead to
over-smoothing. Reuters remains relatively stable across different
depths: although $s=4$ yields slightly higher ACC and NMI, its results
overlap with those of $s=2$ within the standard deviations. Overall,
direct or shallow transitions ($s\leq2$) are generally sufficient to
achieve strong and stable performance, while deeper propagation provides
no consistent benefit.

\begin{figure*}[h]
    \centering

    \begin{subfigure}[t]{0.32\textwidth}
        \centering
        \includegraphics[width=\linewidth]{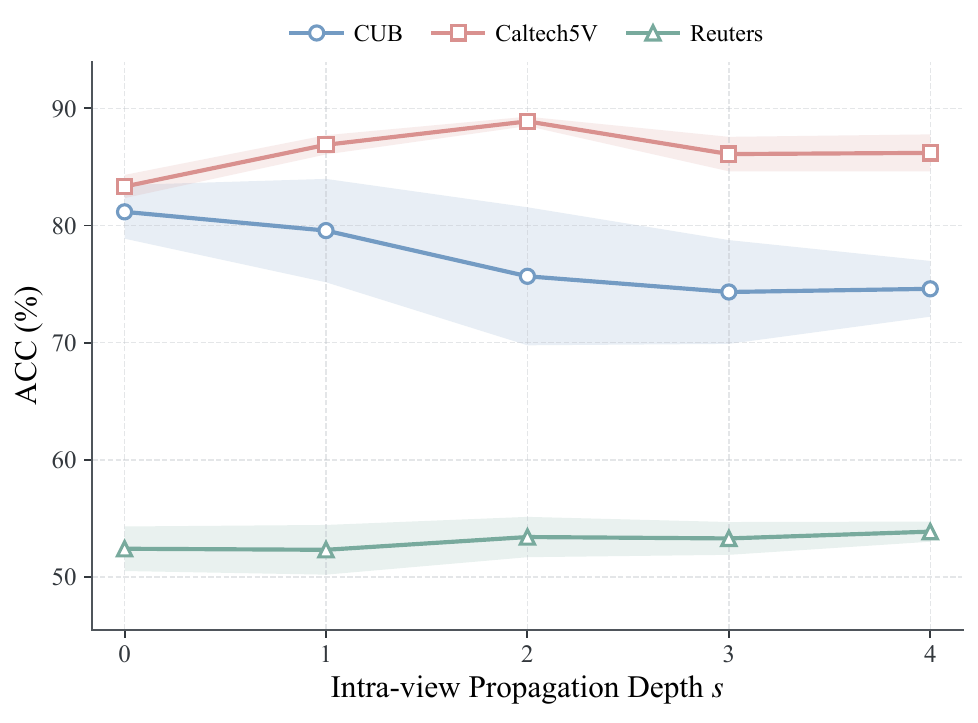}
        \caption{ACC sensitivity.}
        \label{fig:subfig_a}
    \end{subfigure}
    \hfill
    \begin{subfigure}[t]{0.32\textwidth}
        \centering
        \includegraphics[width=\linewidth]{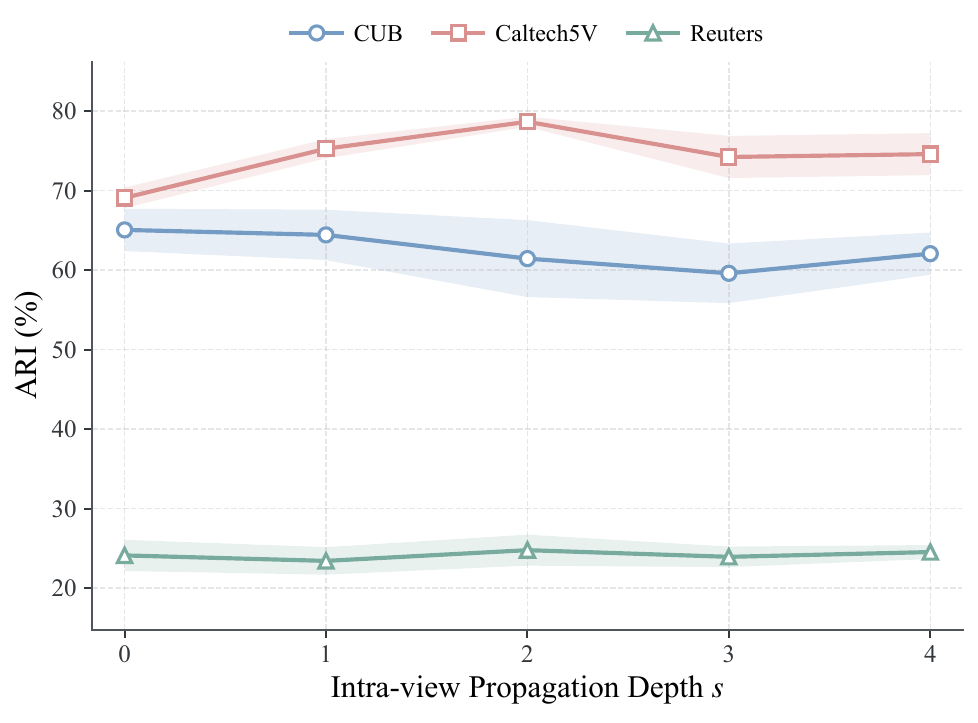}
        \caption{ARI sensitivity.}
        \label{fig:subfig_b}
    \end{subfigure}
    \hfill
    \begin{subfigure}[t]{0.32\textwidth}
        \centering
        \includegraphics[width=\linewidth]{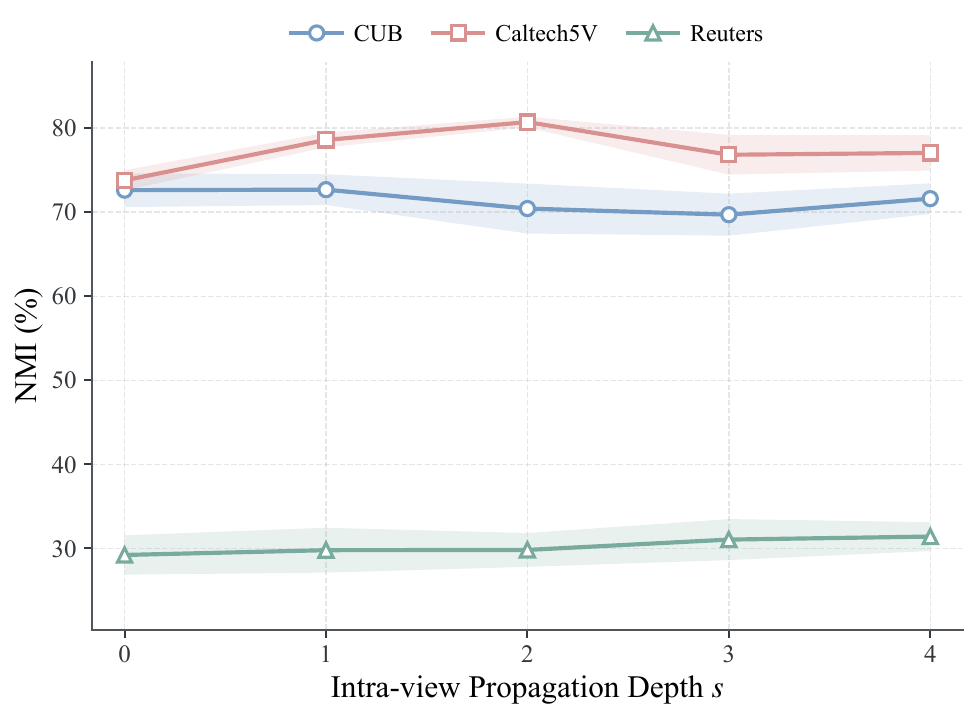}
        \caption{NMI sensitivity.}
        \label{fig:subfig_c}
    \end{subfigure}

    \caption{Sensitivity of ReCAP to the intra-view propagation depth $s$ in PCC:(a) ACC, (b) ARI, and (c) NMI. Solid lines report the mean performance over five independent runs, while the shaded regions denote one standard deviation. Setting $s=0$ removes intra-view sample diffusion while retaining the sample-mediated cyclic prototype transition.}
    \label{fig:s_sensitivity}
\end{figure*}

\begin{figure*}[t]
    \centering

    \begin{subfigure}[b]{0.32\textwidth}
        \centering
        \includegraphics[width=\textwidth]{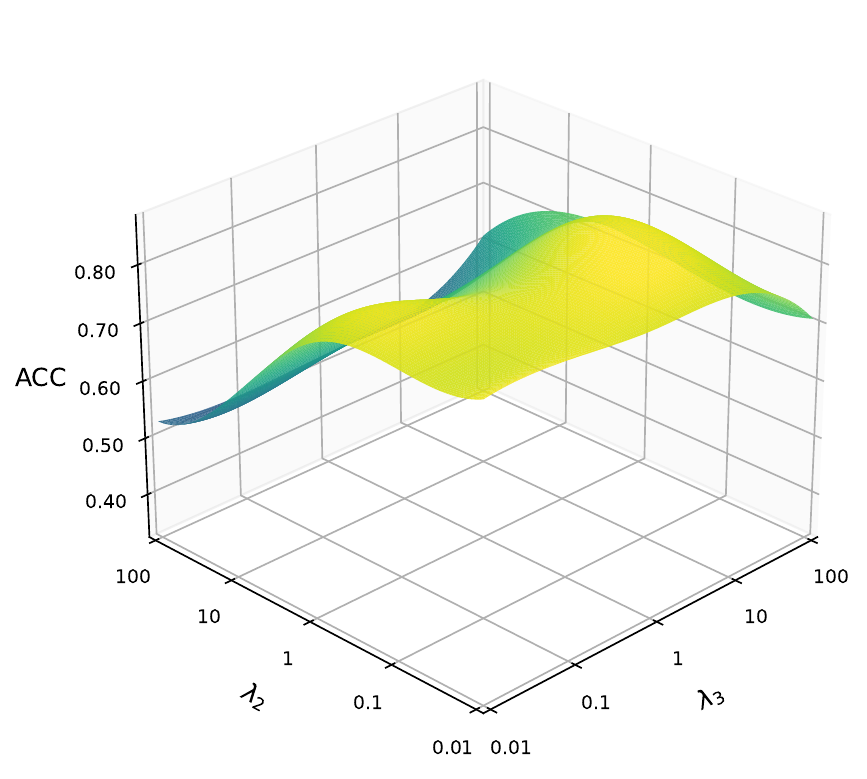}
        \caption{ACC w.r.t. $\lambda_2$ and $\lambda_3$}
        \label{fig:dha_lambda_a}
    \end{subfigure}
    \hfill
    \begin{subfigure}[b]{0.32\textwidth}
        \centering
        \includegraphics[width=\textwidth]{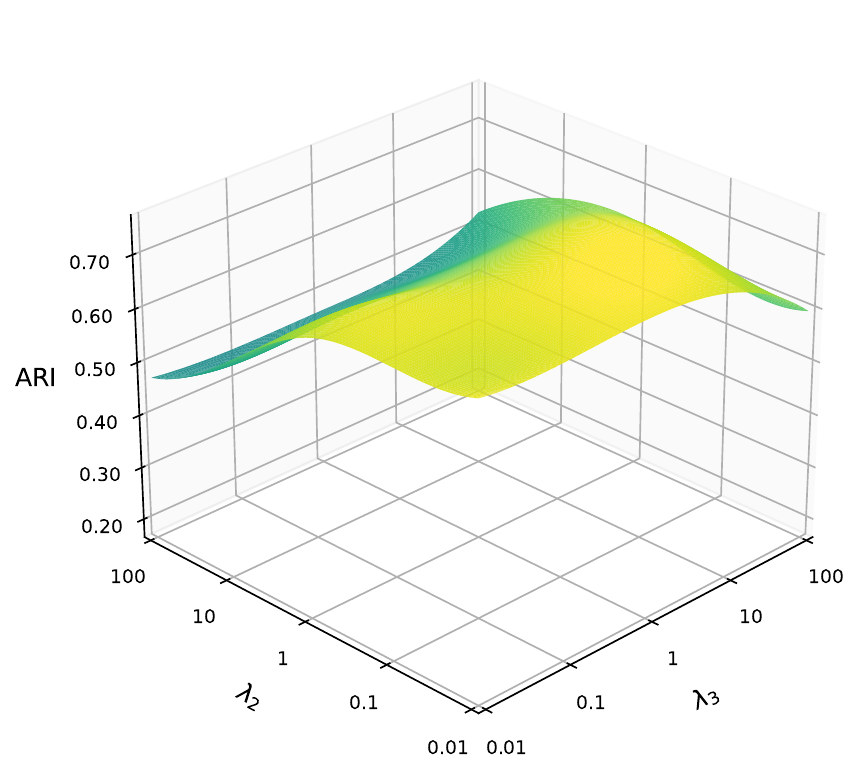}
        \caption{ARI w.r.t. $\lambda_2$ and $\lambda_3$ }
        \label{fig:dha_lambda_b}
    \end{subfigure}
    \hfill
    \begin{subfigure}[b]{0.32\textwidth}
        \centering
        \includegraphics[width=\textwidth]{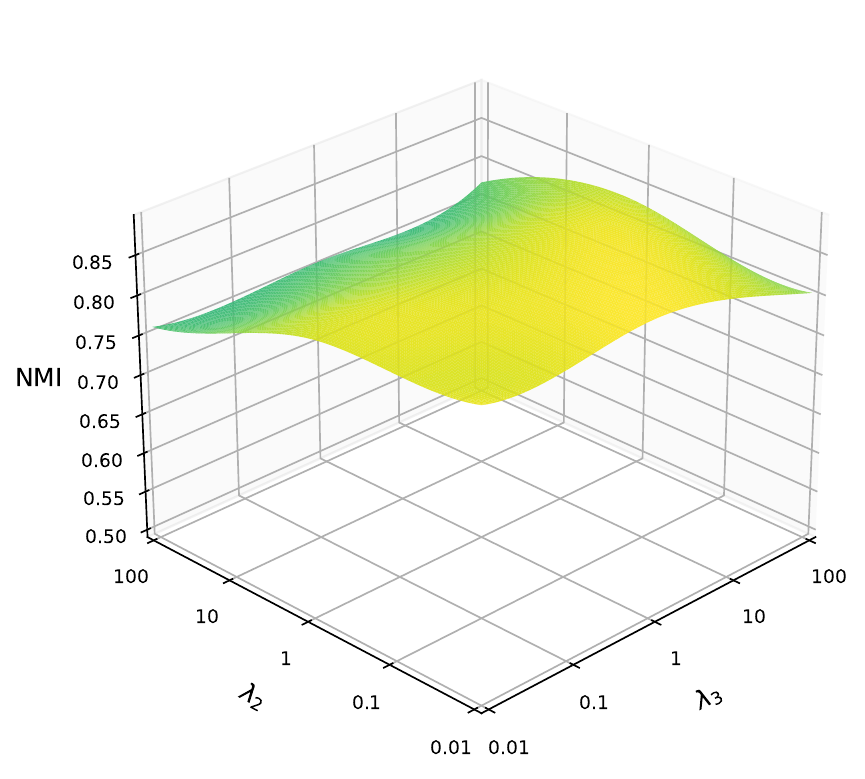}
        \caption{NMI w.r.t. $\lambda_2$ and $\lambda_3$ }
        \label{fig:dha_lambda_c}
    \end{subfigure}

    \vspace{0.5em}

    \begin{subfigure}[b]{0.32\textwidth}
        \centering
        \includegraphics[width=\textwidth]{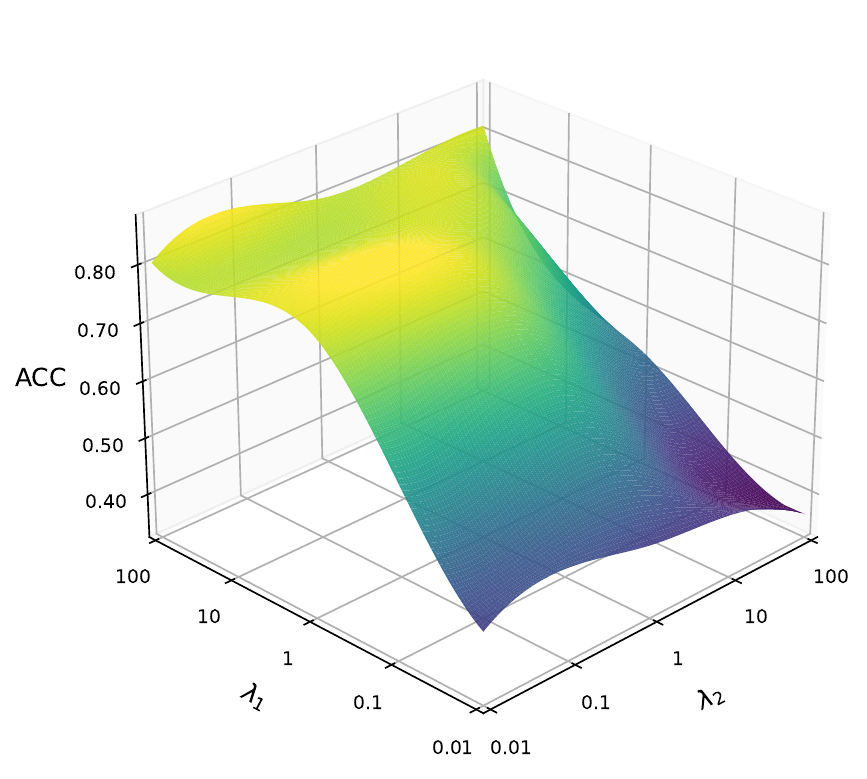}
        \caption{ACC w.r.t. $\lambda_1$ and $\lambda_2$}
        \label{fig:dha_lambda_d}
    \end{subfigure}
    \hfill
    \begin{subfigure}[b]{0.32\textwidth}
        \centering
        \includegraphics[width=\textwidth]{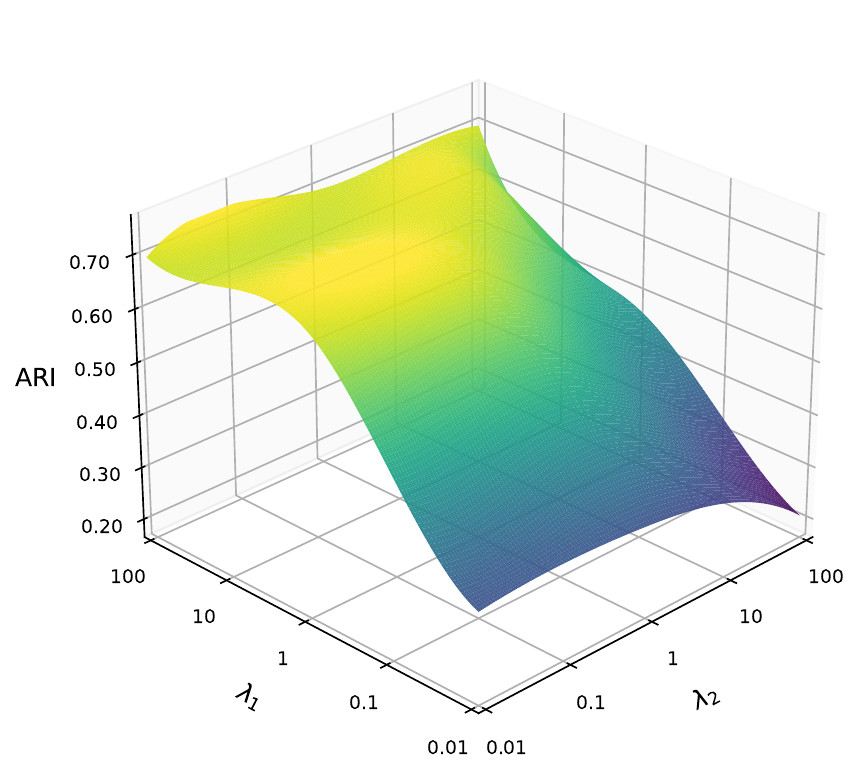}
        \caption{ARI w.r.t. $\lambda_1$ and $\lambda_2$ }
        \label{fig:dha_lambda_e}
    \end{subfigure}
    \hfill
    \begin{subfigure}[b]{0.32\textwidth}
        \centering
        \includegraphics[width=\textwidth]{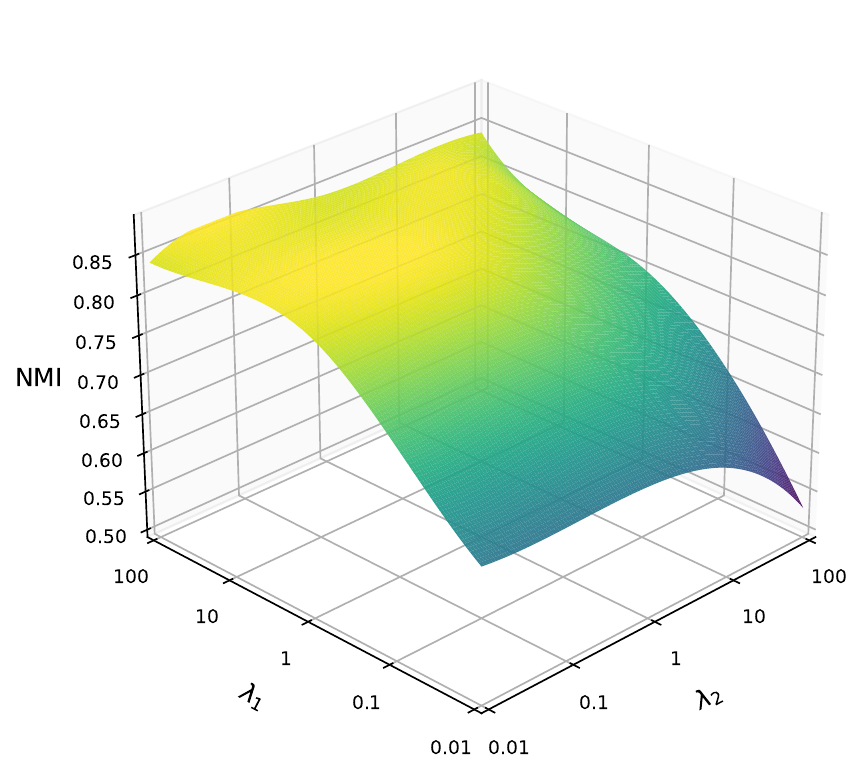}
        \caption{NMI w.r.t. $\lambda_1$ and $\lambda_2$}
        \label{fig:dha_lambda_f}
    \end{subfigure}

    \vspace{0.5em}

    \begin{subfigure}[b]{0.32\textwidth}
        \centering
        \includegraphics[width=\textwidth]{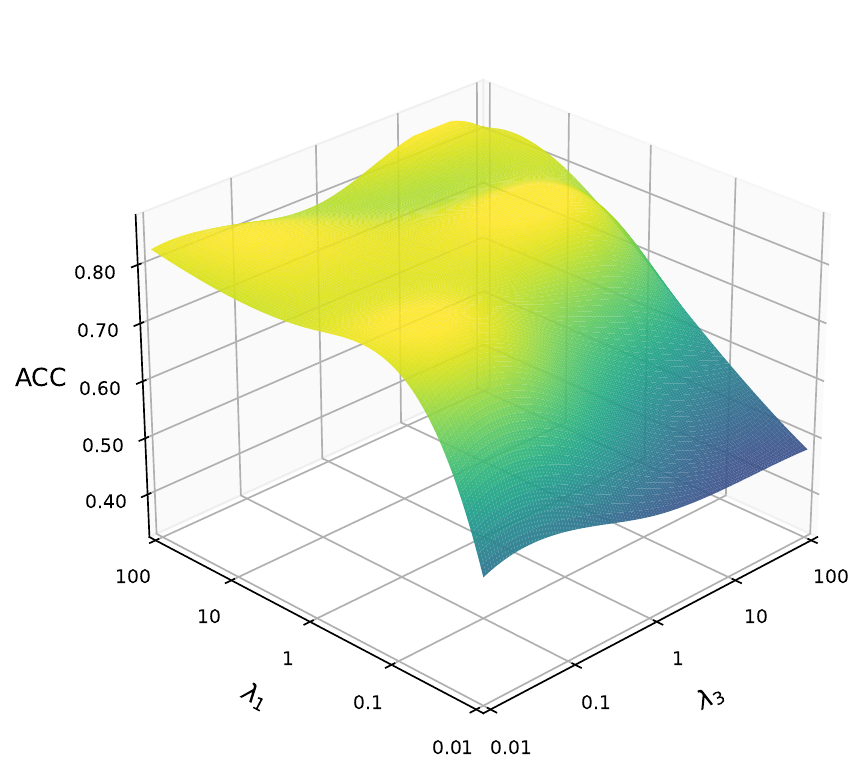}
        \caption{ACC w.r.t. $\lambda_1$ and $\lambda_3$ }
        \label{fig:dha_lambda_g}
    \end{subfigure}
    \hfill
    \begin{subfigure}[b]{0.32\textwidth}
        \centering
        \includegraphics[width=\textwidth]{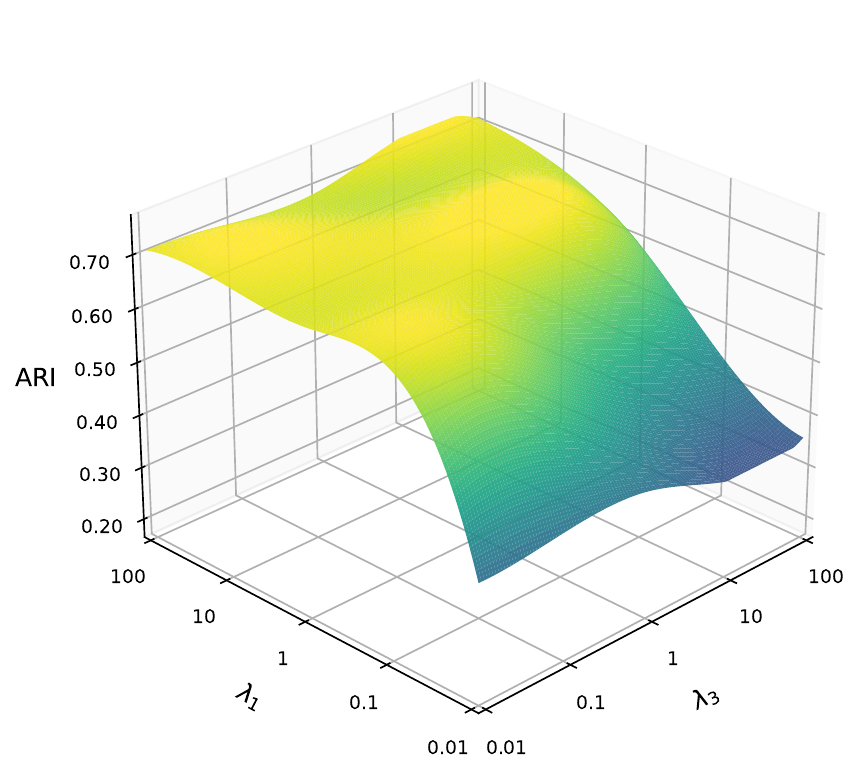}
        \caption{ARI w.r.t. $\lambda_1$ and $\lambda_3$ }
        \label{fig:dha_lambda_h}
    \end{subfigure}
    \hfill
    \begin{subfigure}[b]{0.32\textwidth}
        \centering
        \includegraphics[width=\textwidth]{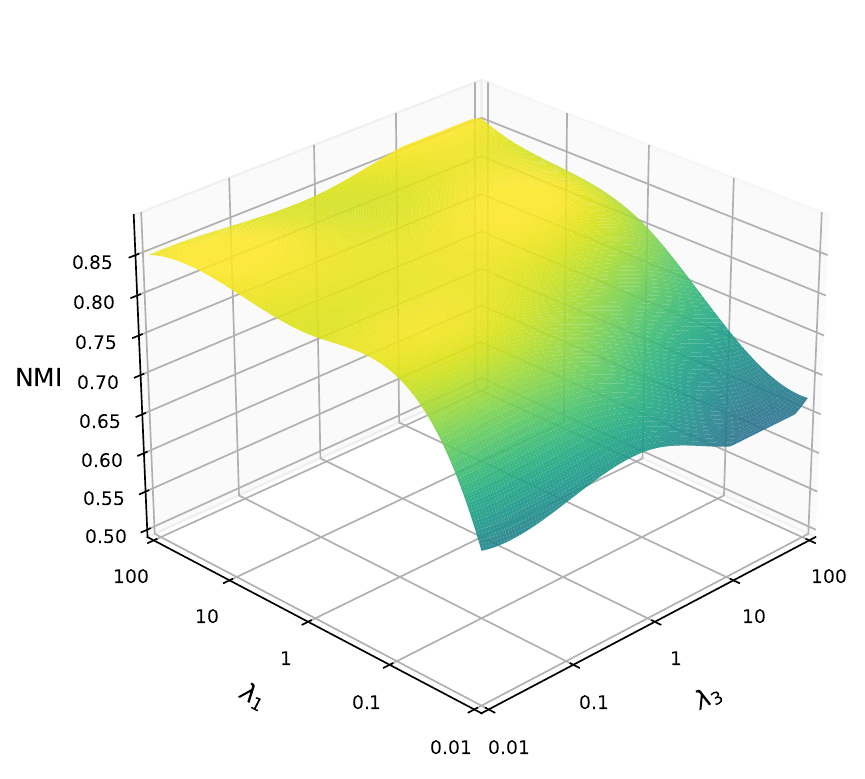}
        \caption{NMI w.r.t. $\lambda_1$ and $\lambda_3$ }
        \label{fig:dha_lambda_i}
    \end{subfigure}

    \caption{Hyperparameter sensitivity analysis of $\lambda_1$, $\lambda_2$, and $\lambda_3$ on the DHA dataset in terms of ACC, ARI, and NMI.}
    \label{Hyperparameter_DHA}
\end{figure*}

\begin{figure*}[t]
    \centering

    \begin{subfigure}[b]{0.32\textwidth}
        \centering
        \includegraphics[width=\textwidth]{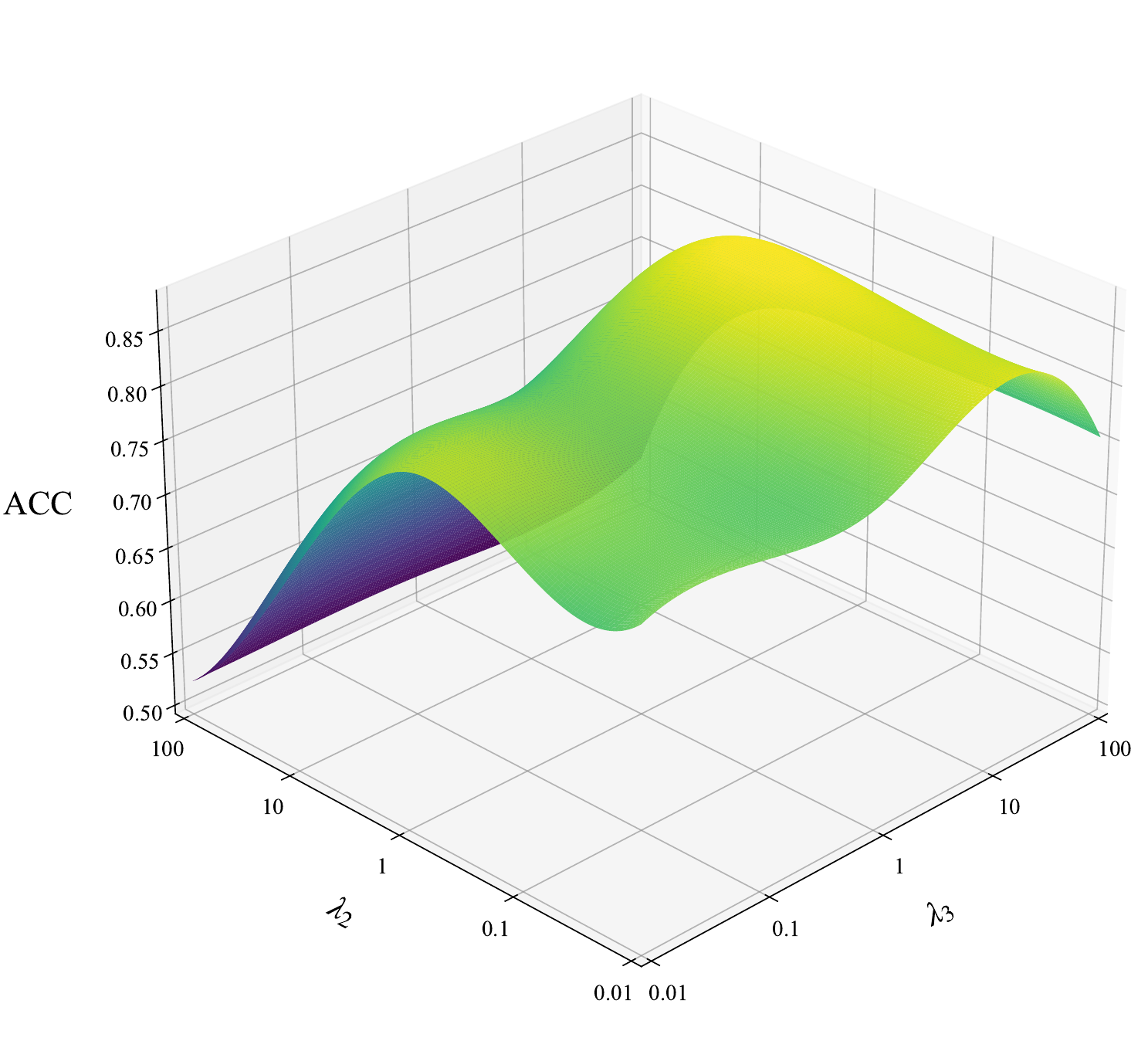}
        \caption{ACC w.r.t. $\lambda_2$ and $\lambda_3$}
        \label{fig:cub_lambda_a}
    \end{subfigure}
    \hfill
    \begin{subfigure}[b]{0.32\textwidth}
        \centering
        \includegraphics[width=\textwidth]{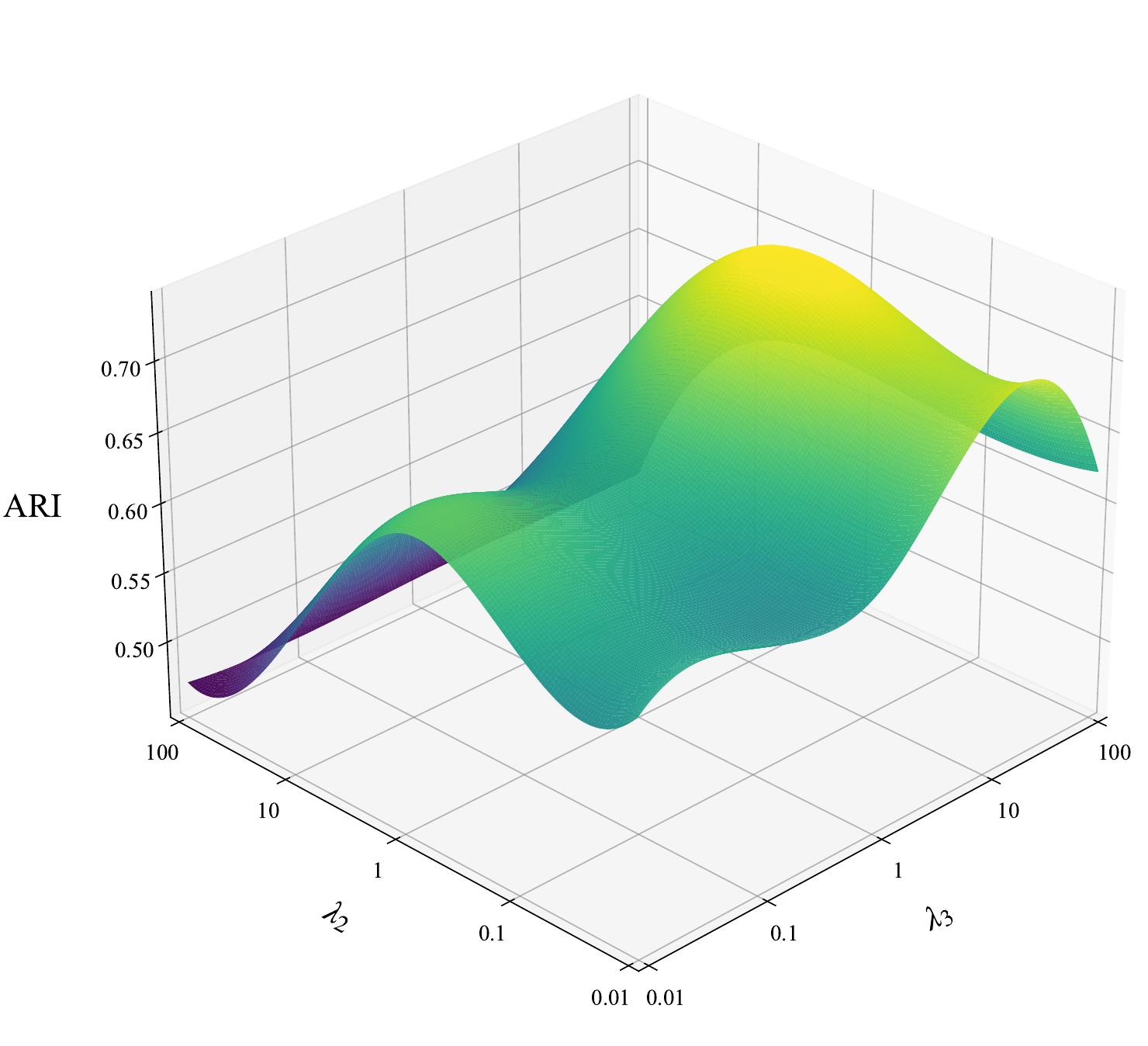}
        \caption{ARI w.r.t. $\lambda_2$ and $\lambda_3$}
        \label{fig:cub_lambda_b}
    \end{subfigure}
    \hfill
    \begin{subfigure}[b]{0.32\textwidth}
        \centering
        \includegraphics[width=\textwidth]{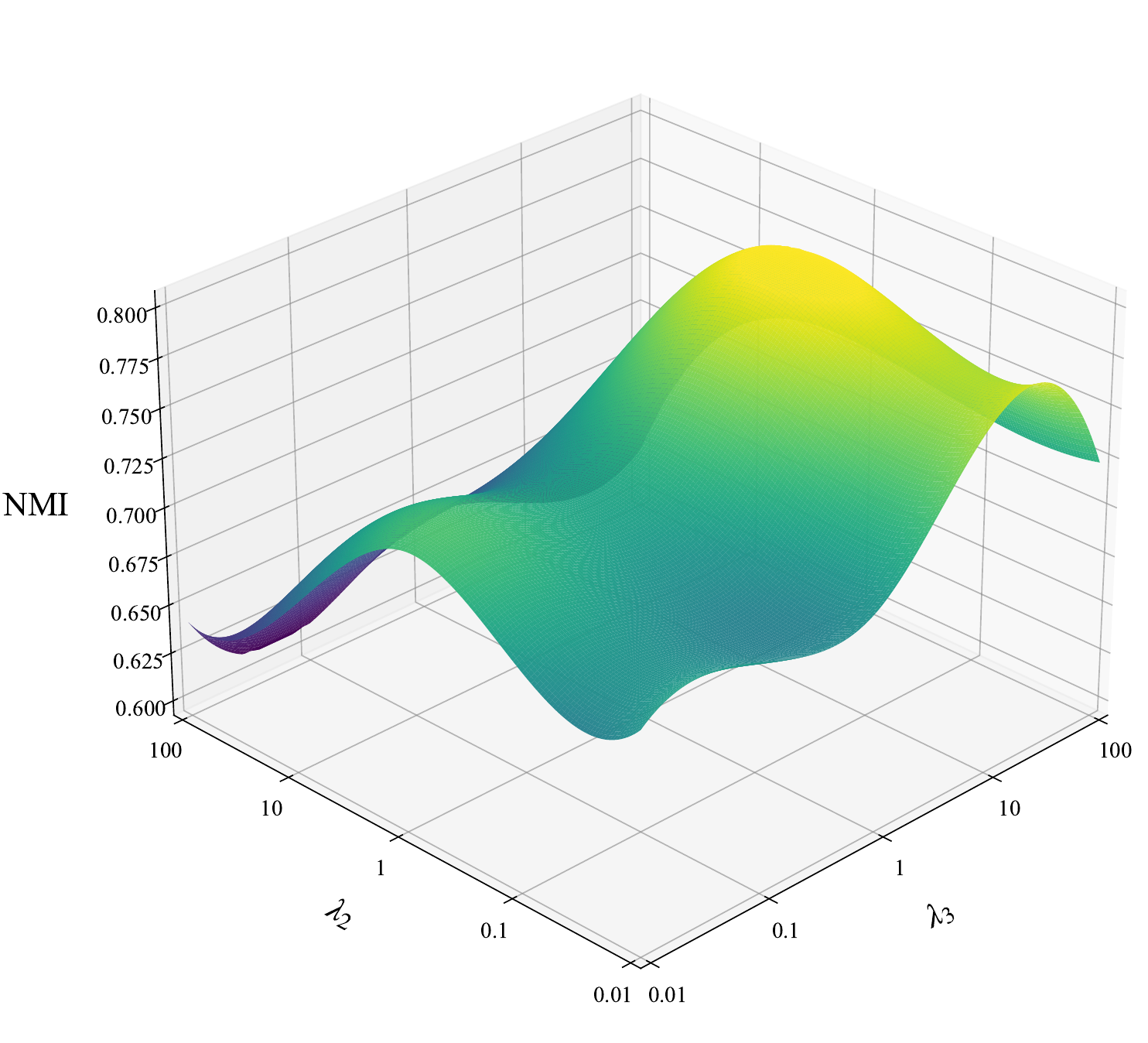}
        \caption{NMI w.r.t. $\lambda_2$ and $\lambda_3$}
        \label{fig:cub_lambda_c}
    \end{subfigure}

    \vspace{0.5em}

    \begin{subfigure}[b]{0.32\textwidth}
        \centering
        \includegraphics[width=\textwidth]{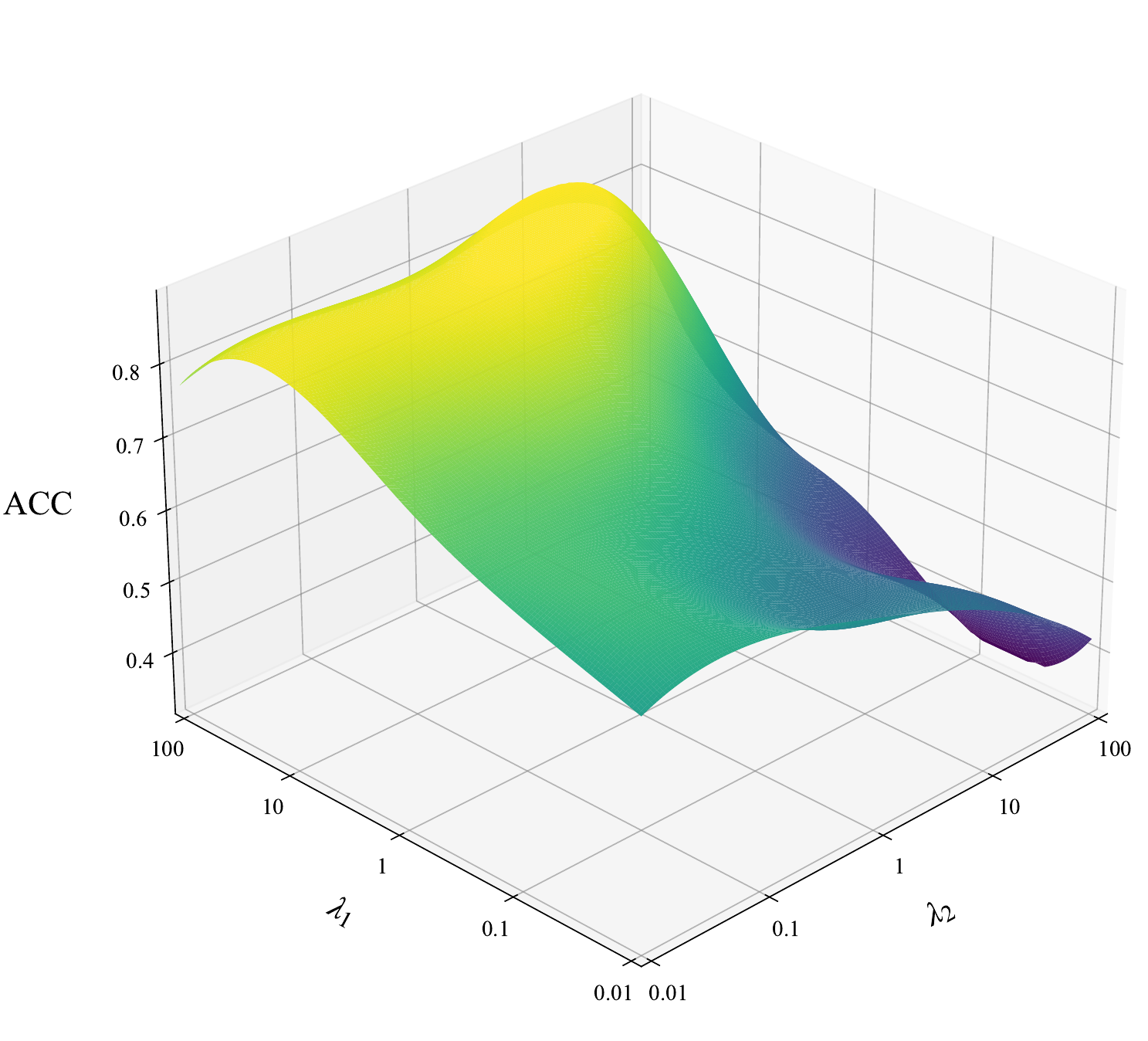}
        \caption{ACC w.r.t. $\lambda_1$ and $\lambda_2$}
        \label{fig:cub_lambda_d}
    \end{subfigure}
    \hfill
    \begin{subfigure}[b]{0.32\textwidth}
        \centering
        \includegraphics[width=\textwidth]{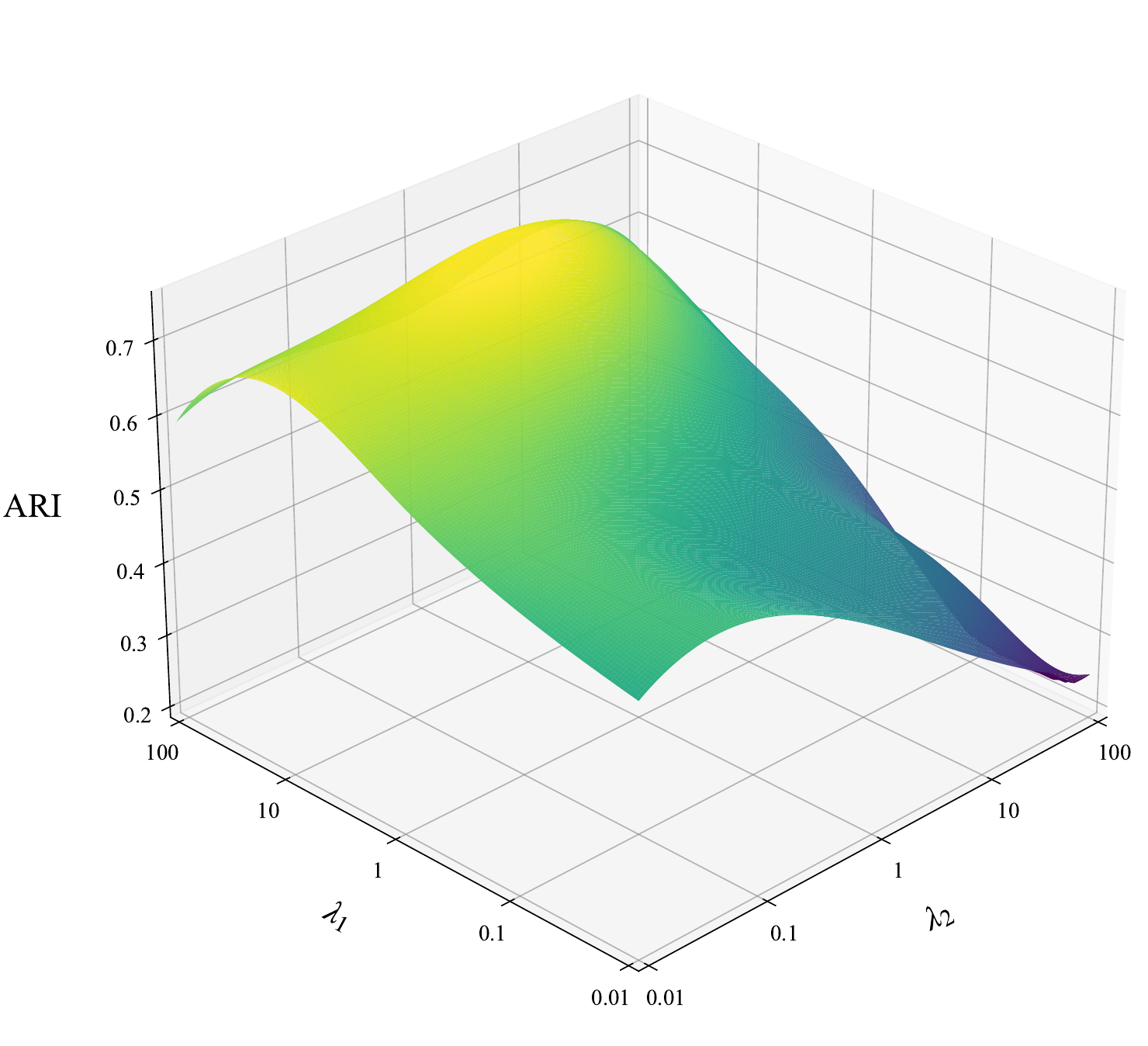}
        \caption{ARI w.r.t. $\lambda_1$ and $\lambda_2$}
        \label{fig:cub_lambda_e}
    \end{subfigure}
    \hfill
    \begin{subfigure}[b]{0.32\textwidth}
        \centering
        \includegraphics[width=\textwidth]{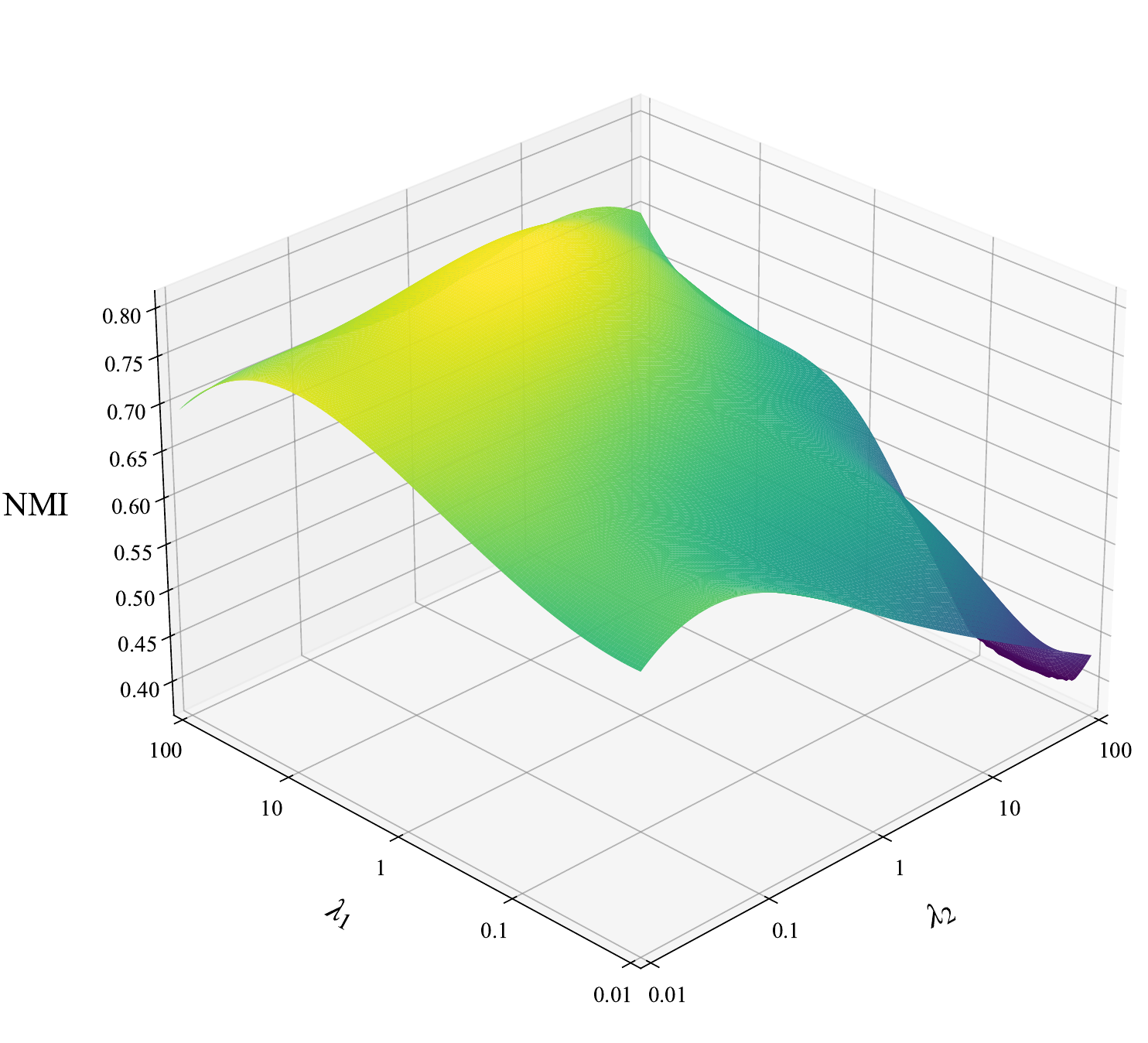}
        \caption{NMI w.r.t. $\lambda_1$ and $\lambda_2$}
        \label{fig:cub_lambda_f}
    \end{subfigure}

    \vspace{0.5em}

    \begin{subfigure}[b]{0.32\textwidth}
        \centering
        \includegraphics[width=\textwidth]{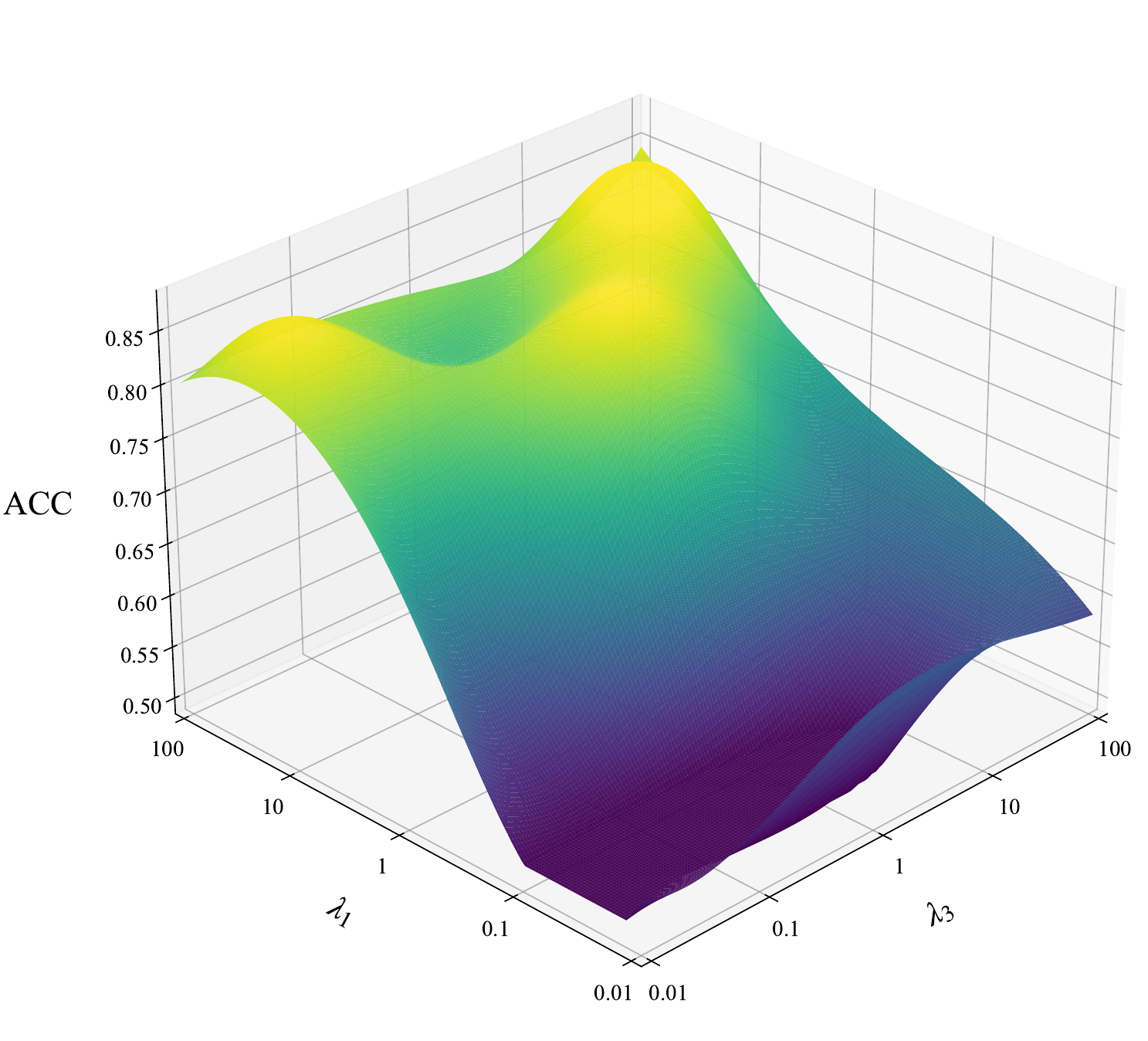}
        \caption{ACC w.r.t. $\lambda_1$ and $\lambda_3$}
        \label{fig:cub_lambda_g}
    \end{subfigure}
    \hfill
    \begin{subfigure}[b]{0.32\textwidth}
        \centering
        \includegraphics[width=\textwidth]{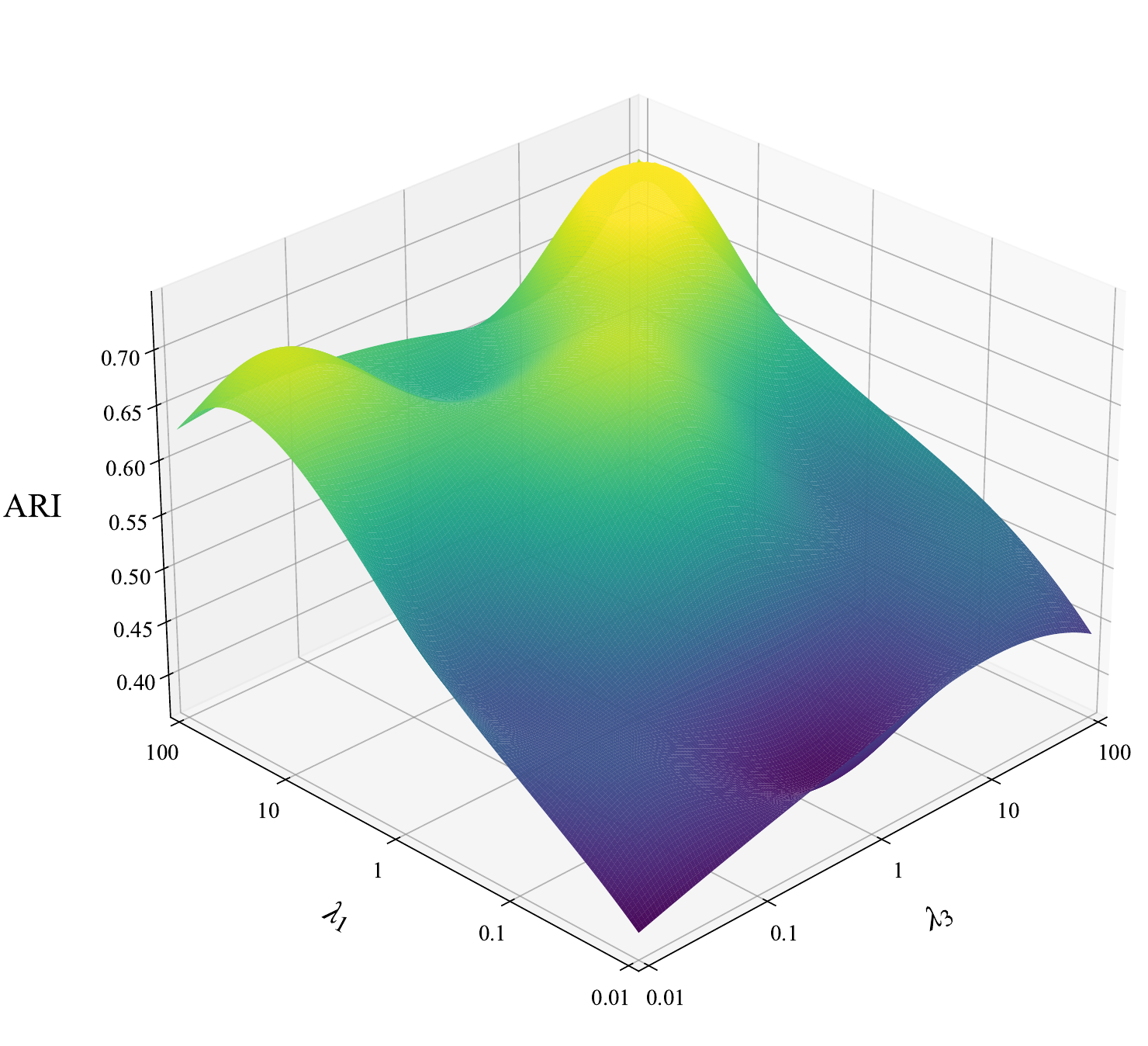}
        \caption{ARI w.r.t. $\lambda_1$ and $\lambda_3$}
        \label{fig:cub_lambda_h}
    \end{subfigure}
    \hfill
    \begin{subfigure}[b]{0.32\textwidth}
        \centering
        \includegraphics[width=\textwidth]{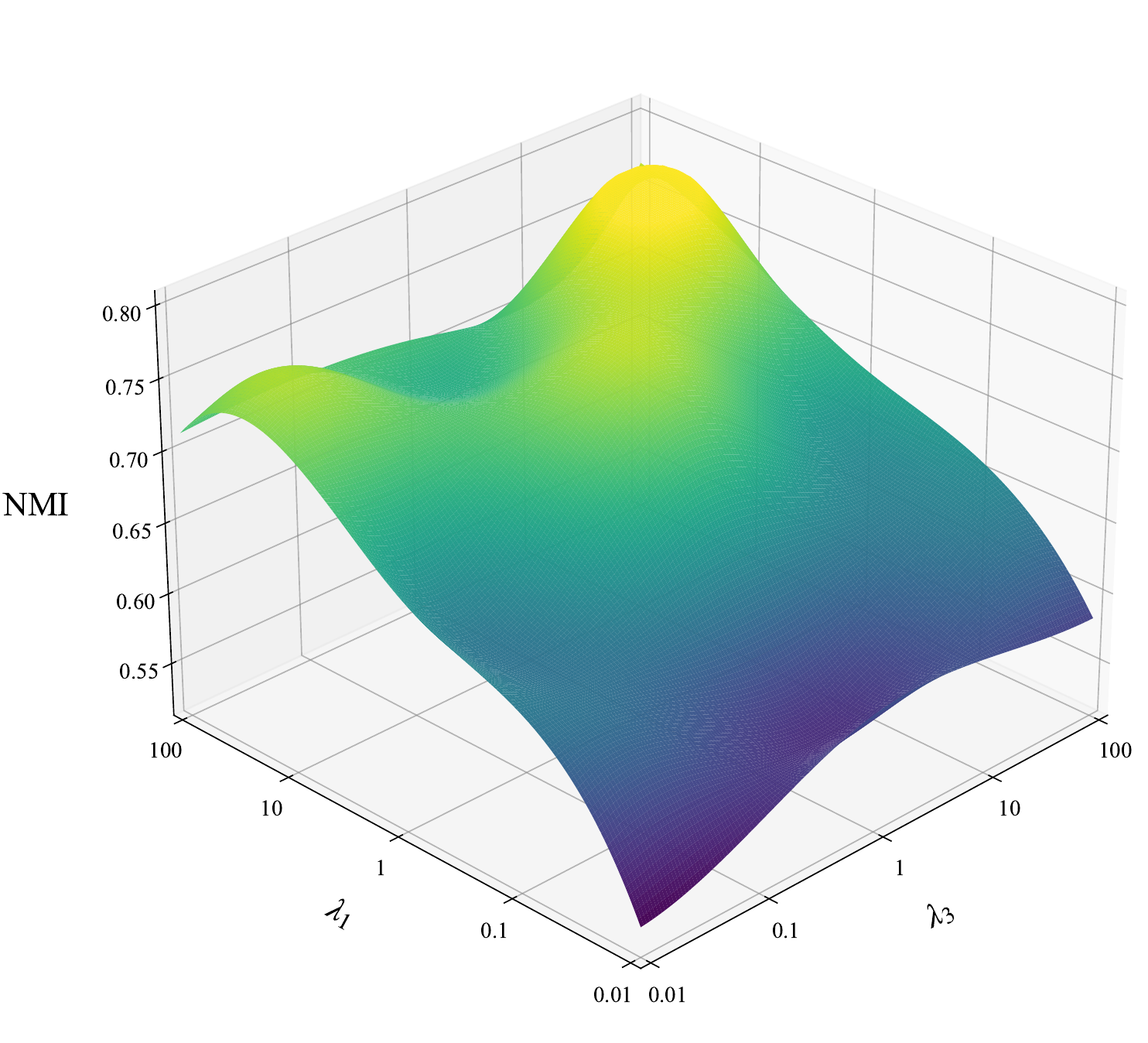}
        \caption{NMI w.r.t. $\lambda_1$ and $\lambda_3$}
        \label{fig:cub_lambda_i}
    \end{subfigure}

    \caption{Hyperparameter sensitivity analysis of $\lambda_1$, $\lambda_2$, and $\lambda_3$ on the CUB dataset in terms of ACC, ARI, and NMI.}
    \label{hyperparameter_CUB}
\end{figure*}

{ 
\paragraph{Sensitivity to cross-view latent misalignment.} We compare the Normal and Stress branches initialized from the same checkpoint when PCC is first activated. The Stress branch applies a fixed, label-independent orthogonal transformation \(Q\) to the second-view embeddings and prototypes, yielding \(Z^{(2)}Q^\top\) and \(C^{(2)}Q^\top\), respectively. We sample \(Q\) using sign-corrected QR factorization of a Gaussian matrix \citep{latent_Sensitive}. This intervention preserves within-view geometry while perturbing cross-view similarities. We evaluate the downstream effect using ACC, ARI, and NMI. The experimental results are shown in \Cref{tab:dha-latent-stress}. On fully unpaired DHA, the orthogonal perturbation reduced ReCAP’s ACC, ARI, and NMI by 1.20, 1.77, and 2.73 percentage points, respectively. Under perturbation, ReCAP still achieved the highest mean scores on all three metrics, exceeding the strongest baseline for each metric by 6.75, 5.26, and 5.25 points, respectively.
 }

 
\begin{table}[!h]
\centering
\caption{Clustering performance on fully unpaired DHA under normal and stress
conditions, reported as mean $\pm$ standard deviation.}
\label{tab:dha-latent-stress}
\small
\begin{tabular}{@{}ccccc@{}}
\toprule
Method & Condition & ACC (\%) & ARI (\%) & NMI (\%) \\
\midrule
\multirow{2}{*}{Ours}
  & Normal & \best{46.67}{0.55} & \best{31.34}{1.26} & \best{65.59}{0.92} \\
  & Stress & \best{45.47}{0.58} & \best{29.57}{1.13} & \best{62.86}{0.70} \\
\addlinespace[2pt]
\multirow{2}{*}{CPMN}
  & Normal & \res{36.69}{2.54} & \res{16.38}{1.95} & \res{49.01}{1.65} \\
  & Stress & \res{37.76}{2.04} & \res{19.31}{1.83} & \res{50.15}{2.23} \\
\addlinespace[2pt]
\multirow{2}{*}{SMILE}
  & Normal & \res{36.65}{2.15} & \res{20.87}{1.58} & \res{52.36}{1.26} \\
  & Stress & \second{38.72}{2.05} & \res{22.11}{2.38} & \res{53.72}{2.04} \\
\addlinespace[2pt]
\multirow{2}{*}{GLGC}
  & Normal & \second{38.47}{1.80} & \second{22.40}{1.95} & \second{54.62}{2.32} \\
  & Stress & \res{36.48}{2.28} & \res{19.63}{1.44} & \res{51.21}{1.44} \\
\addlinespace[2pt]
\multirow{2}{*}{CAMERA}
  & Normal & \res{36.77}{0.93} & \res{21.51}{0.66} & \res{54.52}{0.75} \\
  & Stress & \res{38.63}{1.69} & \second{24.31}{0.96} & \second{57.61}{0.80} \\
\bottomrule
\end{tabular}
\end{table}


\section{Convergence and Computational Analysis}
\label{Appendix_Covergence}
\begin{figure*}[!h]
    \centering

    \begin{subfigure}[b]{0.16\textwidth}
        \centering
        \includegraphics[width=\textwidth]{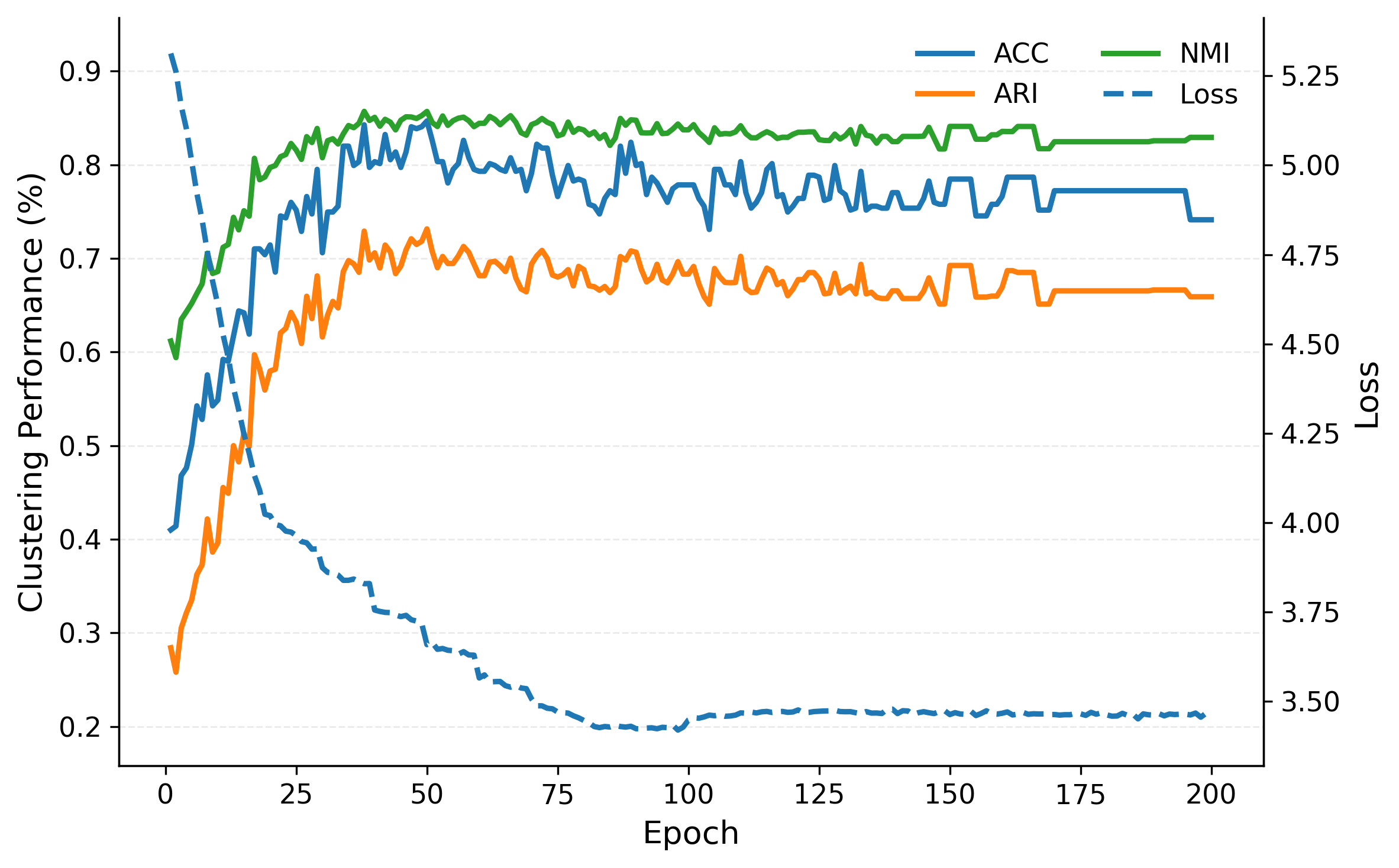}
        \caption{DHA}
        \label{DHA_Convergence}
    \end{subfigure}
    \hfill
    \begin{subfigure}[b]{0.16\textwidth}
        \centering
        \includegraphics[width=\textwidth]{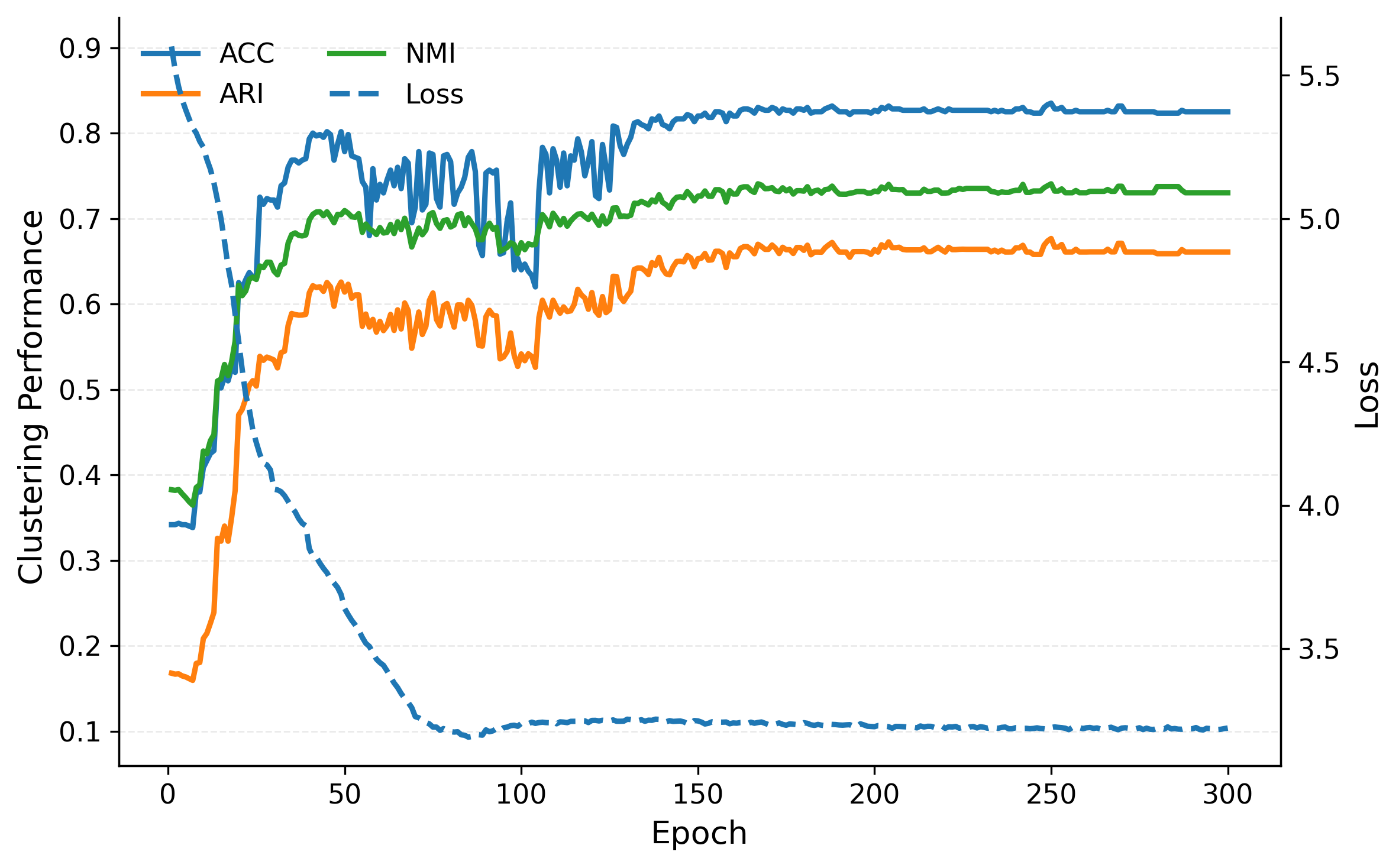}
        \caption{CUB}
        \label{CUB_Convergence}
    \end{subfigure}
    \hfill
    \begin{subfigure}[b]{0.16\textwidth}
        \centering
        \includegraphics[width=\textwidth]{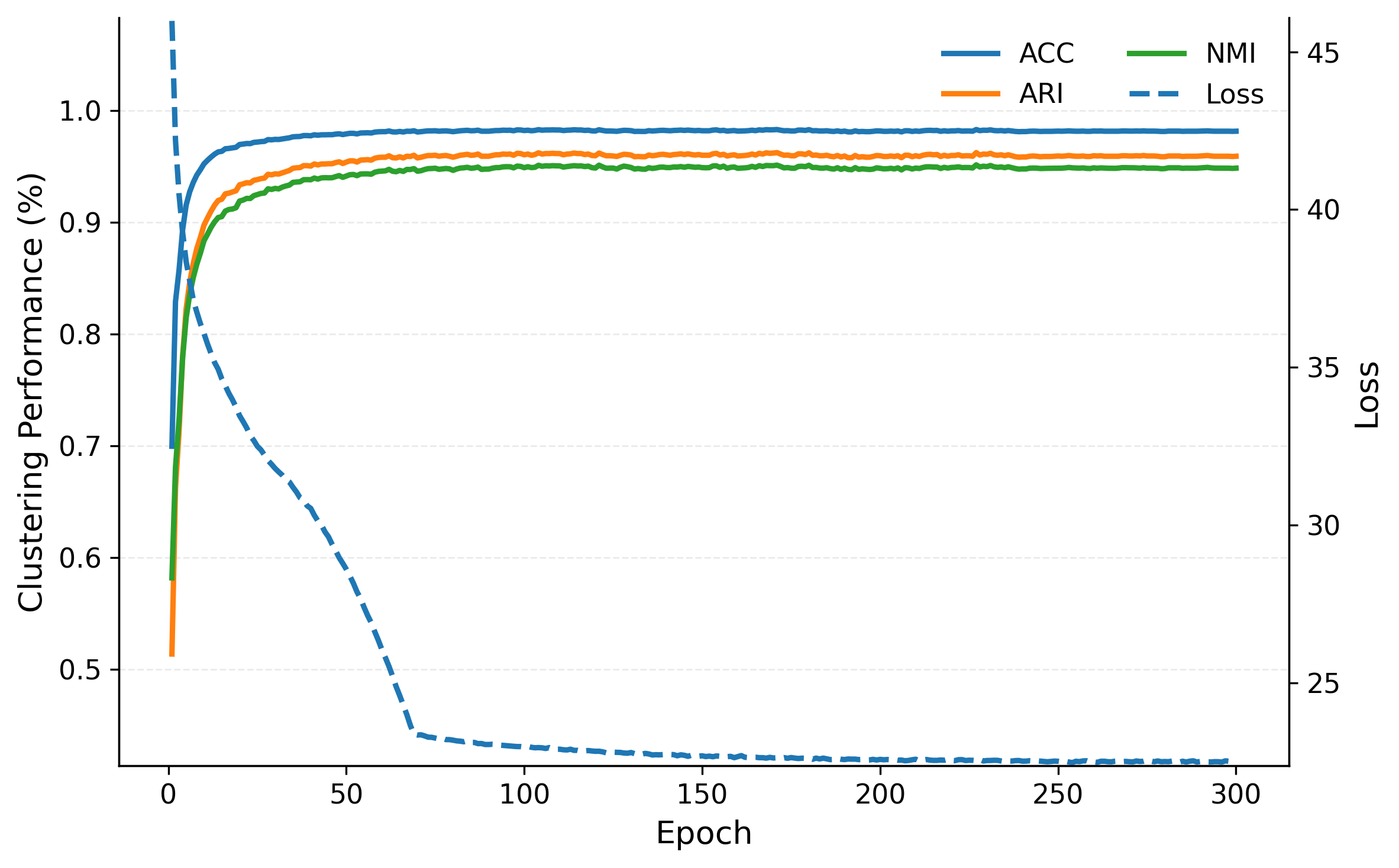}
        \caption{Hdigit}
        \label{Hdigit_Convergence}
    \end{subfigure}
    \hfill
    \begin{subfigure}[b]{0.16\textwidth}
        \centering
        \includegraphics[width=\textwidth]{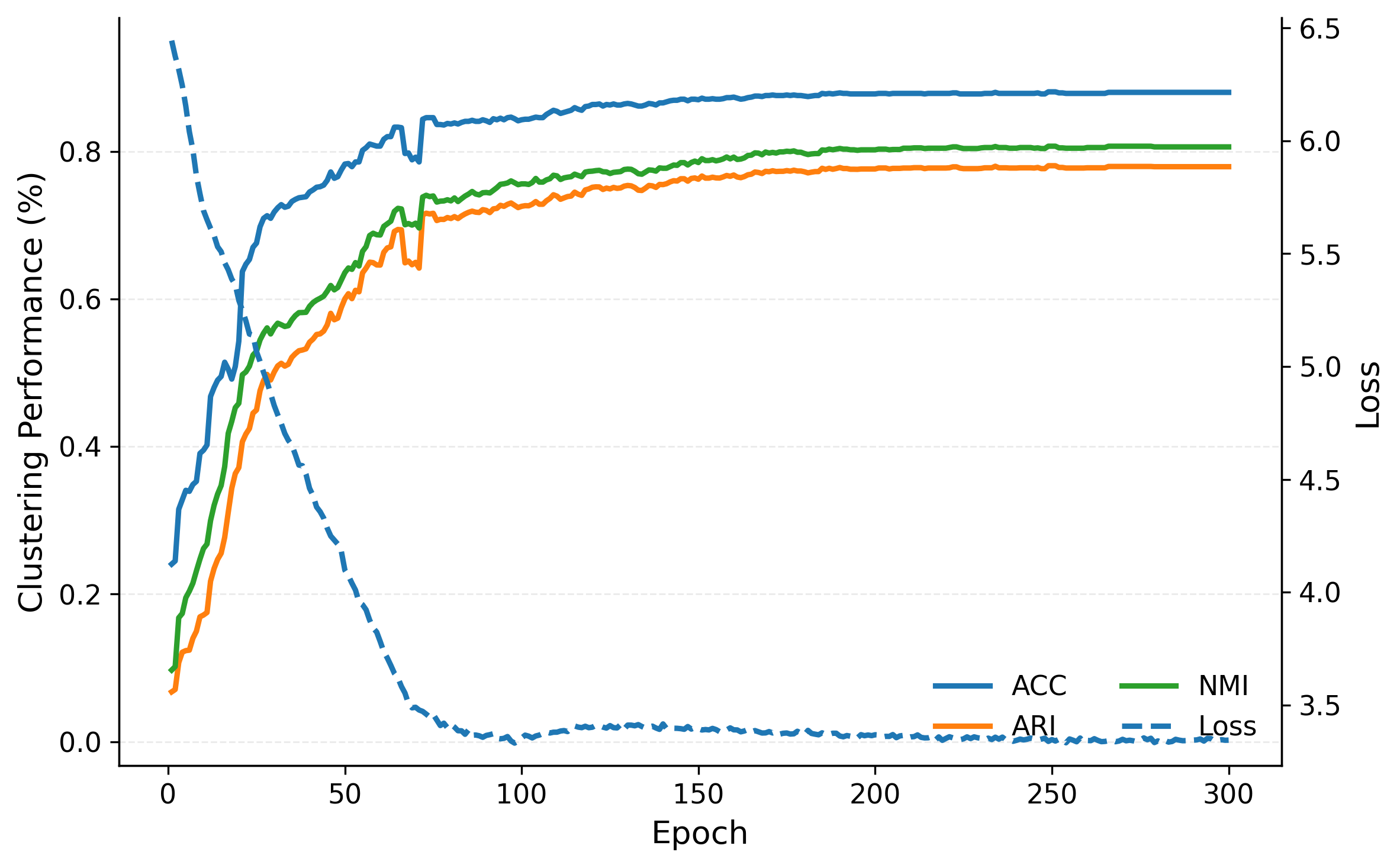}
        \caption{Caltech5V}
        \label{Caltech5V_Convergence}
    \end{subfigure}
    \hfill
    \begin{subfigure}[b]{0.16\textwidth}
        \centering
        \includegraphics[width=\textwidth]{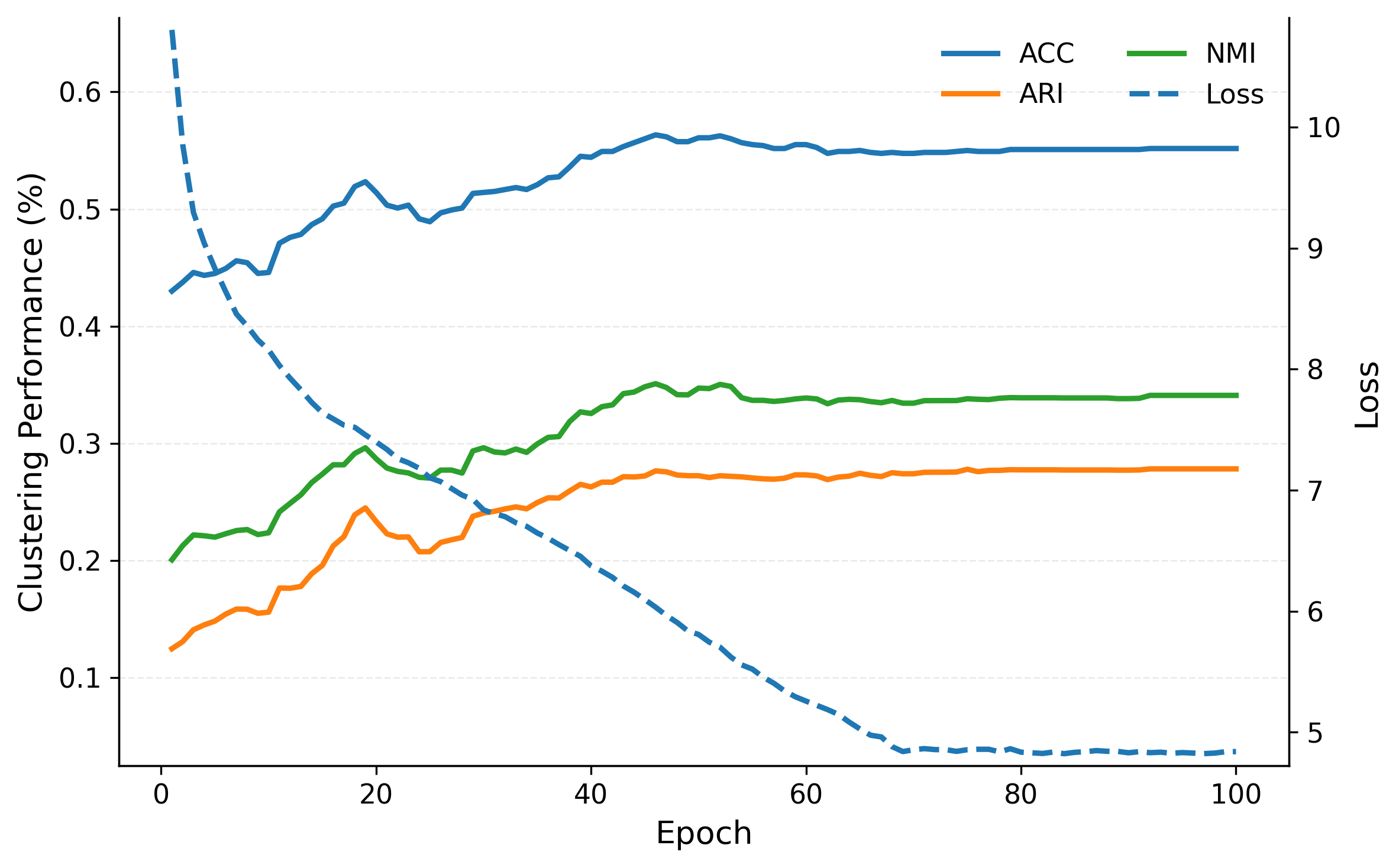}
        \caption{Reuters}
        \label{Reuters_Convergence}
    \end{subfigure}
    \hfill
    \begin{subfigure}[b]{0.16\textwidth}
        \centering
        \includegraphics[width=\textwidth]{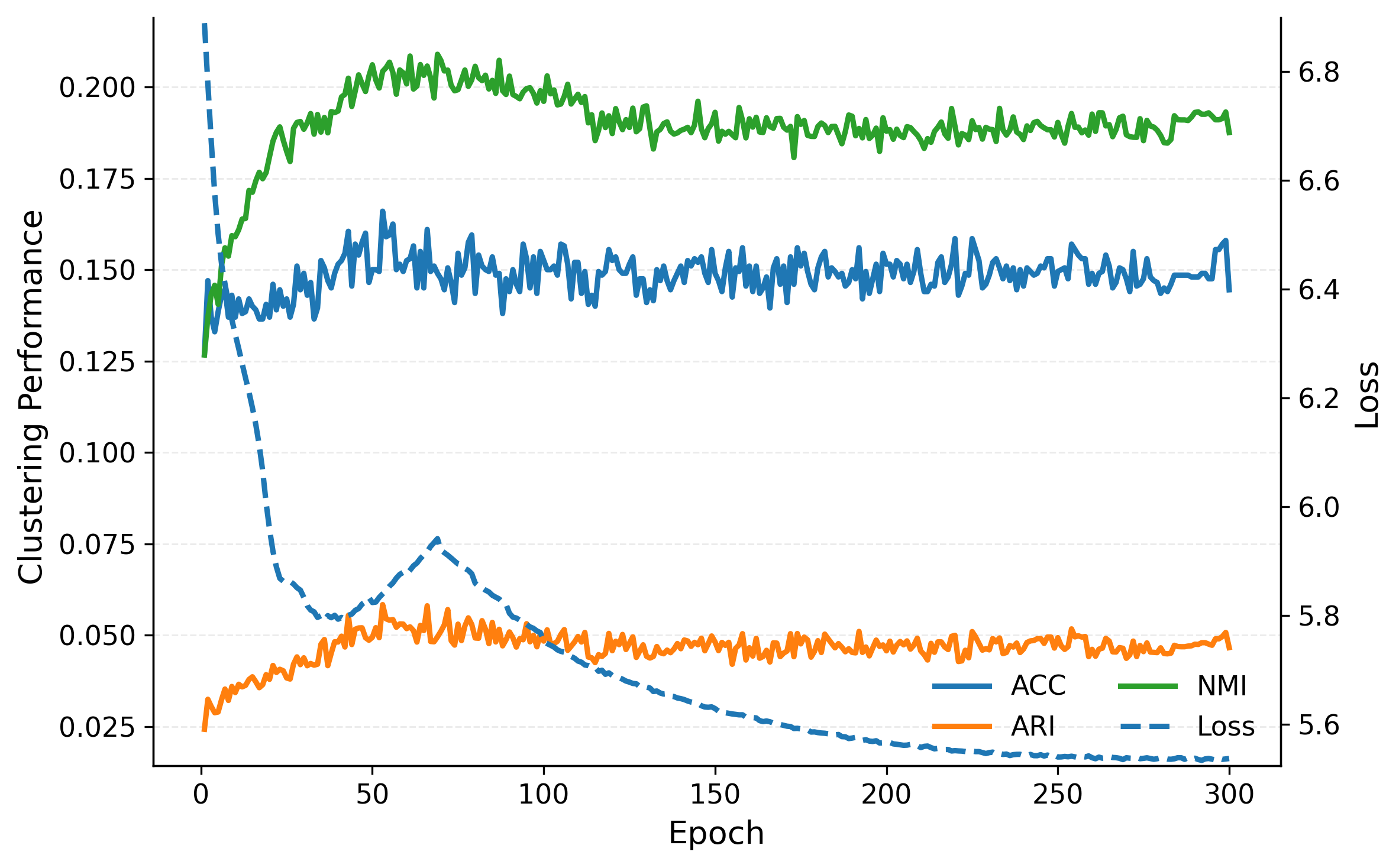}
        \caption{NUS-WIDE}
        \label{NUS_WIDE_Convergence}
    \end{subfigure}

    \caption{Training behavior on all datasets under partial incompleteness.}
    \label{Convergence}
\end{figure*}

This section analyzes the training dynamics, focusing on convergence behavior and stability.
\paragraph{Convergence Analysis.} This section analyzes the training behavior of ReCAP on all datasets under partial incompleteness with a missing rate of 0.5. As shown in ~\Cref{Convergence}, the model exhibits a consistent convergence trend on nearly all datasets. The loss decreases rapidly in the early stage as intra- and cross-view feature aggregation is learned, decreases more gradually in the middle stage during cross-view prototype alignment, and finally stabilizes as the clustering structure converges. On NUS-WIDE, whose feature structure is more complex, the total loss increases slightly at the early stage of prototype alignment because its underlying distribution is more difficult to capture, but subsequently decreases and converges. Overall, ReCAP exhibits stable training behavior and favorable convergence across all datasets.

\paragraph{Complexity analysis.}
Let $N$, $V$, and $d$ denote the number of samples, views, and the
latent dimensionality, respectively, and let $\mathcal{A}$ denote the
per-sample cost of the view-specific autoencoders. Autoencoder
pre-training and joint representation learning require
$\mathcal{O}((E_{\mathrm{pre}}+E)N\mathcal{A})$ time. Constructing the
intra- and cross-view MkNN similarity matrices requires
$\mathcal{O}(EV^2N^2d)$ time. Therefore, when $s=0$, the overall
complexity is
\begin{equation}
\mathcal{O}\!\left(
(E_{\mathrm{pre}}+E)N\mathcal{A}+EV^2N^2d
\right).
\end{equation}
When $s=2$, dense intra-view transition-matrix multiplication introduces
an additional $\mathcal{O}(E_{\mathrm{PCC}}V^2N^3)$ cost. The space
complexity is $\mathcal{O}(P+NH+V^2N^2)$.

\paragraph{Computational cost and runtime.}
Table~\ref{tab:computational_cost} reports the computational profile of
ReCAP on the six datasets. \emph{Runtime} denotes the wall-clock time
required for autoencoder pre-training and joint optimization.
\emph{Params} denotes the number of trainable model parameters, measured
in millions. \emph{Peak GPU Mem.} denotes the maximum CUDA memory
allocated by PyTorch during training. Metric computation, prototype-quality
evaluation, and visualization are excluded from the runtime measurement.

\begin{table}[!h]
    \centering
    \caption{Computational cost of ReCAP on six multi-view datasets.}
    \label{tab:computational_cost}
    \small
    \setlength{\tabcolsep}{7pt}
    \renewcommand{\arraystretch}{1.12}
    \begin{tabular}{cccc}
        \toprule
        Dataset
        & Runtime (s)
        & Params (M)
        & Peak GPU Mem. (GB) \\
        \midrule
        DHA       &  57.40 & 12.31 & 0.304 \\
        CUB       &  50.93 & 11.65 & 0.273 \\
        Hdigit    & 599.70 & 11.07 & 0.327 \\
        Caltech5V & 226.85 & 29.96 & 1.104 \\
        NUS-WIDE  & 287.41 & 23.65 & 0.980 \\
        Reuters   & 301.82 & 42.83 & 0.960 \\
        \bottomrule
    \end{tabular}
\end{table}

\section{Visualization Analysis}
\label{Appendix_Visualization}
\begin{figure*}[!h]
    \centering

    \begin{subfigure}[b]{0.24\textwidth}
        \centering
        \includegraphics[width=\textwidth]{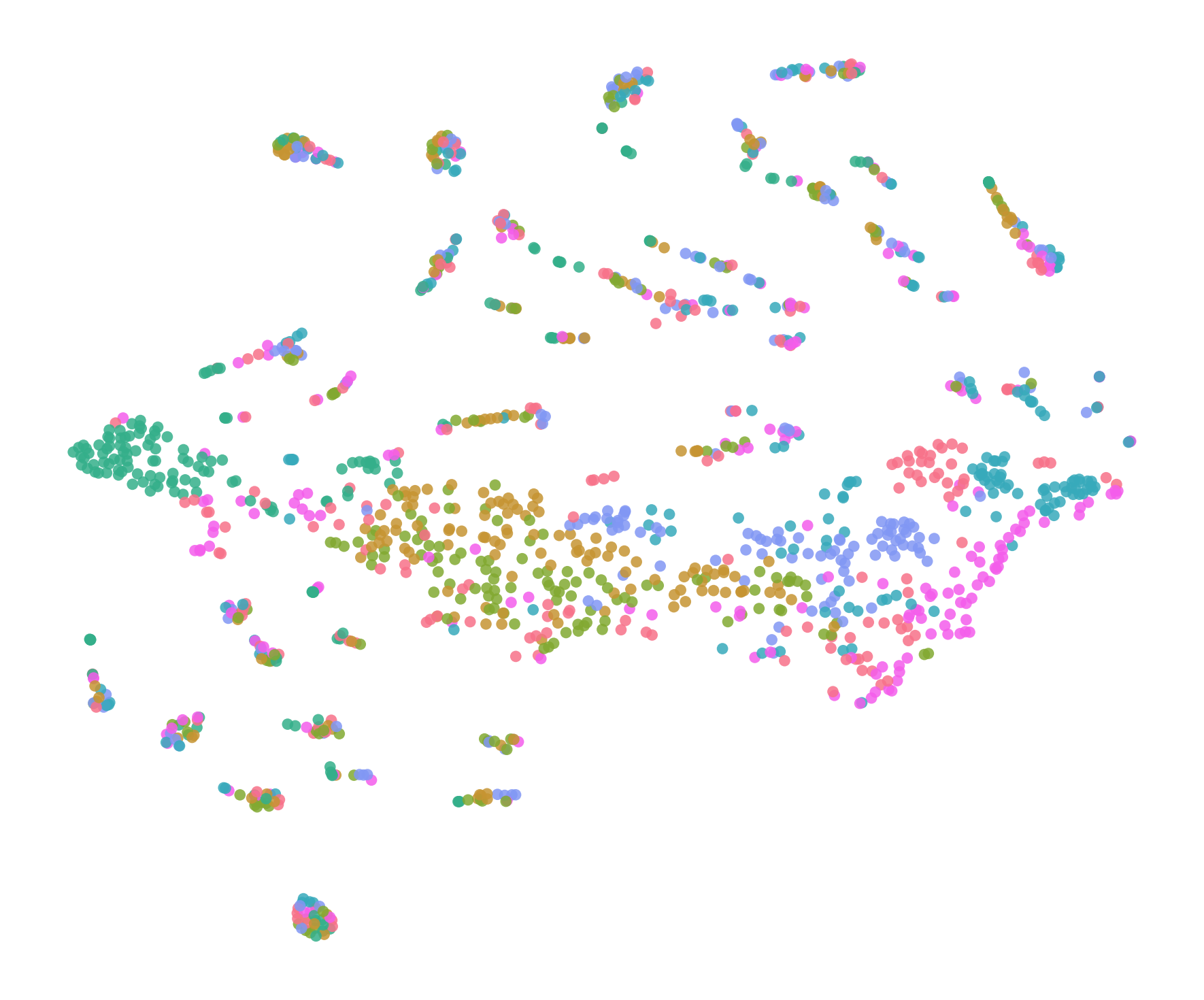}
        \caption{Initial feature t-SNE on Caltech5V}
        \label{fig:tsne_caltech_initial}
    \end{subfigure}
    \hfill
    \begin{subfigure}[b]{0.24\textwidth}
        \centering
        \includegraphics[width=\textwidth]{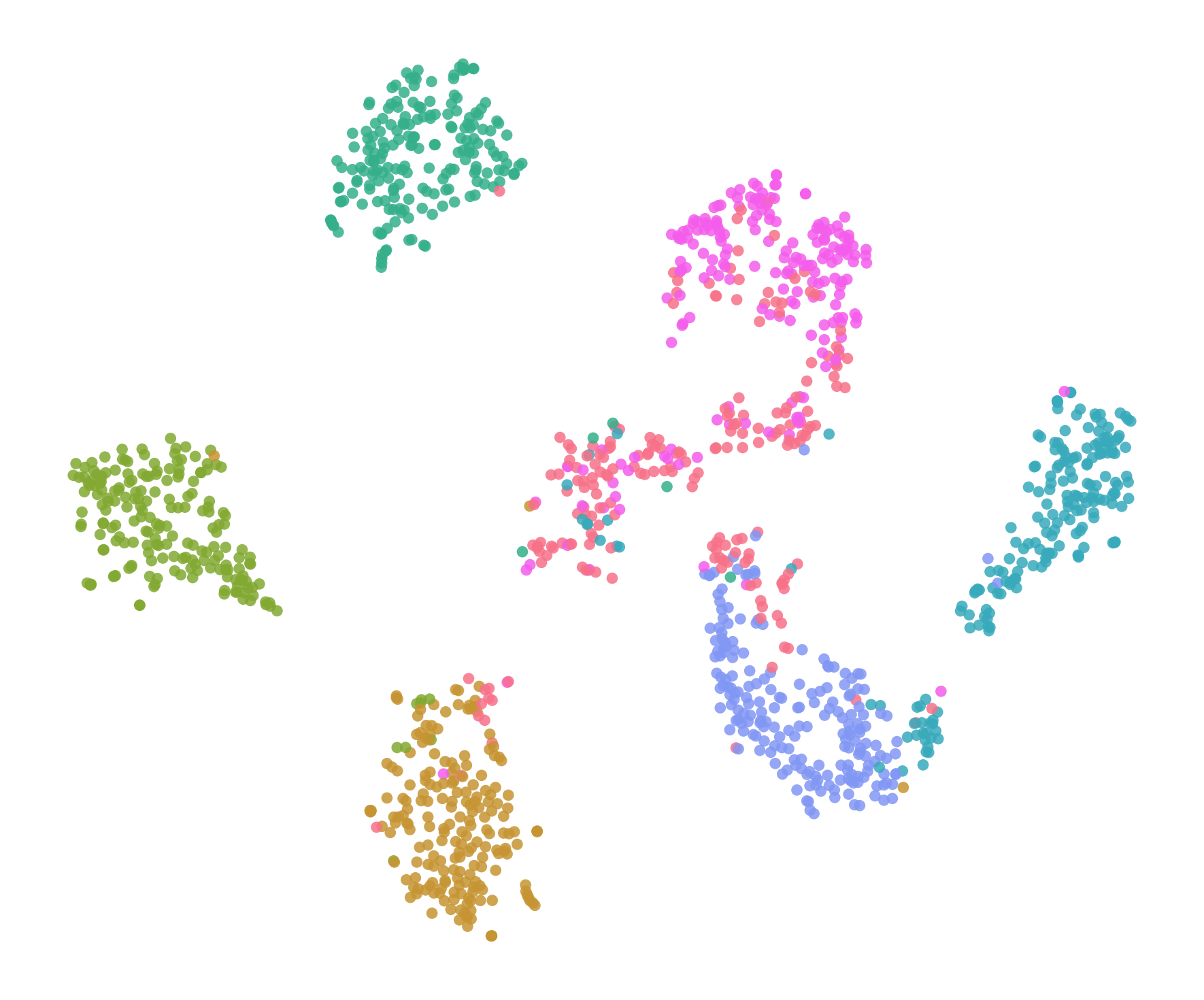}
        \caption{t-SNE after clustering on Caltech5V}
        \label{fig:tsne_caltech_clustering}
    \end{subfigure}
    \hfill
    \begin{subfigure}[b]{0.24\textwidth}
        \centering
        \includegraphics[width=\textwidth]{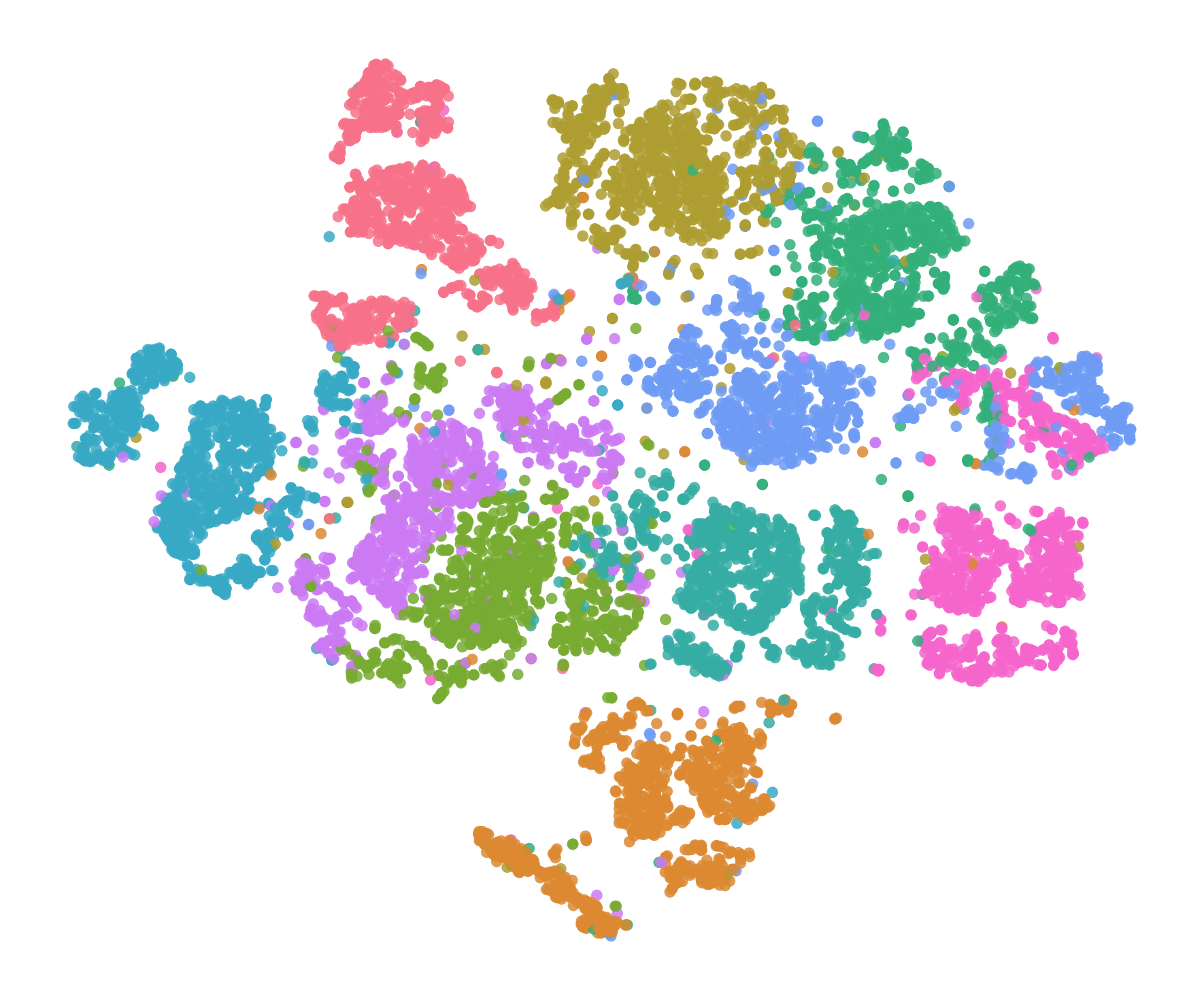}
        \caption{Initial feature t-SNE on Hdigit}
        \label{fig:tsne_hdigit_initial}
    \end{subfigure}
    \hfill
    \begin{subfigure}[b]{0.24\textwidth}
        \centering
        \includegraphics[width=\textwidth]{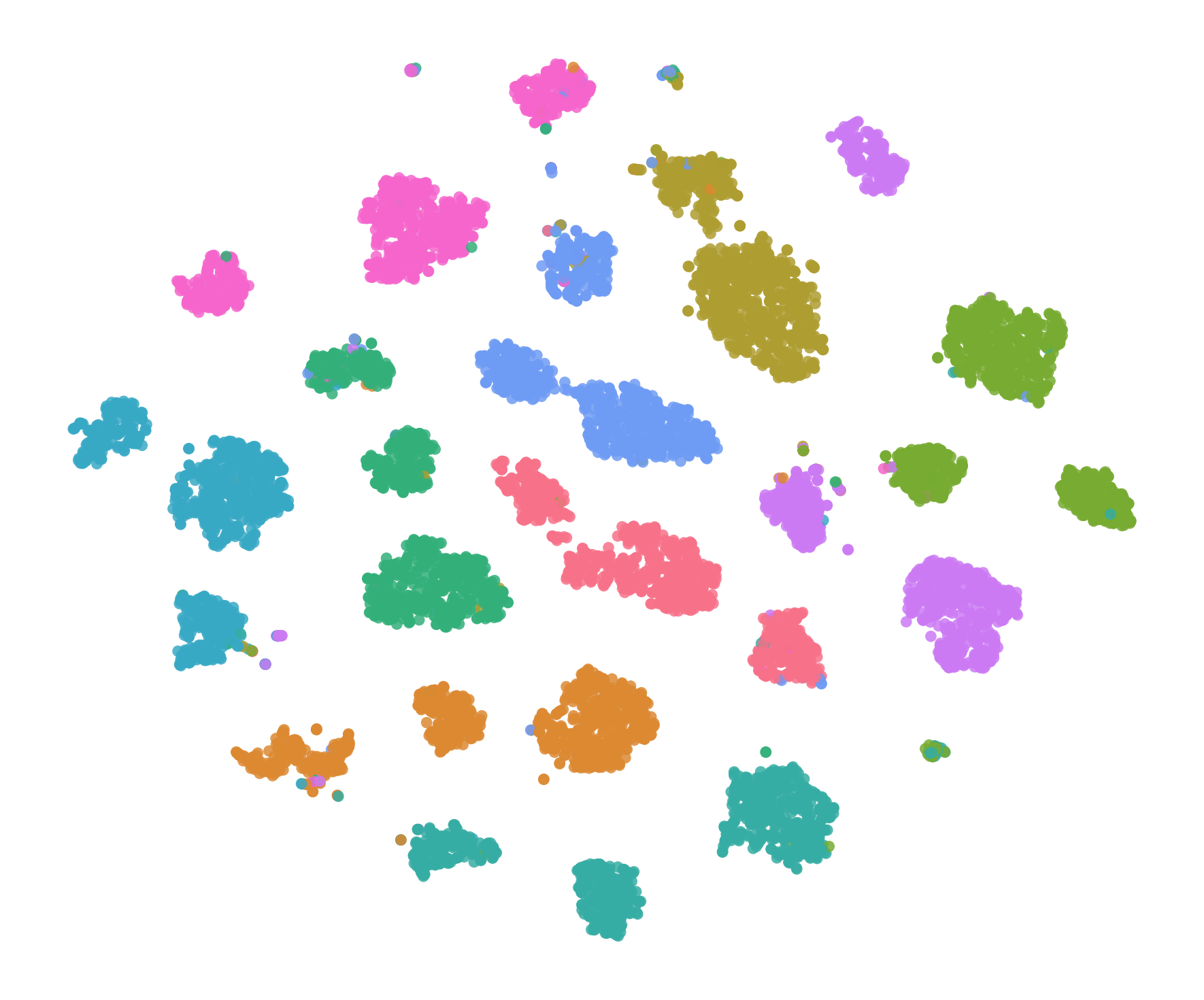}
        \caption{t-SNE after clustering on Hdigit}
        \label{fig:tsne_hdigit_clustering}
    \end{subfigure}

    \caption{t-SNE visualization of the learned representations on Caltech5V and Hdigit before and after clustering with a missing rate of 0.5.}
    \label{TSNE_Clustering}
\end{figure*}

This section presents the results of the visualization analysis.
\paragraph{Visualization of Learned Clustering Structures.} This section further evaluates the ability of ReCAP to capture underlying cluster structures through clustering visualization. Specifically, we conduct experiments on the multi-view Caltech5V dataset and the dual-view Hdigit dataset under an incomplete setting with a missing rate of 0.5, and employ t-SNE \citep{TSNE} to visualize the feature representations before and after learning, as shown in~\Cref{TSNE_Clustering}. The initial representations of both datasets exhibit relatively scattered distributions with substantial overlap among different classes. After learning with ReCAP, the samples form clearer and better-separated cluster structures. These results demonstrate that ReCAP can effectively capture the underlying clustering structure and learn discriminative representations even when partial views are missing.

\begin{figure*}[!h]
    \centering

    \begin{subfigure}[t]{0.238\textwidth}
        \centering
        \includegraphics[width=\linewidth]{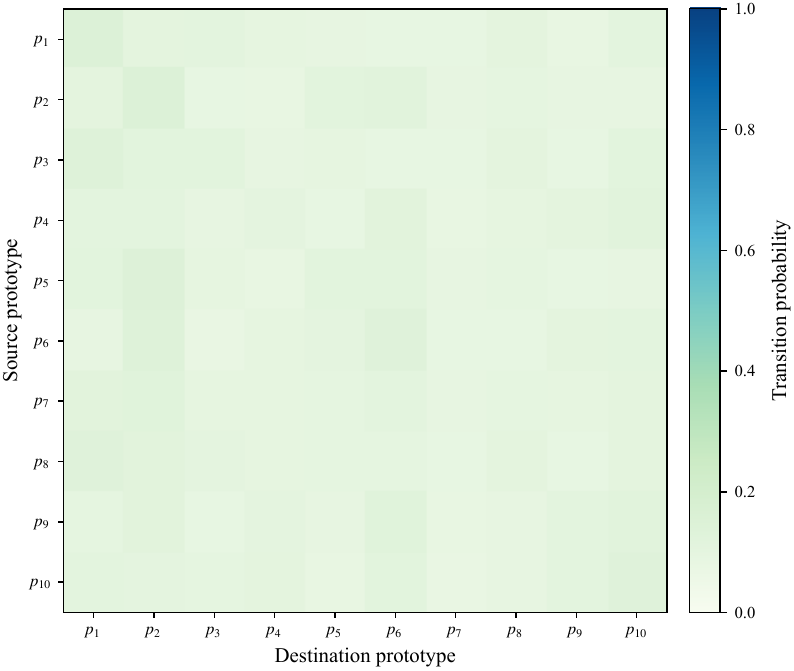}
        \caption{CUB w/o PCC}
        \label{fig:t_hdigit_wo_pcc}
    \end{subfigure}
    \hfill
    \begin{subfigure}[t]{0.238\textwidth}
        \centering
        \includegraphics[width=\linewidth]{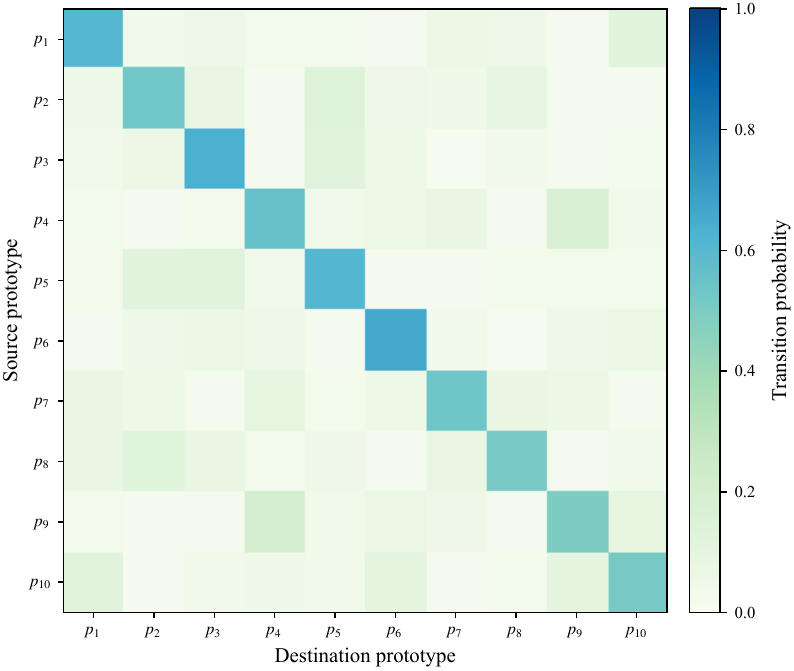}
        \caption{CUB with PCC}
        \label{fig:t_hdigit_pcc}
    \end{subfigure}
    \hfill
    \begin{subfigure}[t]{0.238\textwidth}
        \centering
        \includegraphics[width=\linewidth]{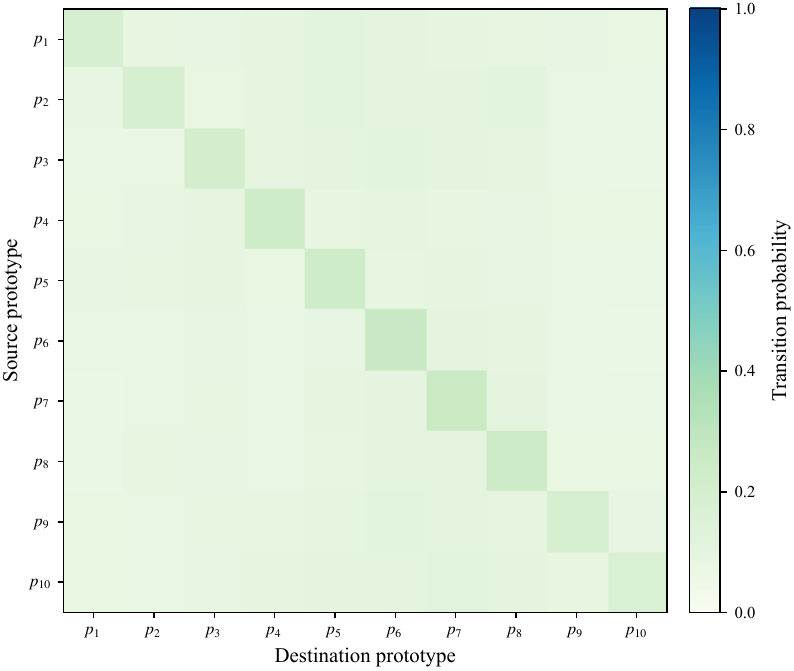}
        \caption{Hdigit w/o PCC}
        \label{fig:t_cub_wo_pcc}
    \end{subfigure}
    \hfill
    \begin{subfigure}[t]{0.238\textwidth}
        \centering
        \includegraphics[width=\linewidth]{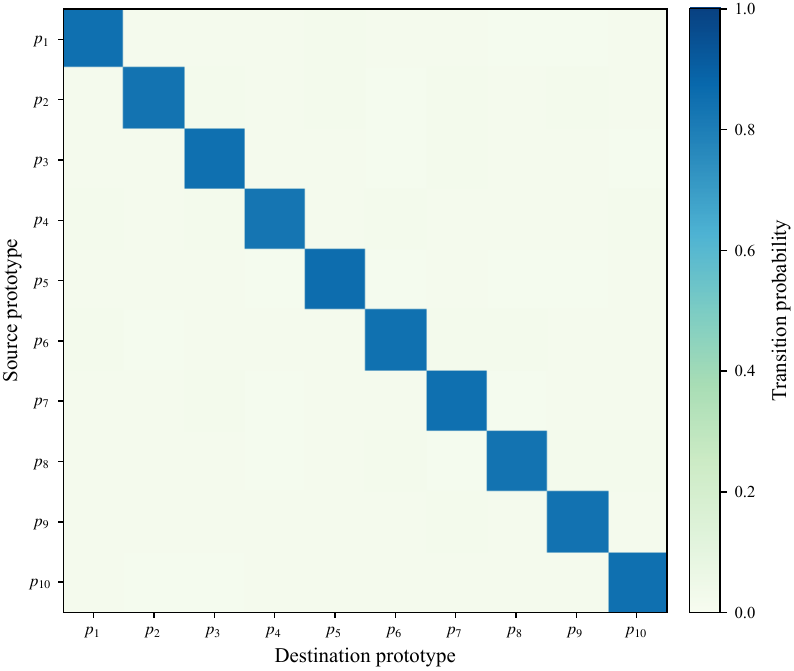}
        \caption{Hdigit with PCC}
        \label{fig:t_cub_pcc}
    \end{subfigure}

    \caption{
    Visualization of the cyclic transition matrices $\mathbf{T}$ on CUB
    and Hdigit under the compound setting of partial view incompleteness
    and feature noise. Panels (a) and (c) show the matrices computed
    post hoc without PCC, whereas panels (b) and (d) show the corresponding
    matrices obtained with PCC. The clearer diagonal structures produced
    by PCC indicate stronger prototype-level cyclic returnability.
    }
    \label{fig:t_matrix_visualization}
\end{figure*}

\paragraph{Visualization of Cyclic Returnability.} To qualitatively assess whether the cyclic-return objective encourages probability mass to return to its originating prototype after cross-view propagation, we visualize the cyclic transition matrices $\mathbf{T}$ with and without PCC. For the variant without PCC, $\mathbf{T}$ is computed post hoc from the learned representations using the same transition definition. As shown in \Cref{fig:t_matrix_visualization}, under the compound incomplete-and-noisy setting with a degradation rate of $0.5$, the matrices without PCC exhibit more diffuse probability distributions and only weak diagonal structures on both CUB and Hdigit. In contrast, incorporating PCC produces substantially stronger diagonal concentrations while suppressing off-diagonal transitions. These results provide qualitative evidence that PCC improves prototype-level cyclic returnability and reduces ambiguity in cross-view prototype transitions.

\stopcontents[appendix]

\end{document}